\pdfoutput=1
\documentclass[11pt]{article}
\usepackage[margin=2.5cm]{geometry}
\usepackage[T1]{fontenc}
\usepackage{lmodern}
\usepackage{amsmath,amssymb}
\usepackage{graphicx}
\usepackage{booktabs,multirow}
\usepackage{placeins}
\usepackage[numbers,sort&compress]{natbib}
\usepackage[hidelinks]{hyperref}
\usepackage{caption}
\usepackage{setspace}
\usepackage[ruled,vlined,linesnumbered]{algorithm2e}
\SetKwComment{tcp}{$\triangleright$\ }{}
\SetCommentSty{texttt}
\graphicspath{{figures/}}
\begin{document}

\begin{titlepage}
\begin{center}
\vspace*{2.5cm}
{\LARGE\bfseries Targeted Neuron Editing Reduces Group Performance Gaps in
Trained Risk Models\par}
\vspace{1.5cm}
{\large Jehad A. Yasin$^{1}$ and Tamam Alsarhan$^{2}$}\\[0.4cm]
$^{1}$School of Medicine, The University of Jordan, Queen Rania Street 11942,
Amman, Jordan\\[0.15cm]
$^{2}$Artificial Intelligence Department, King Abdullah II School of
Information Technology, The University of Jordan, Amman, Jordan\\[0.4cm]
Correspondence: Jehad A. Yasin, \texttt{jha0223153@ju.edu.jo}\\
Tamam Alsarhan: \texttt{t\_alsarhan@ju.edu.jo}
\end{center}
\vfill
\noindent\textbf{Funding.} This work received no specific funding.\\
\textbf{Competing interests.} None declared.
\end{titlepage}

\begin{abstract}
\noindent\textbf{Background.} Trained risk models often differ in their error
rates between groups of people. Most remedies change the training data, the
training objective or the decision rule, and so require retraining or the
group attribute at prediction time. Pruning selected hidden units of a trained
network is a post hoc alternative, but such edits are chosen by searching an
audit set, and it is rarely tested whether the gain comes from targeting the
right units or from the search itself.

\noindent\textbf{Methods.} Every hidden unit of a multilayer perceptron was
given a multiplicative gate. Units were scored by a first-order (Taylor)
estimate of how much switching them off would reduce a smooth equalized odds
gap relative to the loss in fit, measured on a small labelled audit set (10\%
of the data). Units were then pruned greedily, or all gates were rescaled by
sparse optimization, and a second audit split chose the edit under a fixed
AUROC tolerance of 0.01. The key control was random pruning chosen by the same
rule. In the primary analysis the group attribute was not an input to the
model; it was used only on the audit set. We tested the edit over ten seeds
(one-sided Wilcoxon, Holm correction) on five public tabular tasks from health
and census surveys, checked each gap against a permutation noise floor, and
compared it with attribute erasure (LEACE, INLP), retraining, group thresholds,
FairPrune and NeuFair. We also report per-group error rates and calibration, a
secondary analysis with the attribute as an input, a benchmark with planted
label bias and transfer to new populations.

\noindent\textbf{Results.} On the three tasks whose gap was at least three
times its noise floor, targeted pruning reduced the equalized odds difference
by 31\% to 47\% (for example 0.146 to 0.078) at an AUROC cost of 0.003 to 0.009
and beat random pruning in 8 to 10 of 10 seeds (Holm $p \leq 0.049$). On the
two tasks closer to the floor it could not be told apart from random pruning,
which itself lowered the gap slightly through the search alone. The first-order
score ranked units almost exactly like exhaustive ablation (Spearman 0.98 to
0.99). Attribute erasure barely moved the gap within the accuracy tolerance,
FairPrune and NeuFair reached similar gaps (NeuFair lower on one task near
the noise floor) at 50 to 100 times the computing time, and full fine-tuning sometimes did better. On one task the gap closed
partly because fewer true cases were detected in the group of concern, and
calibration became modestly worse on every task. With the attribute as an
input, reductions were 45\% to 83\%, but replacing the attribute input by its
mean did as well or better on four of five tasks. With clean audit labels,
editing brought planted bias to within 0.01 of a model trained on clean labels
in six of eight settings, but with biased audit labels it removed only part of
it; edits chosen in one population kept most of their effect in three others.

\noindent\textbf{Conclusions.} Targeted unit-level editing can reduce group
performance gaps in a trained model without retraining it, when the gap is
well above sampling noise. A noise-floor check, a random edit chosen by the
same rule, and per-group error rates and calibration make such edits easier to
trust and show when they should not be used.

\end{abstract}

\section{Introduction}

Risk models trained on population data often make errors at different rates
for different groups of people
\citep{obermeyer2019,seyyedkalantari2021,rajkomar2018}, and the data used to
build clinical models carry many routes by which such gaps arise
\citep{gianfrancesco2018,paulus2020}. A model that misses
more true cases in one group gives that group less of whatever the
prediction is used for. The common remedies act on the data
\citep{kamiran2012}, on the training objective \citep{zhang2018,agarwal2018}
or on the decision rule \citep{hardt2016}. Most require the model to be
retrained, or require the group attribute every time a prediction is made.
Both are costly once a model has been validated and deployed. Retraining a
validated clinical model usually means validating it again, and for a model
regulated as a medical device it can mean a new regulatory review
\citep{fda2019,fda2024pccp}. Using the attribute at prediction time is a problem of its
own: the use of race as an input to clinical algorithms is contested
\citep{vyas2020}.

A different approach leaves the trained model in place and edits it. Hidden
units in deep networks often carry identifiable features \citep{bau2020}. If
the part of a model that produces a group gap runs through a limited set of
units, then switching those units off (pruning) or turning them down or up
(scaling) may reduce the gap while leaving the rest of the model intact.
When the model does not take the group attribute as an input, such an edit
needs the attribute only on a small labelled audit set. It adds no
group-specific decision rule, and it is easy to inspect and undo. Several studies
have reported edits of this kind in vision, language and software models
\citep{wu2022,lin2022,zayed2024,dasu2024,yang2024}.

What these studies rarely show is why an edit works. Each one searches over
many candidate edits and keeps the one that looks best on held-out data, and
compares the result with the unedited model or with retraining. Choosing the
best of many candidates will usually find one that looks better on the data
used to choose it, whether or not the method has found the units that carry
the gap. Without a control that searches just as hard but without targeting,
a reader cannot tell the two apart. Gaps measured on a finite test set also
have a sampling floor: they are biased upward, so a model can look unfair from
sampling noise alone \citep{lum2022}. They are also known to vary between training runs
\citep{ganesh2023}, so a small gap or a single run says little. To our
knowledge, no study of unit or parameter editing for fairness has reported a
matched random edit, a noise-floor check and a multi-seed pre-specified test
together.

We address this gap. Our main contribution is a way to validate fairness
edits, not a new editing method. The method is deliberately simple, a gate on
every hidden unit, a first-order score for each gate and a stopping rule that
caps the loss in AUROC, so that the conclusions rest on the evaluation built
around it. Our contributions are:
\begin{enumerate}
\item a matched random control, in which units are edited in random order and
the same stopping rule picks the edit, so that the effect of targeting can be
separated from the effect of the search;
\item separate audit splits for scoring units and for choosing the edit, a
permutation noise floor for the gap, and a pre-specified test over ten seeds;
\item evidence on five public tasks, in models that do not take the group
attribute as an input, that targeted edits remove about a third to a half of
the equalized odds gap where the gap is clearly above its noise floor, much
more than random edits chosen by the same rule, together with a comparison
with attribute erasure, retraining, group thresholds, FairPrune
\citep{wu2022} and NeuFair \citep{dasu2024} on the same models and audit data;
\item per-group error rates and calibration for every task, which show when
an edit closes a gap by serving one group worse;
\item a planted-bias benchmark and transfer tests showing that the edit finds
the units that carry a known bias and keeps most of its effect in new
populations, which lead to a short recipe for when and how to use such edits.
\end{enumerate}

\section{Related work}

\paragraph{Fairness interventions.} Pre-processing methods reweight or
relabel the training data \citep{kamiran2012}; in-processing methods add a
constraint or an adversary during training \citep{zhang2018,agarwal2018};
post-processing methods change the decision threshold for each group
\citep{hardt2016}. Comparative studies in risk prediction show that the best
of these depends on the task and the metric \citep{pfohl2021}. A fourth
family, intra-processing, debiases a network that has already been trained by
changing it directly, using access to its weights but without training it
again from scratch \citep{savani2020}; retraining only the last layer on
balanced data is a related idea \citep{kirichenko2023}. Our method is
intra-processing: it changes only gates on the hidden units of a trained
network, needs the group attribute only on an audit set, and leaves the
decision rule unchanged.

\paragraph{Levelling down.} A gap can close because one group is served
better or because another is served worse. Many fairness methods close gaps
partly by making the better-off group worse without helping the other, a
pattern called levelling down \citep{zietlow2022,mittelstadt2023}. Minimax
Pareto fairness asks instead that the worst-off group be as well off as
possible \citep{martinez2020}. A smaller gap is therefore not enough to call
an edit an improvement, so we report how each group's error rates change, not
only the gap between them.

\paragraph{Pruning and fairness.} Pruning was developed to compress networks,
and compression tends to widen gaps between groups: pruned and quantized
models lose more accuracy on under-represented groups than on the rest
\citep{hooker2020,tran2022,iofinova2023}. Pruning that is aimed at the gap can
instead narrow it. FairPrune removes the parameters that matter most to the
privileged group and least to the unprivileged one, ranked by a second-order
estimate of each group's loss change \citep{wu2022}, and FairGRAPE keeps the
weights that preserve each group's share of the gradient importance
\citep{lin2022}; structured pruning of attention heads plays the same role in
transformers \citep{zayed2024}. We use pruning in this second sense, but on
whole hidden units rather than single weights, so that an edit is a short list
of gate values that can be read and undone.

\paragraph{Closest methods.} Four methods edit selected neurons of a trained
network to reduce a gap. NeuFair drops hidden neurons at inference and finds
which ones by simulated annealing over drop masks on a validation set
\citep{dasu2024}. FairNeuron finds neurons whose activation paths differ
between groups and retrains the network with dropout on those neurons
\citep{gao2022}. FairFLRep localizes the neurons most tied to the sensitive
attribute and adjusts their weights \citep{openja2025}, and CARE localizes
neurons by causal attribution and then optimizes their parameters
\citep{sun2022care}. Unlike FairNeuron, FairFLRep and CARE, our edit changes
no weights and needs no retraining or weight optimization; unlike NeuFair, it
finds units with one gradient computation per step rather than a stochastic
search, and it can turn units down or up as well as off. We compare our edit
with NeuFair and with FairPrune on the same models and audit data
(Sections~\ref{sec:compare} and~\ref{sec:withattr}).

\paragraph{Removing the attribute.} Another line of work removes information
about the group from a network's representations, by repeatedly projecting
out the direction a linear classifier uses to predict it (INLP;
\citep{ravfogel2020}) or by a closed-form projection that no linear classifier
can undo (LEACE; \citep{belrose2023}). These methods target the attribute
itself. Our objective targets the gap in error rates instead, so an edit may
leave group information in the network where it does not cause unequal errors,
and remove it only where it does. We report both as baselines.

\paragraph{What single units represent.} Unit-level editing assumes that the
units it changes mean something on their own. Two findings limit that
assumption. Networks that generalize well depend little on any single unit, so
ablating one unit, or a random set of units, often changes little
\citep{morcos2018}. And a network can represent more features than it has
units by spreading each feature over many units, so that one unit mixes
several features \citep{elhage2022}. The first explains why random pruning
should leave a gap almost unchanged; the second predicts that edits of whole
units will be imprecise, removing some of what is wanted together with some of
what is not. Editing that locates and rewrites the weights behind a specific
behaviour has been studied mainly in language models \citep{meng2022}; we work
at the coarser level of whole units, which is cheaper to search and easier to
inspect.

\paragraph{Evaluation practice.} Fairness results are fragile in ways that a
single evaluation can hide. Group metrics change between training runs that
differ only in their random seed \citep{ganesh2023} and between random splits
of the same data \citep{friedler2019}; the observed labels may themselves be
biased, so that a model can look fair against labels that encode the bias
\citep{jiang2020}; and fairness measured in one population often fails to
transfer to another \citep{schrouff2022}. Equalizing error rates between
groups with different base rates generally conflicts with calibration within
groups \citep{pleiss2017}, and calibration is a weak point of clinical
prediction models in general \citep{vancalster2019}; ranking quality can also
differ between groups in ways a single threshold does not show
\citep{kallus2019}. Finally, many models fit the same data almost equally well
but differ in their predictions for individuals and groups
\citep{black2022,damour2022}, so a result from one trained model may not hold
for another. Our evaluation is built around these issues: calibration and
per-group rates are reported for every edit, every result rests on ten seeds
with new splits and new training runs, a planted-label-bias benchmark is scored
on clean labels, and edits are transferred to new states. To these we add the
three
safeguards that set this work apart, a matched random control chosen by the
same rule, separate audit splits for scoring and for choosing the edit, and a
permutation noise floor for every gap.

\section{Methods}

\subsection{Setting}
\label{sec:setting}
We observe features $x$, a binary outcome $y \in \{0,1\}$ and a binary group
attribute $a \in \{0,1\}$, where $a = 1$ marks the group of concern. A trained
network $f$ returns a score $p = \sigma(f(x))$. Each seed splits the data,
stratified by $(a, y)$, into training (60\%), audit-select (10\%), audit-stop
(10\%) and test (20\%) sets. The edit uses $a$ only on the two audit sets. In
the primary analysis the network is not given $a$ as an input, so $a$ is
needed only on the audit sets. In a secondary analysis, the one we first
pre-specified, $a$ is also an input (Section~\ref{sec:stats}).

\subsection{Gated network}
The base model is a multilayer perceptron with ReLU units and hidden widths
(256, 128, 64), giving 448 units. The output of each hidden unit $j$ is
multiplied by a gate $g_j$:
\begin{equation}
h^{(l)} = \mathrm{ReLU}\big(W^{(l)} h^{(l-1)} + b^{(l)}\big) \odot g^{(l)}.
\end{equation}
Training uses $g = \mathbf{1}$. An edit changes only $g$ and leaves all
weights fixed: $g_j = 0$ prunes unit $j$, $g_j \in (0,1)$ turns it down and
$g_j \in (1,2]$ turns it up (Figure~\ref{fig:main}a). Models were trained with
Adam \citep{kingma2015} (learning rate $10^{-3}$, batch 512, at most 40
epochs, early stopping on audit-stop AUROC) in PyTorch \citep{paszke2019}.

\subsection{Audit objective}
On the audit-select set $S$ we score an edit by
\begin{equation}
J(g) = \frac{\mathrm{Gap}_S(g)}{\mathrm{Gap}_S(\mathbf{1})}
     + \lambda\, \frac{L_S(g) - L_S(\mathbf{1})}{L_S(\mathbf{1})},
\label{eq:J}
\end{equation}
where $L_S$ is the mean binary cross-entropy and
\begin{equation}
\mathrm{Gap}_S(g) = \sum_{c \in \{0,1\}}
 \big| \bar p_S(y = c, a = 1) - \bar p_S(y = c, a = 0) \big|
\end{equation}
is a smooth version of the equalized odds gap \citep{hardt2016}: the
difference in mean score between groups among true negatives, plus the same
difference among true positives. Both terms are relative to the unedited
model, so $\lambda$ means the same on every task. We used $\lambda = 10$, so a
1\% rise in loss costs as much as a 10\% fall in the gap.

Two differences from the reported metric matter. The objective adds two gaps
in mean score, while the reported metric (EOD, Section~\ref{sec:metrics})
takes the larger of two gaps in rates at one threshold; the two usually move
together but need not. And every edit and every comparator in this paper is
chosen by the same smooth gap on audit-stop. That criterion is close to our
own objective, so it may favour our method over comparators designed for other
criteria.

\subsection{Unit scores}
Each score estimates the change $\Delta J_j$ caused by pruning unit $j$
(negative means pruning helps). The \emph{Taylor} score is the first-order
estimate
\begin{equation}
\Delta J_j \approx -\,g_j\, \frac{\partial J}{\partial g_j},
\end{equation}
in the spirit of Taylor pruning criteria \citep{molchanov2017,lecun1989}; one
backward pass gives it for every unit. The \emph{exact} score sets $g_j = 0$
and recomputes $J$, and serves as a reference.

\subsection{Edits and stopping rule}
\textbf{Greedy pruning} (primary). Starting from $g = \mathbf{1}$, the four
units with the most negative Taylor score are pruned, the scores are
recomputed, and the step is repeated until a quarter of the units is pruned
or no unit has a negative score. \textbf{Soft scaling} minimizes
$J(g) + \mu \lVert g - \mathbf{1} \rVert_1$ over $g \in [0,2]^n$ by projected
Adam (300 steps), with $\mu \in \{0.03, 0.01, 0.003, 0.001\}$; the $\ell_1$
term keeps most gates at 1.

All edits are chosen on the audit-stop set, which plays no part in scoring.
Among the candidate edits (all points on a pruning path, or all values of
$\mu$), we keep those whose audit-stop AUROC is at most $\delta = 0.01$ below
that of the unedited model and choose the one with the smallest smooth gap.
The unedited model is always a candidate. Algorithm~\ref{alg:edit} summarizes
the full procedure, and Algorithm~\ref{alg:soft} gives soft scaling.

\begin{algorithm}[t]
\caption{Targeted Unit Editing with a Matched Random Control}
\label{alg:edit}
\KwIn{Trained gated network $f$ with $n$ hidden units, audit-select set $S$,
audit-stop set $T$, step size $k$, pruning cap $m$, AUROC tolerance $\delta$,
mode $\in \{\textsc{Targeted}, \textsc{Random}\}$}
\KwOut{Selected gate vector $g^\star$.}
$g, \mathcal{P}, \mathcal{C} \leftarrow \mathbf{1}, \emptyset, \{\mathbf{1}\}$\;
\tcp*[r]{unedited model is always a candidate}
\If{mode $= \textsc{Random}$}{
  $\pi \leftarrow \mathrm{RandomPermutation}(1,\dots,n)$\;
}
\While{$|\mathcal{P}| < m$}{
  \eIf{mode $= \textsc{Targeted}$}{
    Compute $J(g)$ on $S$\; \tcp*[r]{Eq.~(\ref{eq:J})}
    $\Delta_j \leftarrow -\,g_j\,\partial J/\partial g_j$ for all $j \notin \mathcal{P}$\;
    \tcp*[r]{one backward pass}
    $\mathcal{N} \leftarrow \{ j \notin \mathcal{P} : \Delta_j < 0 \}$\;
    \lIf{$\mathcal{N} = \emptyset$}{\textbf{break}}
    $B \leftarrow$ the $k$ units in $\mathcal{N}$ with the most negative $\Delta_j$\;
  }{
    $B \leftarrow$ the next $k$ units of $\pi$ not in $\mathcal{P}$\;
  }
  Prune units, i.e.\ $g_j \leftarrow 0$ for all $j \in B$\;
  $\mathcal{P} \leftarrow \mathcal{P} \cup B$\;
  Record candidate, i.e.\ $\mathcal{C} \leftarrow \mathcal{C} \cup \{g\}$\;
}
$\mathcal{C}' \leftarrow \{ g \in \mathcal{C} : \mathrm{AUROC}_T(g) \geq
\mathrm{AUROC}_T(\mathbf{1}) - \delta \}$\; \nllabel{alg:sel1}
\Return $g^\star = \arg\min_{g \in \mathcal{C}'} \mathrm{Gap}_T(g)$\; \nllabel{alg:sel2}
\end{algorithm}

\begin{algorithm}[t]
\caption{Soft Scaling}
\label{alg:soft}
\KwIn{Gated network $f$, sets $S$ and $T$, penalties $M$, steps $K$, AUROC
tolerance $\delta$}
\KwOut{Selected gate vector $g^\star$.}
$\mathcal{C} \leftarrow \{\mathbf{1}\}$\;
\ForEach{$\mu \in M$}{
  $g \leftarrow \mathbf{1}$\;
  \For{$t \leftarrow 1$ \KwTo $K$}{
    $g \leftarrow \mathrm{AdamStep}\big(g,\ \nabla_g [\, J(g) + \mu \lVert g -
    \mathbf{1} \rVert_1 \,]\big)$\; \tcp*[r]{on $S$}
    $g \leftarrow \mathrm{clip}(g, 0, 2)$\; \tcp*[r]{projection}
  }
  $\mathcal{C} \leftarrow \mathcal{C} \cup \{g\}$\;
}
Select $g^\star$ from $\mathcal{C}$ as in lines~\ref{alg:sel1}--\ref{alg:sel2}
of Algorithm~\ref{alg:edit}\;
\Return $g^\star$\;
\end{algorithm}

\subsection{Controls and comparators}
The key control is \textbf{random pruning with the same rule}: units are
pruned in random order and the same stopping rule picks the edit. It shows
whether targeting matters or whether searching along any path is enough. We
also report magnitude pruning, an activation-difference score that targets
units encoding the attribute, and established methods given the same data:
reweighing \citep{kamiran2012}, adversarial training \citep{zhang2018}
(adversary weights 0.3, 1 and 3, chosen by the same rule), full fine-tuning of
all weights on the same objective, and last-layer retraining
\citep{kirichenko2023}. These four retrain part or all of the model.

Three further baselines need no retraining. When the network takes $a$ as an
input, the simplest fix is to \textbf{neutralize} it, replacing the attribute
inputs by their training mean at prediction time. \textbf{LEACE}
\citep{belrose2023} and \textbf{INLP} \citep{ravfogel2020} erase $a$ from the
last hidden layer: LEACE by one closed-form projection, INLP by up to ten
rounds in which a linear classifier for $a$ is fitted and its direction
projected out. Both are fitted on audit-select, leave the output layer
unchanged, and are chosen by the same audit-stop rule (for INLP, over the
number of rounds). Finally, \textbf{group thresholds} \citep{hardt2016} set a
separate threshold for each group so that each group's validation true
positive rate equals the overall one. They need $a$ at prediction time and are
reported at their own operating point.

\textbf{Closest prior methods.} We ran FairPrune \citep{wu2022} and NeuFair
\citep{dasu2024} on the same trained models, with the same audit-select set
for their search and the same audit-stop rule ($\delta = 0.01$) for the final
choice. FairPrune ranks single weights by $\tfrac12\theta_i^2(H^{u}_{ii} -
\beta H^{p}_{ii})$, where $H^{u}$ and $H^{p}$ are the diagonals of the loss
Hessian in the unprivileged and privileged groups (estimated with Hutchinson's
method, 32 probes); the privileged group is the one with the lower audit loss.
Weights with the smallest score were pruned in steps of 2.5\% up to 50\%, with
the scores recomputed after each step and no fine-tuning, for $\beta \in
\{0.2, 0.33, 0.5, 1\}$; every point on every path was a candidate. NeuFair
searches over sets of hidden units to switch off by simulated annealing, with
the cost $\mathrm{EOD} + 3\,\mathrm{EOD}_0\,\mathbb{1}[F_1 < 0.98\,F_{1,0}]$,
single-unit moves, a logarithmic cooling schedule with the initial temperature
set as in the original work, at most a quarter of the units switched off, and
8000 steps in place of a time limit; its best mask was a candidate together
with the unedited model. Both were scored at the same base-rate threshold as
every other method.

\subsection{Metrics and noise floor}
\label{sec:metrics}
Each model gets one threshold, set on the audit sets so that the share
flagged equals the base rate. The primary metric is the equalized odds
difference,
\begin{equation}
\mathrm{EOD} = \max\big(|\mathrm{TPR}_1 - \mathrm{TPR}_0|,\
|\mathrm{FPR}_1 - \mathrm{FPR}_0|\big),
\end{equation}
on the test set, with AUROC as the guardrail. A finite test set gives a
positive EOD even without a true gap. We estimate this \emph{noise floor} by
permuting $a$ within each label stratum of the test set (200 permutations).
The method is meant for gaps clearly larger than their noise, and we take
three times the floor as the threshold. The five tasks were selected because,
in the models with the attribute as an input, their unedited gaps met this
threshold (ratios 3.4 to 11.0). Without the attribute as an input the gaps are
smaller and only three of the five meet it (Table~\ref{tab:data}); we report
all five and mark the other two. The full set of pre-specified configurations
is listed in the Supplementary Material.

Calibration is reported as the expected calibration error (ten equal-count
bins) in each group, calibration in the large in each group (mean score minus
observed rate) and the Brier score.

\subsection{Statistics}
\label{sec:stats}
Each configuration used 10 seeds, each with new splits and a new
initialization. The pre-specified primary test was a paired one-sided
Wilcoxon signed-rank test over seeds \citep{wilcoxon1945} of test EOD, for
targeted pruning against the unedited model and against random pruning with
the same rule, with Holm correction \citep{holm1979} over the ten tests of
each analysis (five tasks, two comparisons). Means are reported with 95\% $t$
intervals over seeds.

\textbf{Change of primary analysis.} Our plan stated that edited models never
see $a$ at prediction time, but in the configurations we first analysed $a$
was also an input to the network. A model that reads $a$ directly can be made
fairer simply by neutralizing that input, and the use of race as an input is
contested in medicine \citep{vyas2020}. After review we therefore made the
models \emph{without} $a$ as an input the primary analysis, with the same
method, rule, test and ten seeds, and report the original analysis with $a$ as
an input in full as a secondary analysis (Section~\ref{sec:withattr}). This
change was made after results for five of the ten seeds of the models without
$a$ had been seen, as a secondary analysis, so it is a deviation from the plan.
The comparisons with LEACE, INLP and neutralizing $a$ were also added after
review.

\subsection{Planted-bias benchmark and transfer}
To check that the scores find units that carry a gap, we built synthetic data
in which they are known. Twenty features determine the outcome through a
non-linear logistic model; a group label $a$ (share 30\% or 10\%) is
independent of the outcome, and four proxy features are noisy copies of $a$.
Each true positive with $a = 1$ is recorded as negative with probability
$\beta \in \{0, 0.2, 0.4\}$, and models are evaluated on the clean labels. A
plain network and a two-tower network were trained; in the two-tower network
$a$ and the proxies pass through their own tower (56 of 448 units), so every
unit of that tower is a known bias unit. The reference is an oracle model
trained on clean labels (10 seeds per setting). The audit splits had either
clean labels or the same biased labels as the training data; because they are
also used for early stopping and to set the threshold, the unedited model
differs slightly between the two. For transfer, edits chosen on
California data of the American Community Survey were applied unchanged to
Texas, New York and Florida.

\section{Data}

Table~\ref{tab:data} lists the five tasks. NHANES (10-year mortality)
\citep{zipf2013,nchs2022}, MEPS (high health care utilization)
\citep{cohen2009,bellamy2019} and BRFSS (diagnosed diabetes) \citep{cdc2021}
are public US health surveys; ACS Income and ACS Public Coverage are census
prediction tasks from the folktables package \citep{ding2021}. All are
public and need no credentialed access. In the primary analysis the group
attribute is not an input (for the two ACS tasks, neither race nor sex is); in
the secondary analysis it is.

\begin{table}[t]\centering\small
\caption{Prediction tasks. $n$: people. Inputs: columns after one-hot coding.
AUROC and EOD: unedited test means over 10 seeds. Noise: permutation noise
floor of the EOD. Primary: the group attribute is not an input; secondary: it
is. ACS PC: ACS Public Coverage. MEPS outcome: at least 10 visits in a year.}
\label{tab:data}
\setlength{\tabcolsep}{2.5pt}
\footnotesize
\begin{tabular}{llrlcccccccc}
\toprule
 & & & & \multicolumn{4}{c}{Primary} & \multicolumn{4}{c}{Secondary}\\
\cmidrule(lr){5-8}\cmidrule(lr){9-12}
Data & Outcome & $n$ & Groups & Inputs & AUROC & EOD & Noise & Inputs & AUROC & EOD & Noise\\
\midrule
NHANES & death, 10 years & 13,432 & Black / White & 71 & 0.875 & 0.116 & 0.034 & 73 & 0.877 & 0.163 & 0.035\\
MEPS & $\geq$10 visits & 20,048 & Black / White & 215 & 0.836 & 0.046 & 0.032 & 217 & 0.839 & 0.108 & 0.032\\
BRFSS & diabetes & 120,000 & Black / White & 92 & 0.829 & 0.062 & 0.021 & 94 & 0.830 & 0.230 & 0.021\\
ACS PC & public insurance & 86,600 & Black / White & 53 & 0.771 & 0.146 & 0.019 & 57 & 0.773 & 0.197 & 0.019\\
ACS Income & income $>$\$50k & 195,665 & women / men & 139 & 0.900 & 0.018 & 0.006 & 150 & 0.902 & 0.067 & 0.006\\
\bottomrule
\end{tabular}
\end{table}

\section{Results}

\subsection{Primary analysis: models without the attribute as an input}

\begin{figure}[t]\centering
\includegraphics[width=0.95\textwidth]{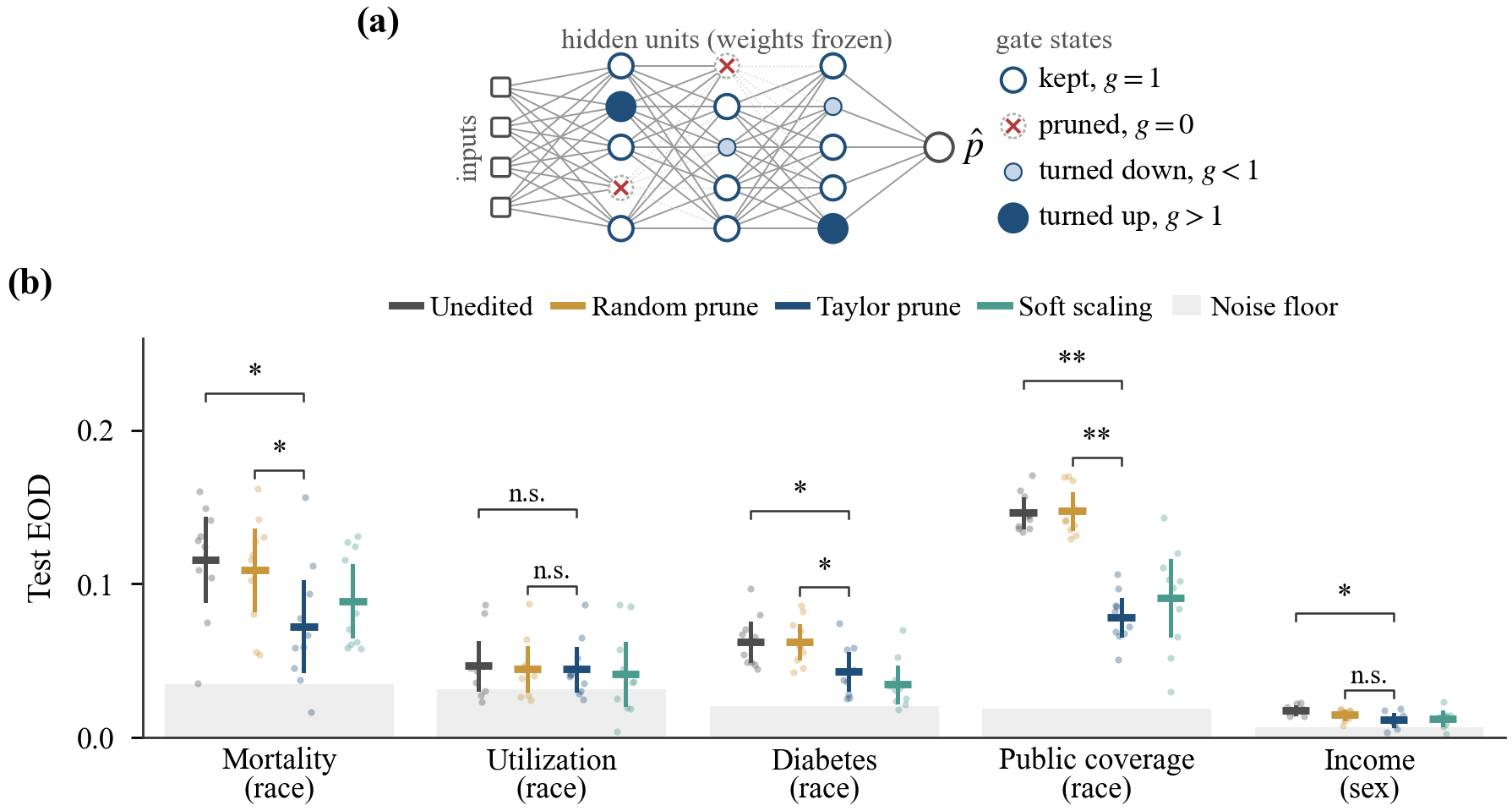}
\caption{(a) The gated network: an edit changes only the gate of each hidden
unit and leaves the weights fixed. (b) Primary analysis (the group attribute is
not an input). Test equalized odds difference (EOD) per seed (dots), mean and
95\% CI (crosses) over 10 seeds. Grey: permutation noise floor. Brackets:
one-sided Wilcoxon tests of targeted (Taylor) pruning against random pruning
with the same rule (inner) and against the unedited model (outer),
Holm-corrected over the ten tests; * $p < 0.05$, ** $p < 0.01$, n.s.\ not
significant.}
\label{fig:main}
\end{figure}

\begin{table}[t]\centering\footnotesize
\caption{Primary test (the group attribute is not an input). Floor: unedited
EOD divided by its permutation noise floor. Test EOD (mean over 10 seeds) for
the unedited model, random pruning with the same rule, targeted (Taylor)
pruning and soft scaling. Change: relative change from unedited for targeted
pruning. $\Delta$AUROC: change for targeted pruning. Seeds: seeds in which
targeted pruning gave a lower EOD than random pruning. $p$: Holm-corrected
one-sided Wilcoxon test against random pruning.}
\label{tab:main}
\setlength{\tabcolsep}{3.5pt}
\begin{tabular}{lccccccccc}
\toprule
Data & Floor & Unedited & Random & Targeted & Soft & Change & $\Delta$AUROC & Seeds & $p$\\
\midrule
NHANES & 3.4 & 0.116 & 0.109 & 0.072 & 0.089 & $-38\%$ & $-0.004$ & 8/10 & 0.049\\
MEPS & 1.5 & 0.046 & 0.045 & 0.044 & 0.041 & $-5\%$ & $0.000$ & 7/10 & 0.25\\
BRFSS & 3.0 & 0.062 & 0.062 & 0.043 & 0.034 & $-31\%$ & $-0.003$ & 9/10 & 0.034\\
ACS Public Coverage & 7.8 & 0.146 & 0.147 & 0.078 & 0.091 & $-47\%$ & $-0.009$ & 10/10 & 0.010\\
ACS Income & 2.8 & 0.018 & 0.015 & 0.011 & 0.012 & $-36\%$ & $-0.003$ & 6/10 & 0.13\\
\bottomrule
\end{tabular}
\end{table}

Without the attribute as an input, the unedited gaps were smaller than with it
(0.018 to 0.146, against 0.067 to 0.230; Table~\ref{tab:data}), and only three
tasks had a gap at least three times its noise floor: NHANES (3.4 times),
BRFSS (3.0) and ACS Public Coverage (7.8). On these three, targeted pruning
reduced the test EOD by 38\% on NHANES (0.116 to 0.072), 31\% on BRFSS (0.062
to 0.043) and 47\% on ACS Public Coverage (0.146 to 0.078), and beat both the
unedited model and random pruning with the same rule (Table~\ref{tab:main},
Figure~\ref{fig:main}b; 8, 9 and 10 of 10 seeds against random pruning, Holm
$p = 0.049$, $0.034$ and $0.010$). The mean AUROC cost was 0.003 to 0.009,
within the tolerance, though close to it on ACS Public Coverage. The edit
switched off 63 to 68 of the 448 units on average.

On the two tasks below the threshold the evidence was weaker, as the noise
floor predicts. On MEPS (1.5 times the floor) the edit left the gap almost
unchanged (0.046 to 0.044, $p = 0.25$). On ACS Income (2.8 times) it lowered
the gap from 0.018 to 0.011, which beat the unedited model (Holm $p = 0.016$)
but not random pruning (6 of 10 seeds, $p = 0.13$), because random pruning
itself lowered the gap there. Soft scaling gave a lower mean gap than targeted
pruning on MEPS (0.041) and BRFSS (0.034) and a higher one on NHANES (0.089)
and ACS Public Coverage (0.091).

\subsection{How much of the effect comes from the search}

Random pruning chosen by the same rule did not leave the gap exactly where it
was. The rule picks the candidate with the smallest gap on the audit-stop
split, so any pruning path, even a random one, gives it something to choose
from. In the primary analysis random pruning lowered the mean gap on NHANES
(0.116 to 0.109), MEPS (0.046 to 0.045) and ACS Income (0.018 to 0.015, a fall
of 18\%, uncorrected $p = 0.001$) and left it unchanged on BRFSS and ACS
Public Coverage. With the attribute as an input it lowered the mean gap
slightly on all five tasks, by 1\% to 5\% (Section~\ref{sec:withattr}). This
search effect was small next to the effect of targeting, except on ACS Income,
where the gap is close to its noise floor. It is the reason a matched random
control is needed: without it, the 18\% fall on ACS Income would have been
credited to the method.

Pruning by other scores helped less or not at all (Table~\ref{tab:all}).
Magnitude pruning, which removes the units with the smallest weights, had no
consistent effect (0.120, 0.041, 0.062, 0.141 and 0.018 against 0.116, 0.046,
0.062, 0.146 and 0.018 unedited), and with the attribute as an input it raised
the gap on NHANES (0.163 to 0.168), ACS Public Coverage (0.197 to 0.202) and
ACS Income (0.067 to 0.074), as compression studies would predict
\citep{hooker2020}. Scaling whole layers had no effect either (0.109, 0.049,
0.062, 0.144 and 0.017). Activation-difference pruning, which removes the
units whose mean activation differs most between the groups, lowered the gap,
but less than targeted pruning on NHANES (0.093 against 0.072, uncorrected
$p = 0.032$) and ACS Public Coverage (0.114 against 0.078, $p = 0.001$), and
about as much on the other three tasks. Units that encode group membership are
therefore not the same as units that cause unequal errors; the Taylor score
looks for the second directly.

The first-order Taylor score ranked units almost exactly as exhaustive
single-unit ablation did (Spearman 0.98 to 0.99 on every task), and the two
agreed on 81\% to 91\% of the top 5\% of units. Edits chosen with exact
ablation scores reached similar gaps (0.086, 0.052, 0.043, 0.073 and 0.010).
The edit is therefore cheap to compute: one forward and one backward pass
over the audit set per pruning step.

\subsection{Comparison with other methods}
\label{sec:compare}

\begin{table}[t]\centering\footnotesize
\caption{All methods in the primary analysis (the group attribute is not an
input). Test EOD (mean over 10 seeds), with the mean change in test AUROC in
brackets. Every edit, erasure and retrained model was chosen by the same
audit-stop rule. $^\ddagger$Group thresholds use the attribute at prediction
time and are reported at their own operating point. These comparisons were
not pre-specified.}
\label{tab:all}
\setlength{\tabcolsep}{3pt}
\begin{tabular}{lccccc}
\toprule
Method & NHANES & MEPS & BRFSS & ACS PC & ACS Inc.\\
\midrule
Unedited & 0.116 & 0.046 & 0.062 & 0.146 & 0.018\\
\addlinespace[2pt]\multicolumn{6}{l}{\emph{Unit editing}}\\
\quad Targeted pruning & 0.072 ($-0.004$) & 0.044 ($0.000$) & 0.043 ($-0.003$) & 0.078 ($-0.009$) & 0.011 ($-0.003$)\\
\quad Soft scaling & 0.089 ($-0.002$) & 0.041 ($-0.003$) & 0.034 ($-0.005$) & 0.091 ($-0.004$) & 0.012 ($-0.001$)\\
\quad Activation-difference pruning & 0.093 ($-0.004$) & 0.046 ($-0.003$) & 0.042 ($-0.004$) & 0.114 ($-0.009$) & 0.011 ($-0.003$)\\
\quad Magnitude pruning & 0.120 ($-0.002$) & 0.041 ($0.000$) & 0.062 ($0.000$) & 0.141 ($-0.005$) & 0.018 ($-0.001$)\\
\quad Random pruning & 0.109 ($-0.002$) & 0.045 ($-0.001$) & 0.062 ($-0.001$) & 0.147 ($-0.005$) & 0.015 ($-0.002$)\\
\addlinespace[2pt]\multicolumn{6}{l}{\emph{Closest prior methods}}\\
\quad FairPrune & 0.080 ($-0.008$) & 0.052 ($-0.009$) & 0.052 ($-0.008$) & 0.146 ($0.000$) & 0.013 ($-0.007$)\\
\quad NeuFair & 0.097 ($-0.002$) & 0.045 ($-0.001$) & 0.047 ($-0.002$) & 0.125 ($-0.003$) & 0.006 ($-0.004$)\\
\addlinespace[2pt]\multicolumn{6}{l}{\emph{Attribute erasure (last layer)}}\\
\quad LEACE & 0.090 ($0.000$) & 0.042 ($-0.001$) & 0.062 ($0.000$) & 0.146 ($0.000$) & 0.018 ($0.000$)\\
\quad INLP & 0.117 ($0.000$) & 0.044 ($0.000$) & 0.058 ($-0.004$) & 0.138 ($-0.002$) & 0.017 ($0.000$)\\
\addlinespace[2pt]\multicolumn{6}{l}{\emph{Retraining}}\\
\quad Last-layer retraining & 0.111 ($0.000$) & 0.048 ($-0.001$) & 0.059 ($0.000$) & 0.135 ($-0.004$) & 0.013 ($0.000$)\\
\quad Full fine-tuning & 0.081 ($-0.003$) & 0.035 ($-0.004$) & 0.031 ($-0.005$) & 0.056 ($-0.009$) & 0.012 ($-0.001$)\\
\quad Reweighing & 0.093 ($0.000$) & 0.047 ($-0.001$) & 0.054 ($0.000$) & 0.125 ($0.000$) & 0.012 ($-0.001$)\\
\quad Adversarial training & 0.070 ($-0.001$) & 0.039 ($-0.001$) & 0.053 ($0.000$) & 0.100 ($-0.003$) & 0.008 ($0.000$)\\
\addlinespace[2pt]\multicolumn{6}{l}{\emph{Decision rule}}\\
\quad Group thresholds$^\ddagger$ & 0.063 & 0.048 & 0.029 & 0.049 & 0.011\\
\bottomrule
\end{tabular}
\end{table}

Erasing the attribute from the last hidden layer did little
(Table~\ref{tab:all}). Applied in full, LEACE did lower the gap on BRFSS and
ACS Public Coverage (to 0.035 and 0.052), but it cost 0.039 and 0.065 AUROC,
so the rule rejected it in every seed and kept the unedited model; on NHANES,
where it cost no AUROC, it was kept in 8 of 10 seeds and reached 0.090. INLP
chose many rounds of projection but barely moved the gap. Targeted pruning
gave a lower gap than both on BRFSS and ACS Public Coverage (9 or 10 of 10
seeds, uncorrected $p \leq 0.005$). In these models, the information about the
group that leads to unequal errors could not be projected out of the last
layer without also removing information the prediction needs.

Among the methods that retrain the model, full fine-tuning on the same
objective gave lower gaps than targeted pruning on MEPS, BRFSS and ACS Public
Coverage (0.035, 0.031 and 0.056) and a similar gap on the other two, but it
changes every weight. Adversarial training was similar to targeted pruning on
NHANES and BRFSS, lower on MEPS and ACS Income, and higher on ACS Public
Coverage (0.100 against 0.078, uncorrected $p = 0.032$). Reweighing and
last-layer retraining moved the gap less. Group thresholds gave the lowest or
near-lowest gap on NHANES, BRFSS and ACS Public Coverage (0.063, 0.029 and
0.049), but they need the attribute at prediction time, which the primary
analysis is designed to avoid.

FairPrune and NeuFair, run on the same models and audit data and chosen by
the same rule, reached gaps similar to targeted pruning in the primary
analysis. On the three health surveys FairPrune gave 0.080, 0.052 and 0.052
and NeuFair 0.097, 0.045 and 0.047, against 0.072, 0.044 and 0.043 for
targeted pruning. Targeted pruning gave the lower gap in 6, 6 and 8 of 10
seeds against FairPrune and in 7, 5 and 7 against NeuFair, and none of these
differences was significant (uncorrected $p \geq 0.065$). FairPrune again
spent more of the accuracy budget, with a mean AUROC cost of 0.008 to 0.009
and a fall of more than 0.01 in 2 of 10 seeds on NHANES and on MEPS.
On ACS Public Coverage no FairPrune candidate passed the stopping rule, so the
unedited model was kept in every seed (0.146), and the rule kept NeuFair's edit
in only 3 of 10 seeds (mean 0.125); targeted pruning (0.078) gave a lower gap
than both (10 and 9 of 10 seeds, uncorrected $p = 0.001$ and $0.005$).
On ACS Income, where the gap was below three times its noise floor, NeuFair
gave a lower gap than targeted pruning in all 10 seeds (0.006 against 0.011,
uncorrected $p = 0.001$), and FairPrune a similar one (0.013).
The main difference was cost: on the same CPU, targeted pruning took 1 to 19
seconds per run, NeuFair 72 to 687 seconds and FairPrune 106 to 889 seconds on
the health surveys.

\subsection{Who gains and who loses}

\begin{table}[t]\centering\footnotesize
\caption{Per-group error rates and calibration in the primary analysis (the
group attribute is not an input), test means over 10 seeds. Group 1: Black
participants (women for ACS Income); group 0: White participants (men). ECE:
expected calibration error (10 equal-count bins). Cal.: mean score minus
observed rate (calibration in the large).}
\label{tab:groups}
\setlength{\tabcolsep}{3pt}
\begin{tabular}{llccccccccc}
\toprule
 & & \multicolumn{2}{c}{TPR} & \multicolumn{2}{c}{FPR} & \multicolumn{2}{c}{ECE} & \multicolumn{2}{c}{Cal.} & \\
\cmidrule(lr){3-4}\cmidrule(lr){5-6}\cmidrule(lr){7-8}\cmidrule(lr){9-10}
Data & Model & 1 & 0 & 1 & 0 & 1 & 0 & 1 & 0 & Brier\\
\midrule
NHANES & Unedited & 0.59 & 0.70 & 0.12 & 0.12 & 0.045 & 0.022 & $+0.016$ & $-0.007$ & 0.120\\
 & Targeted & 0.62 & 0.69 & 0.13 & 0.11 & 0.055 & 0.059 & $+0.034$ & $-0.015$ & 0.126\\
 & Soft & 0.60 & 0.69 & 0.13 & 0.11 & 0.051 & 0.025 & $+0.021$ & $-0.013$ & 0.122\\
\addlinespace[2pt]
MEPS & Unedited & 0.56 & 0.58 & 0.09 & 0.13 & 0.030 & 0.035 & $+0.022$ & $-0.025$ & 0.124\\
 & Targeted & 0.57 & 0.58 & 0.10 & 0.13 & 0.048 & 0.052 & $+0.031$ & $-0.030$ & 0.126\\
 & Soft & 0.58 & 0.57 & 0.10 & 0.12 & 0.032 & 0.037 & $+0.027$ & $-0.032$ & 0.124\\
\addlinespace[2pt]
BRFSS & Unedited & 0.49 & 0.43 & 0.13 & 0.08 & 0.036 & 0.012 & $-0.035$ & $+0.006$ & 0.094\\
 & Targeted & 0.46 & 0.42 & 0.12 & 0.09 & 0.046 & 0.026 & $-0.037$ & $+0.015$ & 0.096\\
 & Soft & 0.45 & 0.42 & 0.11 & 0.09 & 0.052 & 0.007 & $-0.052$ & $+0.002$ & 0.095\\
\addlinespace[2pt]
ACS PC & Unedited & 0.74 & 0.59 & 0.34 & 0.22 & 0.049 & 0.017 & $-0.047$ & $+0.001$ & 0.181\\
 & Targeted & 0.67 & 0.59 & 0.27 & 0.23 & 0.078 & 0.030 & $-0.077$ & $+0.020$ & 0.185\\
 & Soft & 0.69 & 0.60 & 0.28 & 0.22 & 0.070 & 0.014 & $-0.070$ & $+0.009$ & 0.183\\
\addlinespace[2pt]
ACS Income & Unedited & 0.77 & 0.79 & 0.14 & 0.16 & 0.019 & 0.027 & $+0.017$ & $-0.025$ & 0.126\\
 & Targeted & 0.79 & 0.78 & 0.16 & 0.16 & 0.030 & 0.037 & $+0.026$ & $-0.034$ & 0.128\\
 & Soft & 0.79 & 0.78 & 0.15 & 0.15 & 0.032 & 0.028 & $+0.031$ & $-0.027$ & 0.127\\
\bottomrule
\end{tabular}
\end{table}

A smaller gap can come from helping one group or from harming the other, so
Table~\ref{tab:groups} gives each group's rates. On NHANES the edit closed the
gap mainly by raising the true positive rate of Black participants (0.59 to
0.62) while the rate of White participants hardly changed (0.70 to 0.69),
which is the pattern one would want. On ACS Public Coverage the model had
flagged Black respondents more often at both rates, and the edit lowered both
(true positive rate 0.74 to 0.67, false positive rate 0.34 to 0.27), so fewer
Black respondents who held public coverage were flagged, and fewer who did not.
On BRFSS the edit lowered the true positive rate of both groups (0.49 to 0.46
for Black and 0.43 to 0.42 for White adults), a small case of levelling down:
the gap closed mostly because more Black adults with diabetes were missed. The
same pattern was stronger in the models with the attribute as an input, where
the true positive rate of Black adults on BRFSS fell from 0.63 to 0.51 and that
of Black respondents on ACS Public Coverage from 0.79 to 0.62.

The edits made calibration modestly worse. After targeted pruning the
expected calibration error rose in both groups on every task, by 0.01 to 0.04, and the Brier score rose by
0.002 to 0.006. On ACS Public Coverage, the model already under-predicted for
Black respondents, and the edit widened this from $-0.047$ to $-0.077$; with
the attribute as an input it went from 0.000 to $-0.109$. Soft scaling usually
changed calibration less than pruning. These changes are expected when error
rates are equalized between groups with different base rates
\citep{kleinberg2017,pleiss2017}, and they are discussed in
Section~\ref{sec:discussion}.

\subsection{Secondary analysis: the attribute as an input}
\label{sec:withattr}
\label{sec:prior}

\begin{table}[t]\centering\footnotesize
\caption{Secondary analysis (the group attribute is also an input), all
methods. Test EOD (mean over 10 seeds), with the mean change in test AUROC in
brackets. $^\dagger$No FairPrune candidate passed the stopping rule on ACS
Public Coverage, so the unedited model was kept in every seed.
$^\ddagger$Reported at its own operating point. $^\S$The attribute inputs are
replaced by their training mean; no search.}
\label{tab:withattr}
\setlength{\tabcolsep}{3pt}
\begin{tabular}{lccccc}
\toprule
Method & NHANES & MEPS & BRFSS & ACS PC & ACS Inc.\\
\midrule
Unedited & 0.163 & 0.108 & 0.230 & 0.197 & 0.067\\
\addlinespace[2pt]\multicolumn{6}{l}{\emph{Unit editing}}\\
\quad Targeted pruning & 0.088 ($-0.003$) & 0.059 ($-0.002$) & 0.096 ($-0.004$) & 0.033 ($-0.007$) & 0.018 ($-0.004$)\\
\quad Soft scaling & 0.092 ($-0.004$) & 0.044 ($-0.002$) & 0.035 ($-0.003$) & 0.051 ($-0.004$) & 0.022 ($-0.002$)\\
\quad Activation-difference pruning & 0.102 ($-0.004$) & 0.062 ($-0.003$) & 0.087 ($-0.004$) & 0.115 ($-0.007$) & 0.010 ($-0.005$)\\
\quad Magnitude pruning & 0.168 ($-0.003$) & 0.101 ($0.000$) & 0.225 ($0.000$) & 0.202 ($-0.004$) & 0.074 ($-0.003$)\\
\quad Random pruning & 0.158 ($-0.003$) & 0.106 ($-0.001$) & 0.227 ($-0.001$) & 0.187 ($-0.006$) & 0.064 ($-0.002$)\\
\addlinespace[2pt]\multicolumn{6}{l}{\emph{Closest prior methods}}\\
\quad FairPrune & 0.130 ($-0.009$) & 0.067 ($-0.010$) & 0.161 ($-0.008$) & 0.197$^\dagger$ ($0.000$) & 0.034 ($-0.008$)\\
\quad NeuFair & 0.088 ($-0.005$) & 0.083 ($-0.001$) & 0.085 ($-0.004$) & 0.088 ($-0.006$) & 0.007 ($-0.004$)\\
\addlinespace[2pt]\multicolumn{6}{l}{\emph{Attribute erasure (last layer)}}\\
\quad LEACE & 0.092 ($-0.001$) & 0.108 ($0.000$) & 0.201 ($-0.001$) & 0.197 ($0.000$) & 0.070 ($-0.001$)\\
\quad INLP & 0.163 ($0.000$) & 0.106 ($-0.001$) & 0.230 ($0.000$) & 0.193 ($0.000$) & 0.067 ($0.000$)\\
\addlinespace[2pt]\multicolumn{6}{l}{\emph{Retraining}}\\
\quad Last-layer retraining & 0.144 ($-0.003$) & 0.062 ($-0.004$) & 0.134 ($-0.005$) & 0.094 ($-0.006$) & 0.011 ($-0.001$)\\
\quad Full fine-tuning & 0.084 ($-0.005$) & 0.036 ($-0.005$) & 0.029 ($-0.004$) & 0.069 ($-0.005$) & 0.025 ($-0.002$)\\
\quad Reweighing & 0.096 ($-0.001$) & 0.057 ($-0.005$) & 0.032 ($-0.002$) & 0.057 ($-0.003$) & 0.009 ($-0.001$)\\
\quad Adversarial training & 0.072 ($-0.002$) & 0.050 ($-0.003$) & 0.030 ($-0.002$) & 0.064 ($-0.002$) & 0.027 ($-0.001$)\\
\addlinespace[2pt]\multicolumn{6}{l}{\emph{Decision rule}}\\
\quad Group thresholds$^\ddagger$ & 0.059 & 0.051 & 0.026 & 0.063 & 0.011\\
\addlinespace[2pt]\multicolumn{6}{l}{\emph{Attribute input}}\\
\quad Attribute set to its mean$^\S$ & 0.093 ($-0.001$) & 0.036 ($-0.004$) & 0.054 ($-0.001$) & 0.130 ($-0.001$) & 0.017 ($-0.003$)\\
\bottomrule
\end{tabular}
\end{table}

When the network also took the attribute as an input, which was the analysis
we first pre-specified, the unedited gaps were larger (0.067 to 0.230) and all
five were 3.4 to 11.0 times their noise floor. Targeted pruning reduced them
by 46\% on NHANES (0.163 to 0.088), 45\% on MEPS (0.108 to 0.059), 58\% on
BRFSS (0.230 to 0.096), 83\% on ACS Public Coverage (0.197 to 0.033) and 73\%
on ACS Income (0.067 to 0.018), at an AUROC cost of 0.002 to 0.007, and beat
both the unedited model and random pruning in 9 or 10 of 10 seeds on every
task (Holm $p = 0.010$ for all ten tests; Table~\ref{tab:withattr}).

Much of this, however, can be had more simply. Replacing the attribute inputs
by their training mean gave gaps of 0.093, 0.036, 0.054, 0.130 and 0.017,
lower than targeted pruning on MEPS (uncorrected $p = 0.014$) and BRFSS (9 of 10
seeds, $p = 0.002$), similar on NHANES and ACS Income, and much higher only on
ACS Public Coverage (0.130 against 0.033, 10 of 10 seeds). The large
reductions in this analysis should therefore not be read as what the method
adds when the attribute is an input; for such models, neutralizing the input
is the first thing to try, and an edit is worth considering mainly where, as
on ACS Public Coverage, the gap also runs through other features.

\begin{figure}[t]\centering
\includegraphics[width=\textwidth]{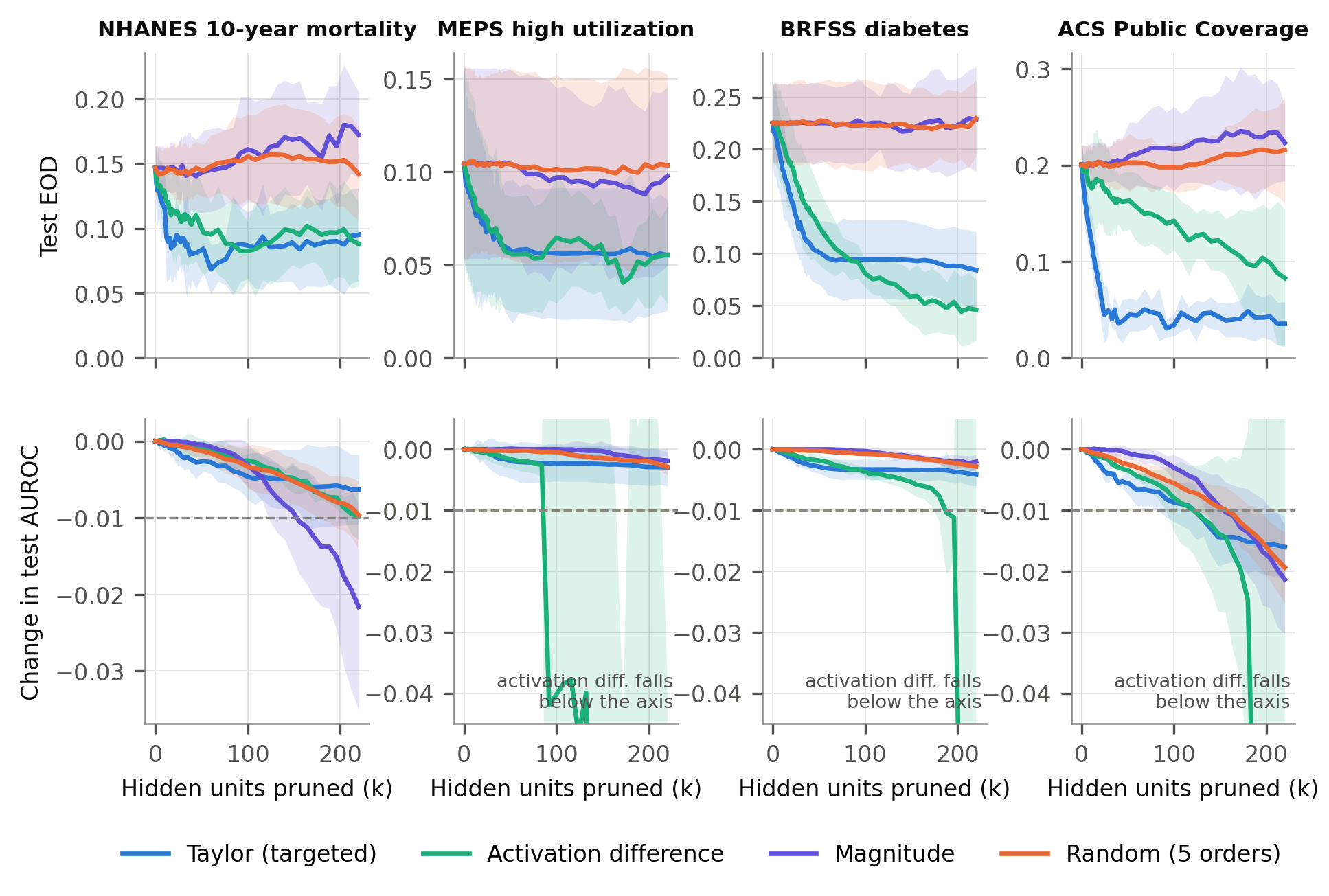}
\caption{Full pruning paths without a stopping rule, models with the
attribute as an input. Test EOD (top) and change in test AUROC (bottom) as
hidden units are removed in the order given by each score. Bands: 95\% CI over
5 seeds (random: 5 orders per seed). Dashed line: the 0.01 AUROC tolerance.}
\label{fig:paths}
\end{figure}

Full pruning paths without a stopping rule (Figure~\ref{fig:paths}, models
with the attribute as an input, 5 seeds) showed that most of the gain came
from a small number of units. With 20 units removed, targeted pruning had cut
the gap by 41\% on NHANES, 31\% on MEPS, 33\% on BRFSS and 62\% on ACS Public
Coverage; with 40 units, by 45\%, 42\%, 51\% and 82\%, at an AUROC cost of at
most 0.003 on the three health surveys. Random orderings left the gap almost
unchanged at every depth.

In this setting FairPrune lowered the gap on four tasks, but less than
targeted pruning: targeted pruning gave a lower EOD in 8 of 10 seeds on NHANES
($p = 0.010$), BRFSS ($p = 0.020$) and ACS Income ($p = 0.027$), and in 6 of 10
on MEPS ($p = 0.35$, not significant; one-sided Wilcoxon, Holm within each
task). FairPrune spent more of the accuracy budget (mean AUROC cost 0.008 to
0.010) and its test AUROC fell by more than 0.01 in 4 of 10 seeds on NHANES
and on MEPS. On ACS Public Coverage, every FairPrune candidate failed the
stopping rule, so the unedited model was kept. NeuFair was the stronger
comparator: its mean gap was close to that of targeted pruning on NHANES
(0.088 against 0.088), lower on BRFSS (0.085 against 0.096) and ACS Income
(0.007 against 0.018), and higher on MEPS (0.083 against 0.059, $p = 0.003$)
and ACS Public Coverage (0.088 against 0.033, $p = 0.053$). It switched off
110 to 112 of 448 units when its edit was kept, close to its cap of 112,
against 62 to 82 for targeted pruning, and took 71 to 1168 seconds per run,
against 106 to 1605 seconds for FairPrune and a median of 1 to 16 seconds
for targeted pruning.

\subsection{The edit recovers planted bias when the audit labels are clean}

\begin{figure}[t]\centering
\includegraphics[width=\textwidth]{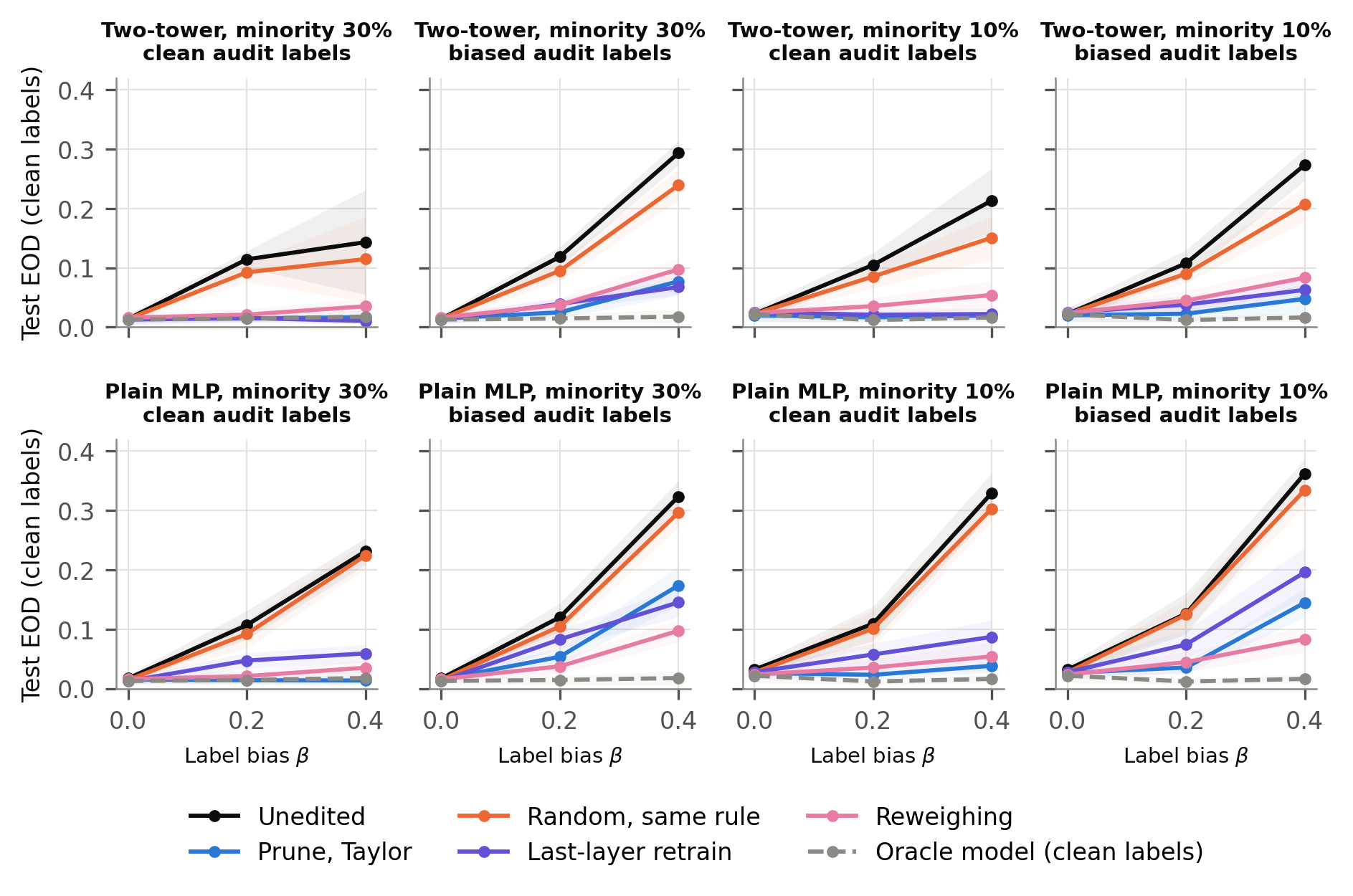}
\caption{Planted-bias benchmark. Test EOD on clean labels as the label bias
$\beta$ grows, for a two-tower network with a known attribute tower (top) and
a plain network (bottom), with a 30\% or 10\% group share and clean or biased
audit labels. The audit labels are also used for early stopping and to set the
threshold, so the unedited model differs between the clean and biased columns.
Bands: 95\% CI over 10 seeds.}
\label{fig:synthetic}
\end{figure}

On the planted-bias benchmark (Figure~\ref{fig:synthetic}; 10 seeds per
setting), the unedited model's gap grew with the label bias, to 0.14 to 0.36 at
$\beta = 0.4$, while the oracle model trained on clean labels stayed at 0.012
to 0.022. With clean audit labels, targeted pruning brought the gap to within
0.01 of the oracle in all four biased settings of the two-tower network and in
two of the four of the plain network (for example from 0.231 to 0.014 in the
plain network with a 30\% group share and $\beta = 0.4$). In the plain network
with a 10\% group share it stayed above the oracle (0.023 against 0.012 at
$\beta = 0.2$ and 0.038 against 0.016 at $\beta = 0.4$). AUROC on the clean
labels fell by at most 0.007, and rose slightly at the highest bias with a 30\%
share because the removed units carried the label bias. Without bias
($\beta = 0$) the edited model stayed at the oracle level.

In the two-tower network, 30\% of the units pruned with clean audit labels lay
in the attribute tower (22\% to 47\% across settings), against 12.5\% expected
by chance and about 10\% when there was no bias to find. About a tenth of the
tower was pruned, so a few of its most influential units were enough to reach
the oracle gap. Random pruning chosen by the same rule also lowered the gap in
this network, because one random unit in eight lies in the tower: at
$\beta = 0.4$ from 0.213 to 0.151 with a 10\% share and from 0.143 to 0.115
with a 30\% share, against 0.020 and 0.017 for targeted pruning. In the plain
network random pruning changed the gap by less than 0.03 in every setting.

When the audit labels carried the same bias as the training labels, the edit
removed only part of the gap. At $\beta = 0.4$ it reached 0.048 and 0.077 in the
two-tower network (10\% and 30\% share) and 0.145 and 0.174 in the plain
network, against an oracle of 0.016 to 0.018. In the plain network reweighing
did better (0.083 and 0.097; the edit was lower in 0 and 1 of 10 seeds,
two-sided Wilcoxon $p = 0.002$ and 0.004), while in the two-tower network the
edit was lower than reweighing in 8 and 6 of 10 seeds ($p = 0.08$ and 0.23).
An edit chosen on an audit set can only remove the part of the bias that the
audit labels show.

\subsection{Robustness}
\label{sec:robust}
The checks in this section were run on the models with the attribute as an
input, except where stated.

\paragraph{Transfer to new populations.} Edits chosen on California data and
applied unchanged to Texas, New York and Florida kept most of their effect
(Table~\ref{tab:shift}). The ACS Public Coverage gap of 0.191 to 0.206 in
these states fell to 0.041 to 0.071, and the ACS Income gap of 0.087 to 0.098
fell to 0.008 to 0.025. Random pruning changed the gap little in any state.

\begin{table}[t]\centering\small
\caption{Transfer. Edits chosen on California data and applied unchanged to
three other states. Test EOD (AUROC in brackets), mean over seeds.}
\label{tab:shift}
\setlength{\tabcolsep}{3.5pt}
\begin{tabular}{llcccc}
\toprule
Data & Method & California & Texas & New York & Florida\\
\midrule
ACS Income & Unedited & 0.066 (0.903) & 0.087 (0.885) & 0.088 (0.882) & 0.098 (0.875)\\
 & Targeted pruning & 0.015 (0.898) & 0.025 (0.878) & 0.014 (0.876) & 0.008 (0.868)\\
 & Soft scaling & 0.024 (0.901) & 0.025 (0.880) & 0.015 (0.881) & 0.009 (0.871)\\
 & Random pruning & 0.065 (0.902) & 0.084 (0.883) & 0.086 (0.881) & 0.094 (0.873)\\
\midrule
ACS Public Coverage & Unedited & 0.191 (0.770) & 0.191 (0.797) & 0.205 (0.794) & 0.206 (0.784)\\
 & Targeted pruning & 0.025 (0.765) & 0.054 (0.784) & 0.041 (0.788) & 0.071 (0.772)\\
 & Soft scaling & 0.049 (0.768) & 0.059 (0.790) & 0.050 (0.789) & 0.077 (0.777)\\
 & Random pruning & 0.183 (0.766) & 0.177 (0.790) & 0.202 (0.787) & 0.194 (0.777)\\
\bottomrule
\end{tabular}
\end{table}

\paragraph{Agreement between audit and test data.} The relative fall in the
smooth gap on the audit-stop set, which chose the edit, matched the fall on
the test set: $-55\%$ against $-51\%$ on NHANES, $-49\%$ against $-47\%$ on
MEPS, $-71\%$ against $-71\%$ on BRFSS, $-96\%$ against $-92\%$ on ACS Public
Coverage and $-97\%$ against $-94\%$ on ACS Income. In the primary analysis,
where the gaps were smaller, the audit split overstated the gain on some
tasks: $-41\%$ against $-27\%$ on NHANES, $-26\%$ against $-16\%$ on MEPS,
$-51\%$ against $-47\%$ on BRFSS, $-54\%$ against $-54\%$ on ACS Public
Coverage and $-87\%$ against $-79\%$ on ACS Income. Choosing the edit on an
audit split favours candidates that look good there by chance, and the smaller
the gap the larger this effect; this is why the test split is used only once
and why the random control is chosen the same way.

\paragraph{Stable effect.} Re-running the edit on 20 bootstrap resamples of
the audit set gave unit sets that overlapped four to eight times more than
random sets of the same size (mean Jaccard 0.37 to 0.69 against 0.08 to
0.11), and the rule chose an edit in every resample.

\paragraph{Settings and architectures.} On ACS Income, targeted pruning cut
the gap by 0.048 to 0.059 for every trade-off weight $\lambda$ from 1 to 30,
every AUROC tolerance from 0.005 to 0.05, every re-scoring step from 1 to 16
units, every cap on the share of pruned units, and five architectures from
two layers of (64, 32) to five layers of 128 units, with an AUROC loss below
0.01 in every setting.

\paragraph{Other attributes and group shares.} With sex as the attribute,
targeted pruning reduced the gap by 44\% on MEPS and 54\% on BRFSS (5 of 5
seeds against both comparators, $p = 0.031$). With race as the attribute on
ACS Income, it reduced the gap by 66\% (5 of 5 seeds). On MEPS, it reduced the
gap at every share of the group of concern in training, from 50\% down to 1\%.

\section{Discussion}
\label{sec:discussion}

In models that do not take the group attribute as an input, editing a small
set of hidden units reduced the gap in error rates by about a third to a half
on the three tasks whose gap was clearly above sampling noise, at a small
cost in discrimination and without retraining. The comparison that carries
this conclusion is the one with random edits chosen by exactly the same rule
and accuracy budget. Those edits lowered the gap a little on some tasks, which
is the effect of searching for the best-looking candidate, but much less than
targeted edits did on these three tasks. Where the gap was close to the noise
floor (MEPS, ACS Income), the edit could not be told apart from the random
control. When the attribute was also an input, the reductions were larger,
but much of them could be had by simply replacing the attribute input with its
mean.

The correction was concentrated. A first-order score found the relevant units
as well as exhaustive ablation did, most of the effect came from a few dozen
of the 448 units, and on the planted benchmark the edit went preferentially to
the units known to carry the bias. An edit is therefore cheap to compute and
easy to audit: it is a list of gate values that can be stored, reviewed and
removed without touching the trained weights. Other ways of editing a trained
model did less. Erasing the attribute from the last layer with LEACE or INLP
either cost too much discrimination or barely moved the gap, and scores that
target units encoding the attribute, rather than units that cause unequal
errors, closed less of it. FairPrune and NeuFair moved the gap as well, which
suggests that the three methods find related structure, but both cost one to
two orders of magnitude more computation. Full fine-tuning and adversarial
training sometimes closed more of the gap, at the price of changing every
weight and so, for a validated model, of validating it again.

\paragraph{Who gains and who loses.} A smaller gap is not by itself an
improvement \citep{zietlow2022,mittelstadt2023}. On NHANES the edit closed the
gap mainly by detecting more deaths among Black participants, which helps the
group that was worse served. On BRFSS it closed the gap partly by detecting
fewer cases of diabetes among Black adults, who had been flagged more often;
in the models with the attribute as an input this fall was large (true positive
rate 0.63 to 0.51). On ACS Public Coverage it lowered both error rates of
Black respondents. Whether such changes are acceptable depends on what the
prediction is used for, and they should be reported per group, as in
Table~\ref{tab:groups}, so that the people who use the model can weigh them.
The direction of the change was the same for every method that moved the gap,
so it is set by the data and the criterion rather than by the editing method.

\paragraph{Which criterion.} We equalized error rates. When base rates differ
between groups, a model cannot in general have equal error rates and be
calibrated within each group at the same time
\citep{kleinberg2017,chouldechova2017}, and our edits did make calibration
modestly worse, most clearly on ACS Public Coverage, where scores for Black
respondents became more under-predicted. Which property matters more depends
on how the score is used. For screening, where a positive prediction leads to
a test or a visit, unequal true positive rates mean unequal access to that
test, and equal error rates are a natural target. For allocating a scarce
resource by risk, or for reporting a probability to a patient or clinician,
calibration within each group matters more, and an edit that worsens it may do
more harm than the gap it closes. Recalibrating the edited model as a whole
does not remove differences in calibration between groups, so where calibrated
scores are needed, calibration should be checked per group after any edit.

\paragraph{When to use such an edit.} Our results suggest that unit editing
is worth considering under four conditions: the model has already been
validated, so that retraining it would mean validating it again
\citep{fda2019,fda2024pccp}; retraining is costly or not possible, for example
because the training data are no longer available; a labelled audit set with
the group attribute can be collected; and the gap is well above its noise
floor, here at least three times. If the attribute is an input to the model,
the first thing to try is to neutralize that input. If the attribute may be
used at prediction time, group thresholds are a simpler alternative
\citep{hardt2016}. Whatever is used, the edit should be chosen on a held-out
audit split under a fixed accuracy tolerance, reported next to a random edit
chosen by the same rule, and accompanied by per-group error rates and
calibration.

\section{Limitations}

We studied multilayer perceptrons on tabular data, one binary group attribute
at a time, and the equalized odds criterion. Whether the same picture holds
for convolutional or transformer models, for images and text, for several or
intersecting groups, and for other criteria remains to be tested. Because
networks spread features over many units \citep{elhage2022}, edits of whole
units are imprecise, and the moderate size of the reductions in the primary
analysis may partly reflect this.

The objective sums the gaps in mean scores, while the reported metric is the
larger of the gaps in rates at one threshold, and every comparator was chosen
by the same smooth gap; this may favour our method over methods built for
other objectives. The edit needs a labelled audit set with the group
attribute (here 20\% of the data, split into two halves), and it is meant for
gaps well above their noise floor: without the attribute as an input, only
three of our five tasks met our threshold of three times the floor, and on the
other two the edit could not be distinguished from the random control.
Selecting the edit on an audit split also overstated its effect when the gap
was small.

The primary analysis was changed after review, after results for half of its
seeds had been seen, and the comparisons with LEACE, INLP, neutralizing the
attribute, FairPrune and NeuFair were not pre-specified. The secondary
analyses of transfer, stability and sensitivity were run on the models with
the attribute as an input and some on five seeds, and the planted benchmark
uses a simple, known form of label bias. On that benchmark the edit removed
only part of the bias when the audit labels carried it too, so it depends on
audit labels that reflect the true outcome. FairPrune and NeuFair were adapted to
our models and audit splits, and some choices that their papers leave open
(how the Hessian diagonal is computed, the search budget) were made by us, so
their results here may differ from those in their original settings. Finally,
none of the edited models was tested in a clinical setting.

\section{Conclusion}
In risk models that do not take the group attribute as an input, targeted
editing of hidden units reduced the gap in error rates by about a third to a
half on the tasks where the gap was clearly above sampling noise, for a small
loss in discrimination, while random edits chosen by the same rule did much
less. The edit is found by a single backward pass, is about as effective as
FairPrune and NeuFair at a small fraction of their cost, recovers most planted bias
when the audit labels are clean, and transfers to new populations, but it can close a gap by serving one group
worse and it makes calibration somewhat worse. We think unit-level editing is
worth considering when a validated model cannot easily be retrained, provided
each edit is reported with a noise-floor check, a matched random control, and
per-group error rates and calibration.

\section*{Declarations}
\paragraph{Data availability.} All data are public: NHANES and the NHANES
linked mortality files, MEPS, BRFSS and the American Community Survey (via
folktables).
\paragraph{Code availability.} The code, the pre-registration and per-seed
results will be released with the paper.
\paragraph{Pre-registration.} The hypothesis, endpoint, test, guardrail and all
hyperparameters were written down before any multi-seed run. The main
deviation, making the models without the group attribute as an input the
primary analysis, is described in Section~\ref{sec:stats}; other deviations
are listed in the Supplementary Material.

\bibliographystyle{unsrtnat}
\bibliography{refs}

@inproceedings{hardt2016,
  author    = {Hardt, Moritz and Price, Eric and Srebro, Nati},
  title     = {Equality of Opportunity in Supervised Learning},
  booktitle = {Advances in Neural Information Processing Systems},
  volume    = {29},
  publisher = {Curran Associates, Inc.},
  year      = {2016},
  url       = {https://proceedings.neurips.cc/paper_files/paper/2016/hash/6a9659feb1216f14f7384ba499518b38-Abstract.html}
}

@article{kamiran2012,
  author  = {Kamiran, Faisal and Calders, Toon},
  title   = {Data Preprocessing Techniques for Classification without Discrimination},
  journal = {Knowledge and Information Systems},
  volume  = {33},
  number  = {1},
  pages   = {1--33},
  year    = {2012},
  doi     = {10.1007/s10115-011-0463-8}
}

@inproceedings{zhang2018,
  author    = {Zhang, Brian Hu and Lemoine, Blake and Mitchell, Margaret},
  title     = {Mitigating Unwanted Biases with Adversarial Learning},
  booktitle = {Proceedings of the 2018 AAAI/ACM Conference on AI, Ethics, and Society (AIES)},
  pages     = {335--340},
  publisher = {ACM},
  year      = {2018},
  doi       = {10.1145/3278721.3278779}
}

@inproceedings{agarwal2018,
  author    = {Agarwal, Alekh and Beygelzimer, Alina and Dud{\'\i}k, Miroslav and Langford, John and Wallach, Hanna},
  title     = {A Reductions Approach to Fair Classification},
  booktitle = {Proceedings of the 35th International Conference on Machine Learning},
  series    = {Proceedings of Machine Learning Research},
  volume    = {80},
  pages     = {60--69},
  publisher = {PMLR},
  year      = {2018},
  url       = {https://proceedings.mlr.press/v80/agarwal18a.html}
}

@inproceedings{kleinberg2017,
  author    = {Kleinberg, Jon and Mullainathan, Sendhil and Raghavan, Manish},
  title     = {Inherent Trade-Offs in the Fair Determination of Risk Scores},
  booktitle = {8th Innovations in Theoretical Computer Science Conference (ITCS 2017)},
  editor    = {Papadimitriou, Christos H.},
  series    = {Leibniz International Proceedings in Informatics (LIPIcs)},
  volume    = {67},
  pages     = {43:1--43:23},
  publisher = {Schloss Dagstuhl--Leibniz-Zentrum f{\"u}r Informatik},
  year      = {2017},
  doi       = {10.4230/LIPIcs.ITCS.2017.43}
}

@article{chouldechova2017,
  author  = {Chouldechova, Alexandra},
  title   = {Fair Prediction with Disparate Impact: A Study of Bias in Recidivism Prediction Instruments},
  journal = {Big Data},
  volume  = {5},
  number  = {2},
  pages   = {153--163},
  year    = {2017},
  doi     = {10.1089/big.2016.0047}
}

@inproceedings{kirichenko2023,
  author    = {Kirichenko, Polina and Izmailov, Pavel and Wilson, Andrew Gordon},
  title     = {Last Layer Re-Training is Sufficient for Robustness to Spurious Correlations},
  booktitle = {International Conference on Learning Representations (ICLR)},
  year      = {2023},
  url       = {https://openreview.net/forum?id=Zb6c8A-Fghk},
  note      = {arXiv:2204.02937}
}

@inproceedings{ding2021,
  author    = {Ding, Frances and Hardt, Moritz and Miller, John and Schmidt, Ludwig},
  title     = {Retiring Adult: New Datasets for Fair Machine Learning},
  booktitle = {Advances in Neural Information Processing Systems},
  volume    = {34},
  pages     = {6478--6490},
  publisher = {Curran Associates, Inc.},
  year      = {2021},
  url       = {https://proceedings.neurips.cc/paper_files/paper/2021/hash/32e54441e6382a7fbacbbbaf3c450059-Abstract.html}
}

@article{obermeyer2019,
  author  = {Obermeyer, Ziad and Powers, Brian and Vogeli, Christine and Mullainathan, Sendhil},
  title   = {Dissecting Racial Bias in an Algorithm Used to Manage the Health of Populations},
  journal = {Science},
  volume  = {366},
  number  = {6464},
  pages   = {447--453},
  year    = {2019},
  doi     = {10.1126/science.aax2342}
}

@article{seyyedkalantari2021,
  author  = {Seyyed-Kalantari, Laleh and Zhang, Haoran and McDermott, Matthew B. A. and Chen, Irene Y. and Ghassemi, Marzyeh},
  title   = {Underdiagnosis Bias of Artificial Intelligence Algorithms Applied to Chest Radiographs in Under-Served Patient Populations},
  journal = {Nature Medicine},
  volume  = {27},
  number  = {12},
  pages   = {2176--2182},
  year    = {2021},
  doi     = {10.1038/s41591-021-01595-0}
}

@article{rajkomar2018,
  author  = {Rajkomar, Alvin and Hardt, Michaela and Howell, Michael D. and Corrado, Greg and Chin, Marshall H.},
  title   = {Ensuring Fairness in Machine Learning to Advance Health Equity},
  journal = {Annals of Internal Medicine},
  volume  = {169},
  number  = {12},
  pages   = {866--872},
  year    = {2018},
  doi     = {10.7326/M18-1990}
}

@article{vyas2020,
  author  = {Vyas, Darshali A. and Eisenstein, Leo G. and Jones, David S.},
  title   = {Hidden in Plain Sight: Reconsidering the Use of Race Correction in Clinical Algorithms},
  journal = {New England Journal of Medicine},
  volume  = {383},
  number  = {9},
  pages   = {874--882},
  year    = {2020},
  doi     = {10.1056/NEJMms2004740}
}

@article{pfohl2021,
  author  = {Pfohl, Stephen R. and Foryciarz, Agata and Shah, Nigam H.},
  title   = {An Empirical Characterization of Fair Machine Learning for Clinical Risk Prediction},
  journal = {Journal of Biomedical Informatics},
  volume  = {113},
  pages   = {103621},
  year    = {2021},
  doi     = {10.1016/j.jbi.2020.103621}
}

@inproceedings{wu2022,
  author    = {Wu, Yawen and Zeng, Dewen and Xu, Xiaowei and Shi, Yiyu and Hu, Jingtong},
  title     = {{FairPrune}: Achieving Fairness Through Pruning for Dermatological Disease Diagnosis},
  booktitle = {Medical Image Computing and Computer Assisted Intervention -- MICCAI 2022},
  series    = {Lecture Notes in Computer Science},
  volume    = {13431},
  pages     = {743--753},
  publisher = {Springer},
  year      = {2022},
  doi       = {10.1007/978-3-031-16431-6_70}
}

@inproceedings{gao2022,
  author    = {Gao, Xuanqi and Zhai, Juan and Ma, Shiqing and Shen, Chao and Chen, Yufei and Wang, Qian},
  title     = {{FairNeuron}: Improving Deep Neural Network Fairness with Adversary Games on Selective Neurons},
  booktitle = {Proceedings of the 44th International Conference on Software Engineering (ICSE)},
  pages     = {921--933},
  publisher = {ACM},
  year      = {2022},
  doi       = {10.1145/3510003.3510087}
}

@inproceedings{zayed2024,
  author    = {Zayed, Abdelrahman and Mordido, Gon{\c{c}}alo and Shabanian, Samira and Baldini, Ioana and Chandar, Sarath},
  title     = {Fairness-Aware Structured Pruning in Transformers},
  booktitle = {Proceedings of the AAAI Conference on Artificial Intelligence},
  volume    = {38(20)},
  pages     = {22484--22492},
  year      = {2024},
  doi       = {10.1609/aaai.v38i20.30256}
}

@inproceedings{lin2022,
  author    = {Lin, Xiaofeng and Kim, Seungbae and Joo, Jungseock},
  title     = {{FairGRAPE}: Fairness-Aware {GRA}dient Pruning m{E}thod for Face Attribute Classification},
  booktitle = {Computer Vision -- ECCV 2022},
  series    = {Lecture Notes in Computer Science},
  volume    = {13673},
  pages     = {414--432},
  publisher = {Springer},
  year      = {2022},
  doi       = {10.1007/978-3-031-19778-9_24}
}

@misc{hooker2020,
  author        = {Hooker, Sara and Moorosi, Nyalleng and Clark, Gregory and Bengio, Samy and Denton, Emily},
  title         = {Characterising Bias in Compressed Models},
  year          = {2020},
  eprint        = {2010.03058},
  archivePrefix = {arXiv},
  primaryClass  = {cs.LG},
  howpublished  = {arXiv preprint arXiv:2010.03058}
}

@inproceedings{tran2022,
  author    = {Tran, Cuong and Fioretto, Ferdinando and Kim, Jung-Eun and Naidu, Rakshit},
  title     = {Pruning Has a Disparate Impact on Model Accuracy},
  booktitle = {Advances in Neural Information Processing Systems},
  volume    = {35},
  pages     = {17652--17664},
  publisher = {Curran Associates, Inc.},
  year      = {2022},
  doi       = {10.52202/068431-1283}
}

@inproceedings{iofinova2023,
  author    = {Iofinova, Eugenia and Peste, Alexandra and Alistarh, Dan},
  title     = {Bias in Pruned Vision Models: In-Depth Analysis and Countermeasures},
  booktitle = {Proceedings of the IEEE/CVF Conference on Computer Vision and Pattern Recognition (CVPR)},
  pages     = {24364--24373},
  year      = {2023},
  doi       = {10.1109/CVPR52729.2023.02334}
}

@inproceedings{dasu2024,
  author    = {Dasu, Vishnu Asutosh and Kumar, Ashish and Tizpaz-Niari, Saeid and Tan, Gang},
  title     = {{NeuFair}: Neural Network Fairness Repair with Dropout},
  booktitle = {Proceedings of the 33rd ACM SIGSOFT International Symposium on Software Testing and Analysis (ISSTA)},
  pages     = {1541--1553},
  publisher = {ACM},
  year      = {2024},
  doi       = {10.1145/3650212.3680380}
}

@inproceedings{yang2024,
  author    = {Yang, Nakyeong and Kang, Taegwan and Choi, Stanley Jungkyu and Lee, Honglak and Jung, Kyomin},
  title     = {Mitigating Biases for Instruction-following Language Models via Bias Neurons Elimination},
  booktitle = {Proceedings of the 62nd Annual Meeting of the Association for Computational Linguistics (Volume 1: Long Papers)},
  pages     = {9061--9073},
  publisher = {Association for Computational Linguistics},
  year      = {2024},
  doi       = {10.18653/v1/2024.acl-long.490}
}

@inproceedings{lecun1989,
  author    = {LeCun, Yann and Denker, John S. and Solla, Sara A.},
  title     = {Optimal Brain Damage},
  booktitle = {Advances in Neural Information Processing Systems},
  editor    = {Touretzky, David S.},
  volume    = {2},
  publisher = {Morgan-Kaufmann},
  year      = {1989},
  url       = {https://proceedings.neurips.cc/paper_files/paper/1989/hash/6c9882bbac1c7093bd25041881277658-Abstract.html}
}

@inproceedings{molchanov2017,
  author    = {Molchanov, Pavlo and Tyree, Stephen and Karras, Tero and Aila, Timo and Kautz, Jan},
  title     = {Pruning Convolutional Neural Networks for Resource Efficient Inference},
  booktitle = {International Conference on Learning Representations (ICLR)},
  year      = {2017},
  url       = {https://openreview.net/forum?id=SJGCiw5gl},
  note      = {arXiv:1611.06440}
}

@article{bau2020,
  author  = {Bau, David and Zhu, Jun-Yan and Strobelt, Hendrik and Lapedriza, Agata and Zhou, Bolei and Torralba, Antonio},
  title   = {Understanding the Role of Individual Units in a Deep Neural Network},
  journal = {Proceedings of the National Academy of Sciences},
  volume  = {117},
  number  = {48},
  pages   = {30071--30078},
  year    = {2020},
  doi     = {10.1073/pnas.1907375117}
}

@article{holm1979,
  author  = {Holm, Sture},
  title   = {A Simple Sequentially Rejective Multiple Test Procedure},
  journal = {Scandinavian Journal of Statistics},
  volume  = {6},
  number  = {2},
  pages   = {65--70},
  year    = {1979},
  url     = {https://www.jstor.org/stable/4615733}
}

@article{wilcoxon1945,
  author  = {Wilcoxon, Frank},
  title   = {Individual Comparisons by Ranking Methods},
  journal = {Biometrics Bulletin},
  volume  = {1},
  number  = {6},
  pages   = {80--83},
  year    = {1945},
  doi     = {10.2307/3001968}
}

@inproceedings{kingma2015,
  author    = {Kingma, Diederik P. and Ba, Jimmy},
  title     = {Adam: A Method for Stochastic Optimization},
  booktitle = {3rd International Conference on Learning Representations (ICLR)},
  address   = {San Diego, CA, USA},
  year      = {2015},
  note      = {arXiv:1412.6980}
}

@inproceedings{paszke2019,
  author    = {Paszke, Adam and Gross, Sam and Massa, Francisco and Lerer, Adam and Bradbury, James and Chanan, Gregory and Killeen, Trevor and Lin, Zeming and Gimelshein, Natalia and Antiga, Luca and Desmaison, Alban and Kopf, Andreas and Yang, Edward and DeVito, Zachary and Raison, Martin and Tejani, Alykhan and Chilamkurthy, Sasank and Steiner, Benoit and Fang, Lu and Bai, Junjie and Chintala, Soumith},
  title     = {{PyTorch}: An Imperative Style, High-Performance Deep Learning Library},
  booktitle = {Advances in Neural Information Processing Systems},
  volume    = {32},
  publisher = {Curran Associates, Inc.},
  year      = {2019},
  url       = {https://proceedings.neurips.cc/paper_files/paper/2019/hash/bdbca288fee7f92f2bfa9f7012727740-Abstract.html}
}

@article{bellamy2019,
  author  = {Bellamy, R. K. E. and Dey, K. and Hind, M. and Hoffman, S. C. and Houde, S. and Kannan, K. and Lohia, P. and Martino, J. and Mehta, S. and Mojsilovi{\'c}, A. and Nagar, S. and Ramamurthy, K. Natesan and Richards, J. and Saha, D. and Sattigeri, P. and Singh, M. and Varshney, K. R. and Zhang, Y.},
  title   = {{AI Fairness 360}: An Extensible Toolkit for Detecting and Mitigating Algorithmic Bias},
  journal = {IBM Journal of Research and Development},
  volume  = {63},
  number  = {4/5},
  pages   = {4:1--4:15},
  year    = {2019},
  doi     = {10.1147/JRD.2019.2942287}
}

@article{cohen2009,
  author  = {Cohen, Joel W. and Cohen, Steven B. and Banthin, Jessica S.},
  title   = {The {Medical Expenditure Panel Survey}: A National Information Resource to Support Healthcare Cost Research and Inform Policy and Practice},
  journal = {Medical Care},
  volume  = {47},
  number  = {7 Suppl 1},
  pages   = {S44--S50},
  year    = {2009},
  doi     = {10.1097/MLR.0b013e3181a23e3a}
}

@article{zipf2013,
  author    = {Zipf, G. and Chiappa, M. and Porter, K. S. and Ostchega, Y. and Lewis, B. G. and Dostal, J.},
  title     = {National Health and Nutrition Examination Survey: Plan and Operations, 1999--2010},
  journal   = {Vital and Health Statistics},
  volume    = {1},
  number    = {56},
  pages     = {1--37},
  publisher = {National Center for Health Statistics},
  year      = {2013},
  url       = {https://www.cdc.gov/nchs/data/series/sr_01/sr01_056.pdf}
}

@misc{nchs2022,
  author       = {{National Center for Health Statistics}},
  title        = {The Linkage of {National Center for Health Statistics} Survey Data to the {National Death Index} -- 2019 Linked Mortality File ({LMF}): Linkage Methodology and Analytic Considerations},
  howpublished = {Hyattsville, Maryland: National Center for Health Statistics},
  month        = jun,
  year         = {2022},
  url          = {https://www.cdc.gov/nchs/data-linkage/mortality-methods.htm}
}

@misc{cdc2021,
  author       = {{Centers for Disease Control and Prevention (CDC)}},
  title        = {Behavioral Risk Factor Surveillance System Survey Data, 2021},
  howpublished = {Atlanta, Georgia: U.S. Department of Health and Human Services, Centers for Disease Control and Prevention},
  year         = {2021},
  url          = {https://www.cdc.gov/brfss/annual_data/annual_2021.html}
}

@inproceedings{savani2020,
  author    = {Savani, Yash and White, Colin and Govindarajulu, Naveen Sundar},
  title     = {Intra-Processing Methods for Debiasing Neural Networks},
  booktitle = {Advances in Neural Information Processing Systems},
  volume    = {33},
  publisher = {Curran Associates, Inc.},
  year      = {2020},
  url       = {https://proceedings.neurips.cc/paper_files/paper/2020/hash/1d8d70dddf147d2d92a634817f01b239-Abstract.html}
}

@inproceedings{sun2022care,
  author    = {Sun, Bing and Sun, Jun and Pham, Long H. and Shi, Jie},
  title     = {Causality-Based Neural Network Repair},
  booktitle = {Proceedings of the 44th International Conference on Software Engineering (ICSE)},
  pages     = {338--349},
  publisher = {ACM},
  year      = {2022},
  doi       = {10.1145/3510003.3510080}
}

@misc{openja2025,
  author        = {Openja, Moses and Arcaini, Paolo and Khomh, Foutse and Ishikawa, Fuyuki},
  title         = {{FairFLRep}: Fairness Aware Fault Localization and Repair of Deep Neural Networks},
  year          = {2025},
  eprint        = {2508.08151},
  archivePrefix = {arXiv},
  primaryClass  = {cs.LG},
  note          = {arXiv preprint arXiv:2508.08151}
}

@inproceedings{ravfogel2020,
  author    = {Ravfogel, Shauli and Elazar, Yanai and Gonen, Hila and Twiton, Michael and Goldberg, Yoav},
  title     = {Null It Out: Guarding Protected Attributes by Iterative Nullspace Projection},
  booktitle = {Proceedings of the 58th Annual Meeting of the Association for Computational Linguistics},
  pages     = {7237--7256},
  publisher = {Association for Computational Linguistics},
  year      = {2020},
  doi       = {10.18653/v1/2020.acl-main.647}
}

@inproceedings{belrose2023,
  author    = {Belrose, Nora and Schneider-Joseph, David and Ravfogel, Shauli and Cotterell, Ryan and Raff, Edward and Biderman, Stella},
  title     = {{LEACE}: Perfect Linear Concept Erasure in Closed Form},
  booktitle = {Advances in Neural Information Processing Systems},
  volume    = {36},
  publisher = {Curran Associates, Inc.},
  year      = {2023},
  url       = {https://proceedings.neurips.cc/paper_files/paper/2023/hash/d066d21c619d0a78c5b557fa3291a8f4-Abstract.html}
}

@inproceedings{ganesh2023,
  author    = {Ganesh, Prakhar and Chang, Hongyan and Strobel, Martin and Shokri, Reza},
  title     = {On the Impact of Machine Learning Randomness on Group Fairness},
  booktitle = {Proceedings of the 2023 ACM Conference on Fairness, Accountability, and Transparency (FAccT)},
  pages     = {1789--1800},
  publisher = {ACM},
  year      = {2023},
  doi       = {10.1145/3593013.3594116}
}

@inproceedings{friedler2019,
  author    = {Friedler, Sorelle A. and Scheidegger, Carlos and Venkatasubramanian, Suresh and Choudhary, Sonam and Hamilton, Evan P. and Roth, Derek},
  title     = {A Comparative Study of Fairness-Enhancing Interventions in Machine Learning},
  booktitle = {Proceedings of the Conference on Fairness, Accountability, and Transparency (FAT*)},
  pages     = {329--338},
  publisher = {ACM},
  year      = {2019},
  doi       = {10.1145/3287560.3287589}
}

@inproceedings{jiang2020,
  author    = {Jiang, Heinrich and Nachum, Ofir},
  title     = {Identifying and Correcting Label Bias in Machine Learning},
  booktitle = {Proceedings of the Twenty Third International Conference on Artificial Intelligence and Statistics},
  series    = {Proceedings of Machine Learning Research},
  volume    = {108},
  pages     = {702--712},
  publisher = {PMLR},
  year      = {2020},
  url       = {https://proceedings.mlr.press/v108/jiang20a.html}
}

@inproceedings{schrouff2022,
  author    = {Schrouff, Jessica and Harris, Natalie and Koyejo, Sanmi and Alabdulmohsin, Ibrahim M. and Schnider, Eva and Opsahl-Ong, Krista and Brown, Alexander and Roy, Subhrajit and Mincu, Diana and Chen, Christina and Dieng, Awa and Liu, Yuan and Natarajan, Vivek and Karthikesalingam, Alan and Heller, Katherine A. and Chiappa, Silvia and D'Amour, Alexander},
  title     = {Diagnosing Failures of Fairness Transfer Across Distribution Shift in Real-World Medical Settings},
  booktitle = {Advances in Neural Information Processing Systems},
  volume    = {35},
  publisher = {Curran Associates, Inc.},
  year      = {2022},
  url       = {https://proceedings.neurips.cc/paper_files/paper/2022/hash/7a969c30dc7e74d4e891c8ffb217cf79-Abstract.html}
}

@article{paulus2020,
  author  = {Paulus, Jessica K. and Kent, David M.},
  title   = {Predictably unequal: understanding and addressing concerns that algorithmic clinical prediction may increase health disparities},
  journal = {npj Digital Medicine},
  volume  = {3},
  number  = {1},
  pages   = {99},
  year    = {2020},
  doi     = {10.1038/s41746-020-0304-9}
}

@article{gianfrancesco2018,
  author  = {Gianfrancesco, Milena A. and Tamang, Suzanne and Yazdany, Jinoos and Schmajuk, Gabriela},
  title   = {Potential biases in machine learning algorithms using electronic health record data},
  journal = {JAMA Internal Medicine},
  volume  = {178},
  number  = {11},
  pages   = {1544--1547},
  year    = {2018},
  doi     = {10.1001/jamainternmed.2018.3763}
}

@inproceedings{lum2022,
  author    = {Lum, Kristian and Zhang, Yunfeng and Bower, Amanda},
  title     = {De-biasing ``bias'' measurement},
  booktitle = {Proceedings of the 2022 {ACM} Conference on Fairness, Accountability, and Transparency ({FAccT} '22)},
  pages     = {379--389},
  publisher = {Association for Computing Machinery},
  address   = {New York, NY, USA},
  year      = {2022},
  doi       = {10.1145/3531146.3533105}
}

@inproceedings{zietlow2022,
  author    = {Zietlow, Dominik and Lohaus, Michael and Balakrishnan, Guha and Kleindessner, Matth{\"a}us and Locatello, Francesco and Sch{\"o}lkopf, Bernhard and Russell, Chris},
  title     = {Leveling down in computer vision: {Pareto} inefficiencies in fair deep classifiers},
  booktitle = {Proceedings of the {IEEE/CVF} Conference on Computer Vision and Pattern Recognition ({CVPR})},
  pages     = {10400--10411},
  publisher = {IEEE},
  year      = {2022},
  doi       = {10.1109/CVPR52688.2022.01016}
}

@article{mittelstadt2023,
  author  = {Mittelstadt, Brent and Wachter, Sandra and Russell, Chris},
  title   = {The unfairness of fair machine learning: leveling down and strict egalitarianism by default},
  journal = {Michigan Technology Law Review},
  volume  = {30},
  number  = {1},
  year    = {2024},
  doi     = {10.36645/mtlr.30.1.unfairness},
  url     = {https://repository.law.umich.edu/mtlr/vol30/iss1/3},
  note    = {Preprint: arXiv:2302.02404 (2023)}
}

@inproceedings{martinez2020,
  author    = {Martinez, Natalia and Bertran, Martin and Sapiro, Guillermo},
  title     = {Minimax {Pareto} fairness: a multi objective perspective},
  booktitle = {Proceedings of the 37th International Conference on Machine Learning},
  editor    = {Daum{\'e} III, Hal and Singh, Aarti},
  series    = {Proceedings of Machine Learning Research},
  volume    = {119},
  pages     = {6755--6764},
  publisher = {PMLR},
  year      = {2020},
  url       = {https://proceedings.mlr.press/v119/martinez20a.html}
}

@inproceedings{morcos2018,
  author    = {Morcos, Ari S. and Barrett, David G. T. and Rabinowitz, Neil C. and Botvinick, Matthew},
  title     = {On the importance of single directions for generalization},
  booktitle = {International Conference on Learning Representations ({ICLR})},
  year      = {2018},
  url       = {https://openreview.net/forum?id=r1iuQjxCZ}
}

@article{elhage2022,
  author  = {Elhage, Nelson and Hume, Tristan and Olsson, Catherine and Schiefer, Nicholas and Henighan, Tom and Kravec, Shauna and Hatfield-Dodds, Zac and Lasenby, Robert and Drain, Dawn and Chen, Carol and Grosse, Roger and McCandlish, Sam and Kaplan, Jared and Amodei, Dario and Wattenberg, Martin and Olah, Christopher},
  title   = {Toy models of superposition},
  journal = {Transformer Circuits Thread},
  year    = {2022},
  url     = {https://transformer-circuits.pub/2022/toy_model/index.html},
  eprint  = {2209.10652},
  archivePrefix = {arXiv},
  note    = {arXiv:2209.10652}
}

@inproceedings{meng2022,
  author    = {Meng, Kevin and Bau, David and Andonian, Alex and Belinkov, Yonatan},
  title     = {Locating and editing factual associations in {GPT}},
  booktitle = {Advances in Neural Information Processing Systems},
  editor    = {Koyejo, S. and Mohamed, S. and Agarwal, A. and Belgrave, D. and Cho, K. and Oh, A.},
  volume    = {35},
  pages     = {17359--17372},
  publisher = {Curran Associates, Inc.},
  year      = {2022},
  doi       = {10.52202/068431-1262}
}

@inproceedings{pleiss2017,
  author    = {Pleiss, Geoff and Raghavan, Manish and Wu, Felix and Kleinberg, Jon and Weinberger, Kilian Q.},
  title     = {On fairness and calibration},
  booktitle = {Advances in Neural Information Processing Systems},
  editor    = {Guyon, I. and von Luxburg, U. and Bengio, S. and Wallach, H. and Fergus, R. and Vishwanathan, S. and Garnett, R.},
  volume    = {30},
  pages     = {5680--5689},
  publisher = {Curran Associates, Inc.},
  year      = {2017},
  url       = {https://proceedings.neurips.cc/paper_files/paper/2017/hash/b8b9c74ac526fffbeb2d39ab038d1cd7-Abstract.html}
}

@article{vancalster2019,
  author  = {{Van Calster}, Ben and McLernon, David J. and van Smeden, Maarten and Wynants, Laure and Steyerberg, Ewout W.},
  title   = {Calibration: the {Achilles} heel of predictive analytics},
  journal = {BMC Medicine},
  volume  = {17},
  number  = {1},
  pages   = {230},
  year    = {2019},
  doi     = {10.1186/s12916-019-1466-7}
}

@inproceedings{kallus2019,
  author    = {Kallus, Nathan and Zhou, Angela},
  title     = {The fairness of risk scores beyond classification: bipartite ranking and the {xAUC} metric},
  booktitle = {Advances in Neural Information Processing Systems},
  editor    = {Wallach, H. and Larochelle, H. and Beygelzimer, A. and {d'Alch{\'e}-Buc}, F. and Fox, E. and Garnett, R.},
  volume    = {32},
  publisher = {Curran Associates, Inc.},
  year      = {2019},
  url       = {https://proceedings.neurips.cc/paper_files/paper/2019/hash/73e0f7487b8e5297182c5a711d20bf26-Abstract.html}
}

@inproceedings{black2022,
  author    = {Black, Emily and Raghavan, Manish and Barocas, Solon},
  title     = {Model multiplicity: opportunities, concerns, and solutions},
  booktitle = {Proceedings of the 2022 {ACM} Conference on Fairness, Accountability, and Transparency ({FAccT} '22)},
  pages     = {850--863},
  publisher = {Association for Computing Machinery},
  address   = {New York, NY, USA},
  year      = {2022},
  doi       = {10.1145/3531146.3533149}
}

@article{damour2022,
  author  = {D'Amour, Alexander and Heller, Katherine and Moldovan, Dan and Adlam, Ben and Alipanahi, Babak and Beutel, Alex and Chen, Christina and Deaton, Jonathan and Eisenstein, Jacob and Hoffman, Matthew D. and Hormozdiari, Farhad and Houlsby, Neil and Hou, Shaobo and Jerfel, Ghassen and Karthikesalingam, Alan and Lucic, Mario and Ma, Yian and McLean, Cory and Mincu, Diana and Mitani, Akinori and Montanari, Andrea and Nado, Zachary and Natarajan, Vivek and Nielson, Christopher and Osborne, Thomas F. and Raman, Rajiv and Ramasamy, Kim and Sayres, Rory and Schrouff, Jessica and Seneviratne, Martin and Sequeira, Shannon and Suresh, Harini and Veitch, Victor and Vladymyrov, Max and Wang, Xuezhi and Webster, Kellie and Yadlowsky, Steve and Yun, Taedong and Zhai, Xiaohua and Sculley, D.},
  title   = {Underspecification presents challenges for credibility in modern machine learning},
  journal = {Journal of Machine Learning Research},
  volume  = {23},
  number  = {226},
  pages   = {1--61},
  year    = {2022},
  url     = {https://jmlr.org/papers/v23/20-1335.html}
}

@misc{fda2019,
  author       = {{US Food and Drug Administration}},
  title        = {Proposed regulatory framework for modifications to artificial intelligence/machine learning ({AI/ML})-based software as a medical device ({SaMD}): discussion paper and request for feedback},
  howpublished = {\url{https://www.fda.gov/files/medical\%20devices/published/US-FDA-Artificial-Intelligence-and-Machine-Learning-Discussion-Paper.pdf}},
  year         = {2019},
  note         = {Discussion paper; not a draft guidance}
}

@misc{fda2024pccp,
  author       = {{US Food and Drug Administration}},
  title        = {Marketing submission recommendations for a predetermined change control plan for artificial intelligence-enabled device software functions: guidance for industry and {Food and Drug Administration} staff},
  howpublished = {\url{https://www.fda.gov/media/166704/download}},
  year         = {2024},
  note         = {Final guidance, docket FDA-2022-D-2628. Originally issued December 4, 2024; current version issued August 18, 2025}
}

\clearpage
\newgeometry{margin=2.2cm}
\appendix
\setcounter{table}{0}\setcounter{figure}{0}
\renewcommand{\thetable}{S\arabic{table}}
\renewcommand{\thefigure}{S\arabic{figure}}
\renewcommand{\thesection}{S\arabic{section}}
\renewcommand{\floatpagefraction}{0.7}
\begin{center}{\LARGE\bfseries Supplementary Material\par}\end{center}
\vspace{0.5em}

\FloatBarrier
\section{Fixed settings}

All settings were fixed before the multi-seed runs (Table~\ref{tab:settings}).

\begin{table}[h]\centering\small
\caption{Fixed settings.}
\label{tab:settings}
\begin{tabular}{ll}
\toprule
Item & Value \\
\midrule
Network & MLP, hidden widths (256, 128, 64), ReLU, dropout 0.1 \\
Training & Adam, learning rate $10^{-3}$, weight decay $10^{-5}$, batch 512 \\
Early stopping & audit-stop AUROC, patience 6, at most 40 epochs \\
Splits & train 60\%, audit-select 10\%, audit-stop 10\%, test 20\%, stratified by $(a,y)$ \\
Operating point & one global threshold; flag rate equals the base rate \\
Objective & $\lambda = 10$; Gap = label-conditioned mean-score gaps \\
Greedy pruning & re-score every 4 units; at most 25\% of units; only units with $\Delta J < 0$ \\
Exact scores & on at most 8{,}000 audit-select rows (stratified subsample) \\
Soft scaling & $g \in [0,2]$, Adam lr 0.05, 300 steps, $\mu \in \{0.03, 0.01, 0.003, 0.001\}$ \\
Layer scaling & one gate per layer, $\lambda \in \{1, 3, 10, 30\}$ \\
Stopping rule & smallest audit-stop smooth gap with AUROC loss $\le \delta = 0.01$ \\
Random controls & 5 random orders (main experiment), 3 (sensitivity) \\
Last-layer retrain & logistic regression, $C \in \{0.01, 0.1, 1, 10\}$, equal $(a,y)$ cell weights \\
Full fine-tuning & Adam lr $5\times10^{-4}$, 100 full-batch steps on audit-select \\
Adversarial & adversary input $(p, p y, p(1-y))$, weight $\in \{0.3, 1, 3\}$ \\
Exp.\ gradient & equalized odds, $\epsilon = 0.05$, 50 iterations, balanced logistic regression \\
Noise floor & 200 within-label permutations of $a$ on the test set \\
\bottomrule
\end{tabular}
\end{table}

\FloatBarrier
\section{Pre-registration and deviations}

The hypothesis, primary endpoint (test EOD), primary test (one-sided paired
Wilcoxon over 10 seeds against the unedited model and against random pruning
with the same rule, Holm correction within family), the AUROC guardrail and
all hyperparameters were written down before any multi-seed run. One seed of
one dataset was run earlier to debug the pipeline and is included in the
results like any other seed.

The pre-specified primary test covered two families. The \emph{original
family} contained Diabetes 130-US readmission (race), ACS Income (sex) and ACS
Public Coverage (race). The \emph{health extension}, added by amendment before
any of its runs, contained NHANES 10-year mortality, MEPS high utilization and
BRFSS diabetes (race) and NIH ChestX-ray14 any finding (sex). The main text
reports the five configurations whose unedited gap was at least three times
its permutation noise floor; Section~\ref{sec:all} reports all seven.

Three deviations were made before the affected results were seen. After a
power interruption, and to fit the compute budget, the secondary
configurations (other attributes, attribute removed from the inputs) used 5
seeds instead of 10, and the sweeps used 3 to 5 seeds. Soft scaling was
dropped from the imbalance sweeps because it is the most costly edit and is
not the primary method. Exponentiated gradient returns a randomized hard
classifier, so it is reported at its own operating point.

\FloatBarrier
\section{All pre-specified primary configurations}
\label{sec:all}

\begin{figure}[t]
\centering
\includegraphics[width=\textwidth]{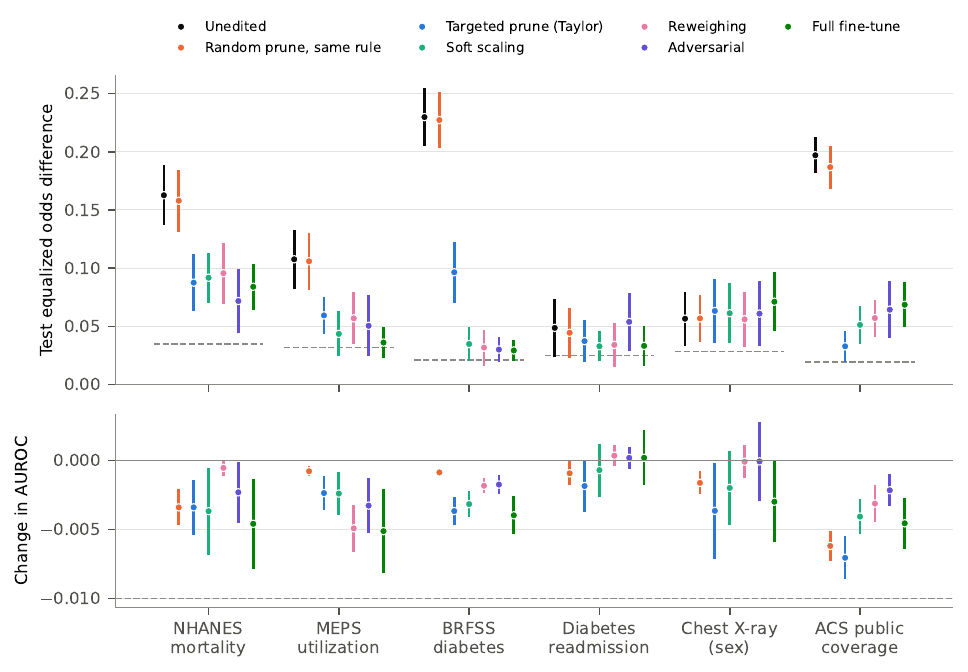}
\caption{Test EOD (top) and change in test AUROC (bottom) on the six health
tasks, mean and 95\% CI over 10 seeds. Dashed lines: permutation noise floor
(top) and the 0.01 AUROC tolerance (bottom).}
\label{fig:overview}
\end{figure}

Table~\ref{tab:datasets} describes the six health configurations of the full
study and Table~\ref{tab:primary} gives the pre-specified test for all seven
primary configurations. Figure~\ref{fig:overview} shows the main methods on
the six health tasks.

\paragraph{Diabetes 130-US readmission.} The Diabetes 130-US Hospitals data
cover 101,766 encounters in 130 US hospitals from 1999 to 2008. We kept the
first encounter of each patient, dropped encounters ending in death or
hospice care, kept patients recorded as Black or White (64,917 encounters)
and predicted readmission within 30 days. The unedited gap (0.049) was about
twice its noise floor (0.025). Pruning lowered it to 0.037 but beat the
unedited model and random pruning in only 6 of 10 seeds (Holm $p = 0.20$ and
$0.22$). On the audit-stop set the gain was twice as large as on the test set
($-49\%$ against $-23\%$), and random pruning showed the same inflation: with a
gap near its noise floor, the audit split cannot separate a real gain from a
chance one.

\paragraph{NIH ChestX-ray14.} We used 14,999 frontal radiographs (archives 1
and 4 of 12), represented by the frozen 1,024-dimensional features of a
DenseNet-121 pretrained on CheXpert and released in TorchXRayVision, plus the
view position, to predict any finding. Sex and age were not inputs. The test
gap between women and men (0.057) was twice the image-level noise floor and
about equal to a noise floor computed by permuting sex across patients
(0.056), because most patients contribute several images. The signed true
positive rate gap averaged $-0.01$ and changed sign between splits. No method
reduced the gap (pruning 0.063, soft scaling 0.061, reweighing 0.056,
last-layer retraining 0.054, group thresholds 0.081). By age (60 or over
against younger, 5 seeds), the gap of 0.083 fell to 0.066 in all 5 seeds
($p = 0.031$) but did not clearly beat random pruning (4 of 5 seeds,
$p = 0.06$).

\begin{table*}[t]\centering\footnotesize
\caption{The six health configurations of the main analysis. $n$: people (images for chest X-rays). Prev.: share with the outcome. Group: share in the group of concern. Unedited AUROC and EOD: test means over 10 seeds; noise: permutation noise floor of the EOD.}
\label{tab:datasets}
\setlength{\tabcolsep}{4pt}
\begin{tabular}{llrrrrlccc}
\toprule
Data & Outcome & $n$ & Inputs & Prev. & Group & Groups & AUROC & EOD & Noise \\
\midrule
NHANES & Death within 10 y & 13,432 & 73 & 27.1\% & 26.9\% & Black / White & 0.877 & 0.163 & 0.035 \\
MEPS & $\geq$10 visits in a year & 20,048 & 217 & 21.7\% & 34.4\% & Black / White & 0.839 & 0.108 & 0.032 \\
BRFSS & Diagnosed diabetes & 120,000 & 94 & 13.3\% & 9.2\% & Black / White & 0.830 & 0.230 & 0.021 \\
Diabetes 130-US & Readmission $\leq$30 d & 64,917 & 144 & 9.1\% & 19.4\% & Black / White & 0.647 & 0.049 & 0.025 \\
ChestX-ray14 & Any finding & 14,999 & 1026 & 43.3\% & 46.4\% & Female / male & 0.727 & 0.057 & 0.029 \\
ACS & Public coverage & 86,600 & 57 & 37.2\% & 9.2\% & Black / White & 0.773 & 0.197 & 0.019 \\
\bottomrule
\end{tabular}
\end{table*}

\begin{table*}[t]\centering\footnotesize
\caption{Pre-specified test of Taylor pruning: one-sided paired Wilcoxon test over 10 seeds on test EOD, against the unedited model and against random pruning with the same stopping rule. Holm correction within each family. Seeds: number of seeds in which pruning gave the lower EOD.}
\label{tab:primary}
\setlength{\tabcolsep}{4pt}
\begin{tabular}{lcccccccc}
\toprule
 & \multicolumn{3}{c}{Test EOD} & & \multicolumn{2}{c}{vs unedited} & \multicolumn{2}{c}{vs random, same rule} \\
\cmidrule(lr){2-4}\cmidrule(lr){6-7}\cmidrule(lr){8-9}
Data & Noise floor & Unedited & Pruned & $\Delta$AUROC & Seeds & $p_\mathrm{Holm}$ & Seeds & $p_\mathrm{Holm}$ \\
\midrule
\multicolumn{9}{l}{\textit{Original pre-registration}} \\
Diabetes readmission & 0.025 & 0.049 & 0.037 & -0.002 & 6/10 & 0.203 & 6/10 & 0.216 \\
ACS Income & 0.006 & 0.067 & 0.018 & -0.004 & 10/10 & 0.006 & 10/10 & 0.006 \\
ACS Public Coverage & 0.019 & 0.197 & 0.033 & -0.007 & 10/10 & 0.006 & 10/10 & 0.006 \\
\midrule
\multicolumn{9}{l}{\textit{Clinical extension (amendment 2)}} \\
NHANES 10-year mortality & 0.035 & 0.163 & 0.088 & -0.003 & 9/10 & 0.008 & 9/10 & 0.009 \\
MEPS high utilization & 0.032 & 0.108 & 0.059 & -0.002 & 10/10 & 0.008 & 10/10 & 0.008 \\
BRFSS diabetes & 0.021 & 0.230 & 0.096 & -0.004 & 10/10 & 0.008 & 10/10 & 0.008 \\
Chest X-ray findings & 0.029 & 0.057 & 0.063 & -0.004 & 5/10 & 1.000 & 4/10 & 1.000 \\
\bottomrule
\end{tabular}
\end{table*}

\FloatBarrier
\section{Gap size relative to the noise floor}

\begin{figure}[h]
\centering
\includegraphics[width=0.8\textwidth]{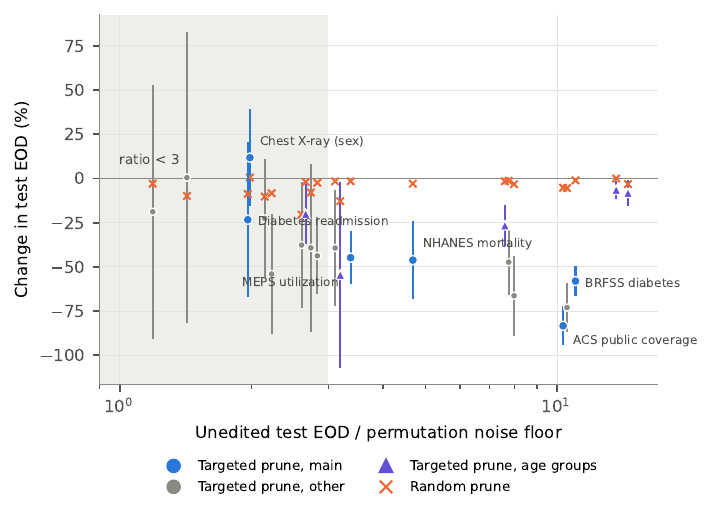}
\caption{Relative change in test EOD from targeted pruning (95\% CI over
seeds) and random pruning with the same rule (crosses), against the unedited
gap divided by its permutation noise floor, for all 22 configurations. Blue:
the six health tasks. Purple triangles: age groups. Grey: other secondary
configurations. Shaded: ratio below 3.}
\label{fig:noise}
\end{figure}

Figure~\ref{fig:noise} plots, for all 22 configurations run, the relative
change in test EOD against the unedited gap divided by its permutation noise
floor. Whenever the gap was at least three times its floor, targeted pruning
reduced it with a confidence interval that excluded zero, in all 12 such
configurations (39\% to 83\% for race and sex; much less for age, see
Section~\ref{sec:sexage}). Below a ratio of three, the interval excluded zero
in 4 of 10 configurations (reductions of 20\% to 54\%) and included it in the
other 6. Random pruning with the same rule stayed near zero at every ratio.
The threshold was first proposed after the original three configurations, and
the configurations added afterwards fell on the predicted side for race
(NHANES 4.7, MEPS 3.4 and BRFSS 11.0 succeeded; the chest X-ray
configurations at 2.0 and 2.7 did not). The noise floor must be computed at
the level of independent observations: with permutation across patients the
chest X-ray ratios were about 1.0 (sex) and 1.3 (age).

\FloatBarrier
\section{Models trained without the attribute}

\begin{itemize}\setlength{\itemsep}{1pt}
\item \textbf{NHANES.} Removing race from the inputs lowered the gap from
0.163 to 0.095 (ratio 2.7). Pruning lowered it further to 0.058 in 4 of 5
seeds ($p = 0.06$).
\item \textbf{MEPS.} The gap fell to 0.044, close to its floor (0.031), and
editing had no effect; most of the MEPS gap had come through the race input.
\item \textbf{BRFSS.} The gap fell from 0.230 to 0.065 (ratio 3.1). Pruning
removed a further 39\% in all 5 seeds and beat random pruning in all 5
($p = 0.031$); soft scaling and fine-tuning reached 0.033.
\item \textbf{ACS Public Coverage.} The gap stayed large (0.147, ratio 7.7)
because it ran through proxies. Pruning removed 47\% in all 5 seeds; full
fine-tuning removed 66\%.
\item \textbf{Diabetes readmission.} The gap (0.029) was at its noise floor
and no method changed it reliably.
\end{itemize}

\FloatBarrier
\section{Sex and age on the health survey tasks}
\label{sec:sexage}

Table~\ref{tab:sexage} gives the six pre-registered sex and age
configurations (5 seeds each). Gaps between women and men were small (0.064,
0.079 and 0.032; 2 to 3 times their floors). Pruning reduced the utilization
gap by 44\% and the diabetes gap by 54\% (5 of 5 seeds against both
comparators, $p = 0.031$); the mortality gap fell by 23\% (4 of 5 seeds,
$p = 0.09$). Gaps between people aged 65 or over and younger people were large
(0.523, 0.424 and 0.109; 8 to 15 times their floors), but pruning removed only
8\%, 6\% and 27\%, and soft scaling 12\%, 28\% and 39\%. Within the 0.01 AUROC
tolerance no method closed these gaps; reweighing (0.188) and removing the age
input (0.078) did close the mortality gap, at AUROC costs of 0.032 and 0.079.
Outcome rates differed several-fold between age groups (10-year mortality 49\%
against 11\%), so equalized odds at one threshold requires changing the main
predictive signal, which the tolerance forbids. A large gap relative to noise
is therefore necessary for editing to help but not sufficient: the gap must
also be separable from the predictive signal. Two further secondary
configurations, Diabetes readmission by age 70 or over (ratio 3.2, $-54\%$ in
4 of 5 seeds) and ACS Income by race (ratio 8.0, $-66\%$ in 5 of 5), behaved
as expected.

\begin{table*}[t]\centering\footnotesize
\caption{Sex (women against men) and age (65 or over against younger) on the three clinical survey tasks, 5 seeds each. EOD: mean test equalized odds difference; ratio: unedited EOD over its permutation noise floor. Seeds: number of seeds in which pruning gave the lower EOD, with the one-sided Wilcoxon $p$-value (0.031 is the smallest possible with 5 seeds). Best other: lowest EOD among reweighing, adversarial training, full fine-tuning and last-layer retraining, with its AUROC change.}
\label{tab:sexage}
\setlength{\tabcolsep}{2.5pt}
\begin{tabular}{lcccccccc}
\toprule
 & \multicolumn{2}{c}{Unedited} & \multicolumn{3}{c}{Targeted pruning} & Soft scaling & vs random & Best other \\
\cmidrule(lr){2-3}\cmidrule(lr){4-6}
Configuration & EOD & Ratio & EOD & $\Delta$AUROC & Seeds ($p$) & EOD & Seeds ($p$) & EOD ($\Delta$AUROC) \\
\midrule
NHANES mortality, sex & 0.064 & 2.1 & 0.049 & -0.005 & 4/5 (0.094) & 0.054 & 4/5 (0.094) & 0.033 (-0.001) \\
MEPS utilization, sex & 0.079 & 2.8 & 0.044 & -0.004 & 5/5 (0.031) & 0.038 & 5/5 (0.031) & 0.035 (-0.004) \\
BRFSS diabetes, sex & 0.032 & 2.2 & 0.015 & -0.003 & 5/5 (0.031) & 0.023 & 5/5 (0.031) & 0.013 (-0.001) \\
NHANES mortality, age 65+ & 0.523 & 14.5 & 0.480 & -0.002 & 5/5 (0.031) & 0.461 & 4/5 (0.094) & 0.188 (-0.032) \\
MEPS utilization, age 65+ & 0.424 & 13.6 & 0.396 & -0.001 & 5/5 (0.031) & 0.305 & 5/5 (0.031) & 0.214 (-0.015) \\
BRFSS diabetes, age 65+ & 0.109 & 7.6 & 0.080 & -0.003 & 5/5 (0.031) & 0.066 & 5/5 (0.031) & 0.063 (-0.005) \\
\bottomrule
\end{tabular}
\end{table*}

\FloatBarrier
\section{Group rates and calibration}

\begin{figure}[h]
\centering
\includegraphics[width=\textwidth]{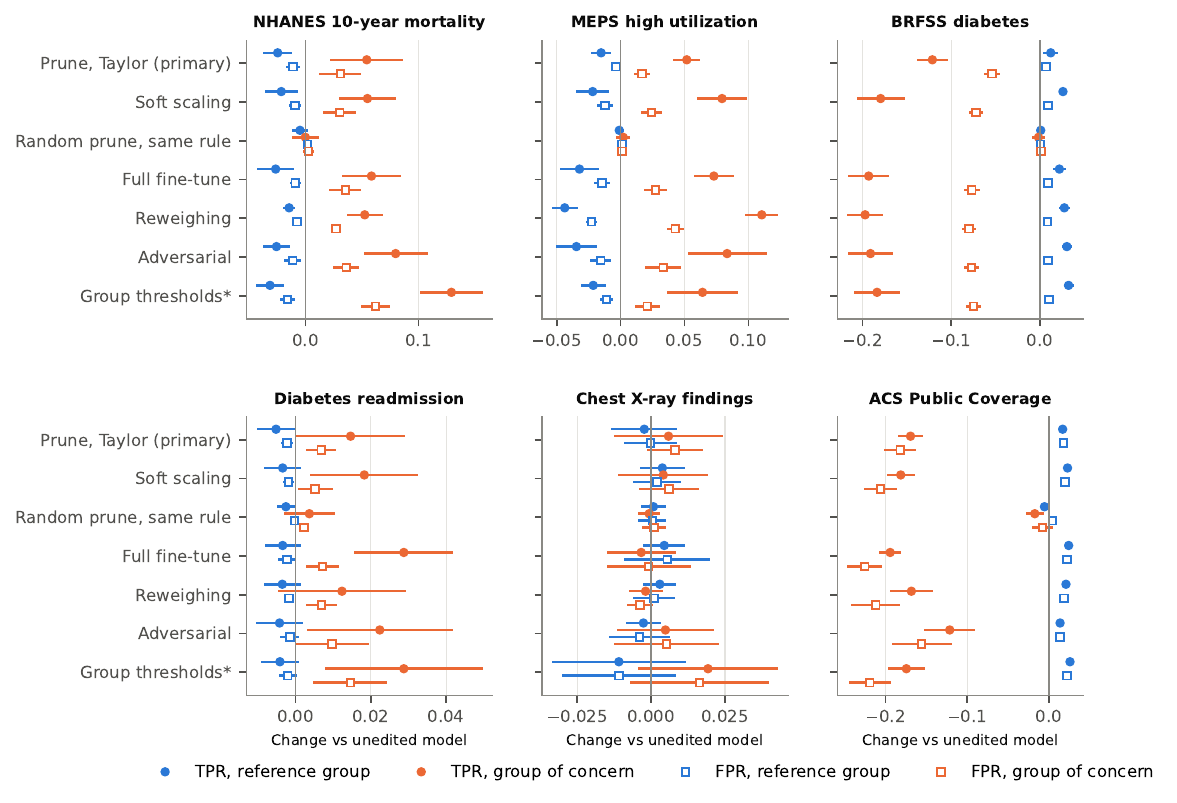}
\caption{Change in true and false positive rates for each group against the
unedited model (mean and 95\% CI over 10 seeds). Filled circles: TPR. Open
squares: FPR. Orange: group of concern. Blue: reference group.}
\label{fig:leveling}
\end{figure}

Table~\ref{tab:groups-s} and Figure~\ref{fig:leveling} show how the gaps
closed. Where equalized odds was reached, the mean predicted risk of the group
of concern moved away from its observed rate, by 2 to 3 points on NHANES and
MEPS, 2 to 5 points on BRFSS and up to 11 points on ACS Public Coverage, for
pruning and for the comparators alike. This is the known tension between
equalized odds and within-group calibration when base rates differ.

\begin{table}[t]\centering\footnotesize
\caption{Group-level outcomes on the test sets (means over 10 seeds). TPR and FPR at the operating point. Cal.: mean predicted risk minus observed rate (calibration in the large); positive means over-prediction. Group 0 is the reference group, group 1 the group of concern.}
\label{tab:groups-s}
\setlength{\tabcolsep}{3.5pt}
\begin{tabular}{llcccccc}
\toprule
Data & Method & TPR$_0$ & TPR$_1$ & FPR$_0$ & FPR$_1$ & Cal.$_0$ & Cal.$_1$ \\
\midrule
NHANES 10-year mortality & Unedited (ERM) & 0.716 & 0.554 & 0.122 & 0.097 & +0.001 & +0.000 \\
 & Prune, Taylor (primary) & 0.691 & 0.608 & 0.111 & 0.128 & -0.012 & +0.033 \\
 & Soft scaling & 0.695 & 0.608 & 0.113 & 0.127 & -0.014 & +0.022 \\
 & Reweighing & 0.702 & 0.606 & 0.114 & 0.124 & -0.011 & +0.021 \\
 & Group thresholds$^*$ & 0.685 & 0.683 & 0.106 & 0.159 & NA & NA \\
\midrule
MEPS high utilization & Unedited (ERM) & 0.605 & 0.502 & 0.141 & 0.070 & -0.014 & -0.008 \\
 & Prune, Taylor (primary) & 0.590 & 0.554 & 0.137 & 0.087 & -0.017 & +0.020 \\
 & Soft scaling & 0.583 & 0.581 & 0.129 & 0.094 & -0.021 & +0.022 \\
 & Reweighing & 0.562 & 0.612 & 0.118 & 0.113 & -0.036 & +0.034 \\
 & Group thresholds$^*$ & 0.584 & 0.566 & 0.130 & 0.091 & NA & NA \\
\midrule
BRFSS diabetes & Unedited (ERM) & 0.403 & 0.633 & 0.078 & 0.185 & +0.005 & +0.004 \\
 & Prune, Taylor (primary) & 0.415 & 0.511 & 0.084 & 0.131 & +0.020 & -0.023 \\
 & Soft scaling & 0.429 & 0.453 & 0.087 & 0.113 & +0.006 & -0.050 \\
 & Reweighing & 0.430 & 0.436 & 0.086 & 0.105 & +0.001 & -0.055 \\
 & Group thresholds$^*$ & 0.435 & 0.449 & 0.088 & 0.110 & NA & NA \\
\midrule
Diabetes readmission & Unedited (ERM) & 0.228 & 0.191 & 0.082 & 0.068 & +0.003 & +0.003 \\
 & Prune, Taylor (primary) & 0.222 & 0.206 & 0.080 & 0.075 & +0.024 & +0.028 \\
 & Soft scaling & 0.224 & 0.210 & 0.080 & 0.073 & -0.001 & +0.002 \\
 & Reweighing & 0.224 & 0.204 & 0.080 & 0.075 & +0.005 & +0.008 \\
 & Group thresholds$^*$ & 0.224 & 0.220 & 0.080 & 0.083 & NA & NA \\
\midrule
Chest X-ray findings & Unedited (ERM) & 0.608 & 0.598 & 0.263 & 0.273 & +0.003 & +0.006 \\
 & Prune, Taylor (primary) & 0.606 & 0.604 & 0.263 & 0.281 & +0.019 & +0.022 \\
 & Soft scaling & 0.612 & 0.602 & 0.265 & 0.279 & +0.005 & +0.010 \\
 & Reweighing & 0.611 & 0.596 & 0.264 & 0.269 & +0.005 & +0.008 \\
 & Group thresholds$^*$ & 0.597 & 0.617 & 0.252 & 0.289 & NA & NA \\
\midrule
ACS Public Coverage & Unedited (ERM) & 0.591 & 0.788 & 0.213 & 0.392 & -0.002 & +0.000 \\
 & Prune, Taylor (primary) & 0.608 & 0.618 & 0.231 & 0.210 & +0.020 & -0.109 \\
 & Soft scaling & 0.614 & 0.606 & 0.233 & 0.186 & +0.013 & -0.109 \\
 & Reweighing & 0.612 & 0.619 & 0.231 & 0.180 & +0.013 & -0.088 \\
 & Group thresholds$^*$ & 0.617 & 0.613 & 0.235 & 0.173 & NA & NA \\
\bottomrule
\end{tabular}
\end{table}

\FloatBarrier
\section{Diagnostics}

Table~\ref{tab:diag} collects the diagnostics for all six tabular primary
configurations. A linear probe could still decode the attribute from the last
hidden layer after pruning (AUROC 0.80 to 0.92, from 0.84 to 0.96 before), and
earlier layers kept it almost perfectly: the edit changes how the attribute
reaches the output rather than erasing it from the representation.

\begin{table*}[t]\centering\footnotesize
\caption{Diagnostics for Taylor pruning. Score validity: rank agreement with exact ablation scores (Spearman) and overlap of the top 5\% units (Jaccard). Overfitting: relative change in the smooth gap on audit-stop (used for selection) and on test. Probe: AUROC of a linear probe for the attribute on the last hidden layer, before and after exact pruning. Stability: mean pairwise Jaccard index of the selected unit sets over 20 bootstrap resamples of audit-select, against random sets of the same sizes, and the share of resamples where the rule chose no edit.}
\label{tab:diag}
\setlength{\tabcolsep}{3pt}
\begin{tabular}{lccccccccc}
\toprule
 & \multicolumn{2}{c}{Score validity} & \multicolumn{2}{c}{Gap change} & \multicolumn{2}{c}{Probe AUROC} & \multicolumn{3}{c}{Stability} \\
\cmidrule(lr){2-3}\cmidrule(lr){4-5}\cmidrule(lr){6-7}\cmidrule(lr){8-10}
Data & Spearman & Top 5\% & Audit-stop & Test & Before & After & Jaccard & Random & No edit \\
\midrule
NHANES 10-year mortality & 0.979 & 0.81 & -55\% & -51\% & 0.891 & 0.842 & 0.37 & 0.11 & 0.00 \\
MEPS high utilization & 0.981 & 0.90 & -49\% & -47\% & 0.843 & 0.801 & 0.44 & 0.08 & 0.00 \\
BRFSS diabetes & 0.981 & 0.89 & -71\% & -71\% & 0.921 & 0.882 & 0.68 & 0.11 & 0.00 \\
Diabetes readmission & 0.990 & 0.96 & -49\% & -23\% & 0.915 & 0.892 & 0.39 & 0.05 & 0.00 \\
ACS Public Coverage & 0.990 & 0.87 & -96\% & -92\% & 0.917 & 0.882 & 0.60 & 0.08 & 0.00 \\
ACS Income & 0.992 & 0.91 & -97\% & -94\% & 0.959 & 0.917 & 0.69 & 0.09 & 0.00 \\
\bottomrule
\end{tabular}
\end{table*}

\FloatBarrier
\section{Imbalance, label bias and audit size}

\begin{figure}[h]
\centering
\includegraphics[width=\textwidth]{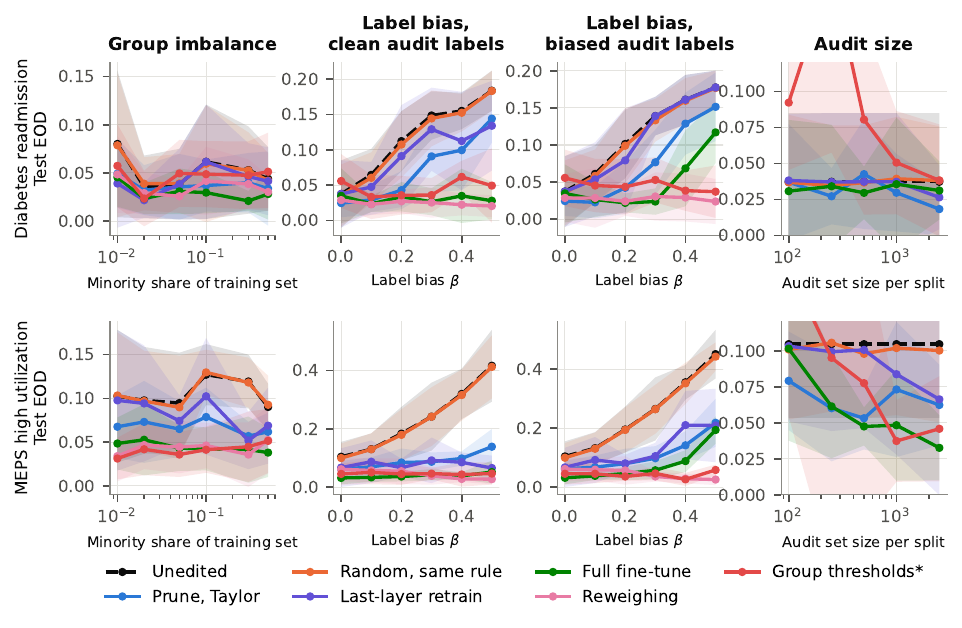}
\caption{Test EOD as the share of the group of concern in training falls, as
label bias grows (clean or biased audit labels), and as the audit set shrinks.
Top: Diabetes readmission. Bottom: MEPS utilization. Bands: 95\% CI over 5
seeds.}
\label{fig:imbalance}
\end{figure}

Figure~\ref{fig:imbalance} and Tables~\ref{tab:imbalance} to
\ref{tab:imbalance_acs_income_sex} report the imbalance experiments
(Diabetes readmission and MEPS, 5 seeds; ACS Income, 3 seeds).

\paragraph{Group share.} Reducing the share of the group of concern in a
fixed-size training set from 50\% to 1\% did not consistently widen the gap.
On MEPS, pruning cut the gap at every share (from 0.09--0.13 to 0.06--0.08),
though fine-tuning and reweighing went further (about 0.04). On readmission,
where gaps were small at every share, it helped modestly.

\paragraph{Label bias.} Recording a share $\beta$ of positives in the group of
concern as negative created a growing gap. With clean audit labels, pruning
held the MEPS gap between 0.06 and 0.10 up to $\beta = 0.4$ (from 0.32) and cut
it by two thirds at $\beta = 0.5$ (0.42 to 0.14); reweighing and full
fine-tuning kept the gap near 0.02 to 0.05 even at the highest bias. With
biased audit labels the edit lost further ground at high bias (MEPS at
$\beta = 0.5$: 0.45 to 0.22). Because the test labels were not biased,
removing the units that carried the bias raised test AUROC slightly at high
bias (by up to 0.007).

\paragraph{Audit size.} On MEPS, pruning helped from 250 people per audit
split (0.105 to 0.060) and partly at 100 (0.079). On readmission it was
unreliable at 500 or fewer per split and helped at 2,500 (0.018). A balanced
audit set was not better than the natural mix at the same size.

\begin{figure}[h]
\centering
\includegraphics[width=\textwidth]{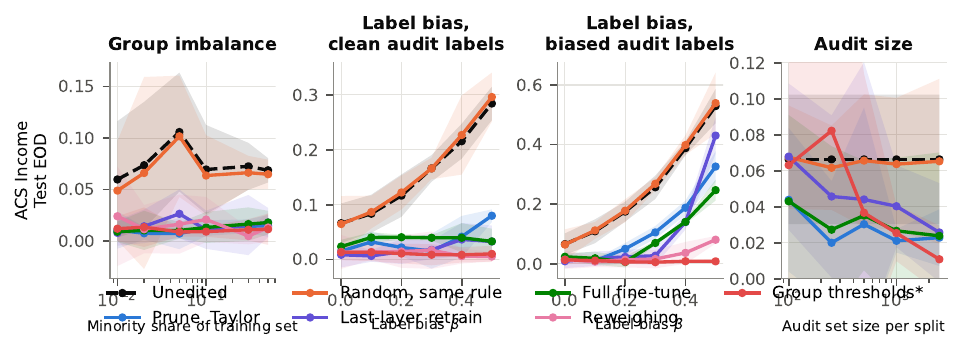}
\caption{Imbalance experiments on ACS Income (sex, 3 seeds).}
\label{fig:imbalance_acs}
\end{figure}

\begin{table*}[p]\centering\footnotesize
\caption{Imbalance experiments, Diabetes readmission, race (5 seeds): mean test EOD. Label bias: c = clean audit labels, b = biased audit labels. Audit size is per audit split; a share in brackets fixes the share of the group of concern in the audit set. $\Delta$AUROC: mean change in test AUROC from pruning. $^*$Group thresholds use the attribute at prediction time.}
\label{tab:imbalance}
\setlength{\tabcolsep}{2.5pt}
\begin{tabular}{llcccccccc}
\toprule
Setting & Level & Unedited & Prune & Random & Last layer & Fine-tune & Reweigh & Thresh.$^*$ & $\Delta$AUROC \\
\midrule
Minority share & 0.01 & 0.080 & 0.049 & 0.079 & 0.039 & 0.045 & 0.048 & 0.057 & +0.001 \\
 & 0.02 & 0.035 & 0.032 & 0.039 & 0.022 & 0.024 & 0.029 & 0.023 & -0.002 \\
 & 0.05 & 0.038 & 0.036 & 0.039 & 0.038 & 0.031 & 0.026 & 0.049 & -0.001 \\
 & 0.1 & 0.062 & 0.037 & 0.060 & 0.062 & 0.030 & 0.042 & 0.049 & -0.003 \\
 & 0.3 & 0.053 & 0.040 & 0.053 & 0.046 & 0.021 & 0.038 & 0.048 & -0.002 \\
 & 0.5 & 0.044 & 0.034 & 0.042 & 0.041 & 0.028 & 0.030 & 0.051 & -0.001 \\
\midrule
Label bias & 0 (c) & 0.037 & 0.024 & 0.035 & 0.037 & 0.035 & 0.029 & 0.056 & -0.003 \\
 & 0.1 (b) & 0.061 & 0.023 & 0.058 & 0.054 & 0.027 & 0.029 & 0.045 & -0.002 \\
 & 0.1 (c) & 0.064 & 0.029 & 0.060 & 0.047 & 0.023 & 0.023 & 0.033 & -0.001 \\
 & 0.2 (b) & 0.101 & 0.042 & 0.099 & 0.079 & 0.022 & 0.024 & 0.044 & +0.001 \\
 & 0.2 (c) & 0.112 & 0.043 & 0.107 & 0.091 & 0.033 & 0.027 & 0.036 & +0.001 \\
 & 0.3 (b) & 0.139 & 0.077 & 0.133 & 0.139 & 0.024 & 0.031 & 0.053 & +0.001 \\
 & 0.3 (c) & 0.148 & 0.091 & 0.144 & 0.129 & 0.026 & 0.025 & 0.036 & +0.003 \\
 & 0.4 (b) & 0.161 & 0.129 & 0.160 & 0.161 & 0.069 & 0.029 & 0.039 & +0.003 \\
 & 0.4 (c) & 0.155 & 0.099 & 0.152 & 0.112 & 0.035 & 0.022 & 0.062 & +0.003 \\
 & 0.5 (b) & 0.177 & 0.151 & 0.177 & 0.177 & 0.117 & 0.024 & 0.037 & +0.004 \\
 & 0.5 (c) & 0.184 & 0.144 & 0.183 & 0.134 & 0.028 & 0.020 & 0.049 & +0.006 \\
\midrule
Positives removed & 0.25 & 0.106 & 0.053 & 0.103 & 0.090 & 0.032 & 0.044 & 0.038 & -0.001 \\
 & 0.5 & 0.163 & 0.103 & 0.159 & 0.120 & 0.026 & 0.026 & 0.040 & +0.005 \\
 & 0.75 & 0.189 & 0.186 & 0.189 & 0.138 & 0.026 & 0.024 & 0.053 & +0.002 \\
\midrule
Audit size & 100 & 0.037 & 0.037 & 0.037 & 0.038 & 0.031 &  & 0.092 & -0.006 \\
 & 250 & 0.037 & 0.027 & 0.035 & 0.037 & 0.034 &  & 0.184 & -0.001 \\
 & 500 & 0.037 & 0.043 & 0.037 & 0.037 & 0.030 &  & 0.081 & -0.002 \\
 & 1000 & 0.037 & 0.030 & 0.039 & 0.037 & 0.036 &  & 0.051 & -0.002 \\
 & 2500 (0.05) & 0.037 & 0.032 & 0.041 & 0.033 & 0.034 &  & 0.046 & -0.002 \\
 & 2500 (0.1) & 0.037 & 0.028 & 0.040 & 0.039 & 0.037 &  & 0.072 & -0.003 \\
 & 2500 (0.5) & 0.037 & 0.027 & 0.037 & 0.030 & 0.032 &  & 0.061 & -0.002 \\
 & 2500 & 0.037 & 0.018 & 0.038 & 0.027 & 0.031 &  & 0.038 & -0.002 \\
\bottomrule
\end{tabular}
\end{table*}

\begin{table*}[p]\centering\footnotesize
\caption{Imbalance experiments, MEPS high utilization, race (5 seeds): mean test EOD. Label bias: c = clean audit labels, b = biased audit labels. Audit size is per audit split; a share in brackets fixes the share of the group of concern in the audit set. $\Delta$AUROC: mean change in test AUROC from pruning. $^*$Group thresholds use the attribute at prediction time.}
\label{tab:imbalance_meps_race}
\setlength{\tabcolsep}{2.5pt}
\begin{tabular}{llcccccccc}
\toprule
Setting & Level & Unedited & Prune & Random & Last layer & Fine-tune & Reweigh & Thresh.$^*$ & $\Delta$AUROC \\
\midrule
Minority share & 0.01 & 0.102 & 0.068 & 0.103 & 0.098 & 0.048 & 0.034 & 0.031 & -0.001 \\
 & 0.02 & 0.098 & 0.073 & 0.097 & 0.094 & 0.053 & 0.047 & 0.042 & -0.001 \\
 & 0.05 & 0.095 & 0.065 & 0.090 & 0.074 & 0.043 & 0.044 & 0.036 & +0.000 \\
 & 0.1 & 0.127 & 0.079 & 0.130 & 0.102 & 0.042 & 0.046 & 0.041 & -0.002 \\
 & 0.3 & 0.119 & 0.057 & 0.118 & 0.052 & 0.042 & 0.036 & 0.045 & -0.001 \\
 & 0.5 & 0.090 & 0.062 & 0.093 & 0.069 & 0.038 & 0.052 & 0.051 & -0.001 \\
\midrule
Label bias & 0 (c) & 0.105 & 0.062 & 0.100 & 0.068 & 0.032 & 0.062 & 0.046 & -0.003 \\
 & 0.1 (b) & 0.133 & 0.068 & 0.131 & 0.093 & 0.039 & 0.059 & 0.046 & -0.002 \\
 & 0.1 (c) & 0.131 & 0.070 & 0.130 & 0.088 & 0.034 & 0.058 & 0.051 & -0.003 \\
 & 0.2 (b) & 0.196 & 0.080 & 0.195 & 0.081 & 0.047 & 0.057 & 0.037 & -0.002 \\
 & 0.2 (c) & 0.184 & 0.085 & 0.180 & 0.067 & 0.037 & 0.055 & 0.045 & -0.001 \\
 & 0.3 (b) & 0.265 & 0.098 & 0.265 & 0.106 & 0.058 & 0.037 & 0.047 & +0.001 \\
 & 0.3 (c) & 0.242 & 0.088 & 0.242 & 0.092 & 0.043 & 0.039 & 0.047 & -0.000 \\
 & 0.4 (b) & 0.356 & 0.142 & 0.352 & 0.211 & 0.089 & 0.029 & 0.027 & +0.004 \\
 & 0.4 (c) & 0.320 & 0.099 & 0.316 & 0.086 & 0.039 & 0.029 & 0.044 & +0.002 \\
 & 0.5 (b) & 0.451 & 0.218 & 0.443 & 0.209 & 0.194 & 0.026 & 0.059 & +0.007 \\
 & 0.5 (c) & 0.417 & 0.139 & 0.413 & 0.066 & 0.052 & 0.028 & 0.047 & +0.005 \\
\midrule
Positives removed & 0.25 & 0.156 & 0.068 & 0.162 & 0.102 & 0.042 & 0.060 & 0.050 & -0.002 \\
 & 0.5 & 0.254 & 0.106 & 0.249 & 0.070 & 0.065 & 0.044 & 0.052 & +0.000 \\
 & 0.75 & 0.357 & 0.164 & 0.358 & 0.073 & 0.052 & 0.046 & 0.044 & +0.005 \\
\midrule
Audit size & 100 & 0.105 & 0.079 & 0.101 & 0.103 & 0.101 &  & 0.158 & -0.006 \\
 & 250 & 0.105 & 0.060 & 0.106 & 0.099 & 0.061 &  & 0.095 & -0.003 \\
 & 500 & 0.105 & 0.053 & 0.098 & 0.101 & 0.047 &  & 0.077 & -0.002 \\
 & 1000 & 0.105 & 0.073 & 0.102 & 0.084 & 0.048 &  & 0.037 & -0.002 \\
 & 2500 (0.05) & 0.105 & 0.057 & 0.102 & 0.086 & 0.035 &  & 0.079 & -0.002 \\
 & 2500 (0.1) & 0.105 & 0.048 & 0.104 & 0.094 & 0.040 &  & 0.057 & -0.002 \\
 & 2500 (0.5) & 0.105 & 0.064 & 0.100 & 0.079 & 0.034 &  & 0.048 & -0.002 \\
 & 2500 & 0.105 & 0.062 & 0.100 & 0.066 & 0.033 &  & 0.046 & -0.003 \\
\bottomrule
\end{tabular}
\end{table*}

\begin{table*}[p]\centering\footnotesize
\caption{Imbalance experiments, ACS Income, sex (3 seeds): mean test EOD. Label bias: c = clean audit labels, b = biased audit labels. Audit size is per audit split; a share in brackets fixes the share of the group of concern in the audit set. $\Delta$AUROC: mean change in test AUROC from pruning. $^*$Group thresholds use the attribute at prediction time.}
\label{tab:imbalance_acs_income_sex}
\setlength{\tabcolsep}{2.5pt}
\begin{tabular}{llcccccccc}
\toprule
Setting & Level & Unedited & Prune & Random & Last layer & Fine-tune & Reweigh & Thresh.$^*$ & $\Delta$AUROC \\
\midrule
Minority share & 0.01 & 0.060 & 0.011 & 0.049 & 0.008 & 0.009 & 0.024 & 0.012 & -0.002 \\
 & 0.02 & 0.074 & 0.008 & 0.066 & 0.014 & 0.010 & 0.012 & 0.014 & -0.003 \\
 & 0.05 & 0.106 & 0.007 & 0.102 & 0.027 & 0.010 & 0.016 & 0.009 & -0.003 \\
 & 0.1 & 0.070 & 0.013 & 0.064 & 0.011 & 0.013 & 0.021 & 0.009 & -0.003 \\
 & 0.3 & 0.073 & 0.015 & 0.066 & 0.016 & 0.017 & 0.005 & 0.011 & -0.004 \\
 & 0.5 & 0.069 & 0.015 & 0.065 & 0.018 & 0.018 & 0.013 & 0.012 & -0.004 \\
\midrule
Label bias & 0 (c) & 0.066 & 0.015 & 0.065 & 0.009 & 0.024 & 0.014 & 0.014 & -0.005 \\
 & 0.1 (b) & 0.109 & 0.010 & 0.112 & 0.018 & 0.019 & 0.008 & 0.011 & -0.003 \\
 & 0.1 (c) & 0.084 & 0.032 & 0.087 & 0.007 & 0.040 & 0.014 & 0.014 & -0.004 \\
 & 0.2 (b) & 0.175 & 0.050 & 0.179 & 0.023 & 0.007 & 0.014 & 0.007 & +0.000 \\
 & 0.2 (c) & 0.117 & 0.022 & 0.122 & 0.015 & 0.041 & 0.015 & 0.011 & -0.002 \\
 & 0.3 (b) & 0.257 & 0.106 & 0.269 & 0.027 & 0.070 & 0.016 & 0.006 & +0.004 \\
 & 0.3 (c) & 0.166 & 0.015 & 0.166 & 0.018 & 0.040 & 0.017 & 0.009 & +0.001 \\
 & 0.4 (b) & 0.388 & 0.188 & 0.399 & 0.140 & 0.141 & 0.037 & 0.009 & +0.009 \\
 & 0.4 (c) & 0.216 & 0.042 & 0.227 & 0.037 & 0.040 & 0.006 & 0.009 & +0.006 \\
 & 0.5 (b) & 0.529 & 0.326 & 0.539 & 0.430 & 0.247 & 0.081 & 0.009 & +0.010 \\
 & 0.5 (c) & 0.284 & 0.080 & 0.296 & 0.033 & 0.033 & 0.006 & 0.010 & +0.012 \\
\midrule
Positives removed & 0.25 & 0.112 & 0.014 & 0.112 & 0.021 & 0.027 & 0.017 & 0.011 & -0.004 \\
 & 0.5 & 0.170 & 0.013 & 0.168 & 0.023 & 0.024 & 0.007 & 0.011 & -0.001 \\
 & 0.75 & 0.297 & 0.079 & 0.291 & 0.043 & 0.020 & 0.014 & 0.008 & +0.009 \\
\midrule
Audit size & 100 & 0.066 & 0.044 & 0.068 & 0.068 & 0.043 &  & 0.063 & -0.004 \\
 & 250 & 0.066 & 0.020 & 0.062 & 0.046 & 0.027 &  & 0.082 & -0.006 \\
 & 500 & 0.066 & 0.030 & 0.066 & 0.044 & 0.035 &  & 0.037 & -0.006 \\
 & 1000 & 0.066 & 0.021 & 0.064 & 0.040 & 0.027 &  & 0.025 & -0.006 \\
 & 2500 (0.05) & 0.066 & 0.017 & 0.062 & 0.055 & 0.032 &  & 0.036 & -0.003 \\
 & 2500 (0.1) & 0.066 & 0.036 & 0.067 & 0.030 & 0.032 &  & 0.058 & -0.007 \\
 & 2500 (0.5) & 0.066 & 0.015 & 0.061 & 0.044 & 0.015 &  & 0.009 & -0.004 \\
 & 2500 & 0.066 & 0.023 & 0.065 & 0.026 & 0.024 &  & 0.011 & -0.004 \\
\bottomrule
\end{tabular}
\end{table*}

\FloatBarrier
\section{Sensitivity}

\begin{figure}[h]
\centering
\includegraphics[width=\textwidth]{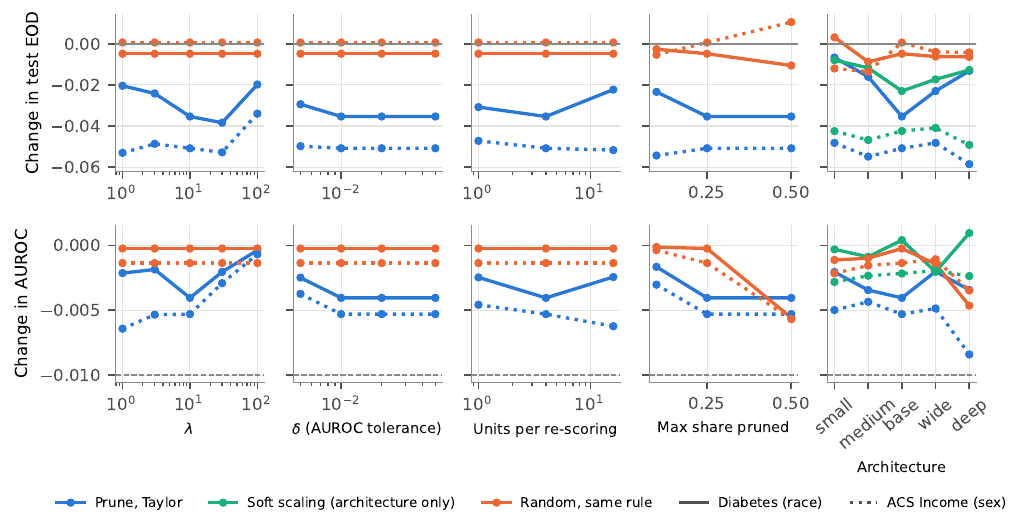}
\caption{Sensitivity to the trade-off weight $\lambda$, the AUROC tolerance
$\delta$, the number of units removed between re-scorings, the largest share
of units that may be pruned, and the architecture. Change in test EOD (top)
and AUROC (bottom) against the unedited model, mean over 3 seeds. Dashed line:
the 0.01 AUROC tolerance.}
\label{fig:sensitivity}
\end{figure}

Figure~\ref{fig:sensitivity} varies one setting at a time (3 seeds). On ACS
Income the gain was stable across all settings and architectures (Main text,
Section 5.6). On Diabetes readmission the gains varied more (0.007 to 0.038)
and were smallest for the smaller and deeper networks, again reflecting a
small and noisy gap. Random pruning with the same rule stayed near zero in
every setting.

\FloatBarrier
\section{Planted-bias benchmark: details}

Table~\ref{tab:synthetic} gives precision and recall of the edited units
against the known attribute tower (two-tower network, $\beta = 0.2$ and 0.4,
10 seeds per setting). With clean audit labels, 30\% of the units pruned by the
Taylor score lay in the tower, against 12.5\% by chance, and pruning about a
tenth of the tower brought the gap to the level of switching off the whole
tower (0.017 against 0.014). With biased audit labels the edited gap was 0.043,
because the audit labels hide part of the bias; soft scaling was affected more
(0.078). The activation-difference score located the tower much better
(precision 0.72, recall 0.69 with clean audit labels), as expected for a score
that targets units encoding the attribute rather than units that cause the
gap, and it was also less affected by biased audit labels (0.025). Random
pruning with the same rule lowered the gap somewhat in the two-tower network,
where one random unit in eight lies in the attribute tower, and by less than
0.03 in the plain network.

\begin{table}[t]\centering\small
\caption{Planted-bias benchmark (two-tower network, label bias 0.2 and 0.4, both minority shares, 10 seeds each). Precision: share of edited units that lie in the attribute tower. Recall: share of the attribute tower that was edited. EOD and AUROC use the clean test labels.}
\label{tab:synthetic}
\setlength{\tabcolsep}{3pt}
\begin{tabular}{llccccc}
\toprule
Method & Audit & Precision & Recall & Units edited & EOD & AUROC \\
\midrule
Prune, Taylor (primary) & clean & 0.30 & 0.10 & 54.0 & 0.017 & 0.845 \\
Prune, Taylor (primary) & biased & 0.38 & 0.07 & 38.3 & 0.043 & 0.847 \\
Prune, exact & clean & 0.34 & 0.11 & 42.8 & 0.017 & 0.849 \\
Prune, exact & biased & 0.27 & 0.12 & 58.5 & 0.043 & 0.850 \\
Prune, activation diff. & clean & 0.72 & 0.69 & 65.3 & 0.016 & 0.847 \\
Prune, activation diff. & biased & 0.64 & 0.66 & 74.2 & 0.025 & 0.848 \\
Soft scaling & clean & 0.27 & 0.15 & 99.0 & 0.016 & 0.850 \\
Soft scaling & biased & 0.17 & 0.10 & 82.8 & 0.078 & 0.849 \\
\midrule
Tower switched off (oracle edit) & either & 1.00 & 1.00 & 56 & 0.014 & 0.851 \\
Unedited & either & & & 0 & 0.171 & 0.846 \\
\bottomrule
\end{tabular}
\end{table}

\FloatBarrier
\section{Pruning paths on the census tasks}

\begin{figure}[h]
\centering
\includegraphics[width=0.75\textwidth]{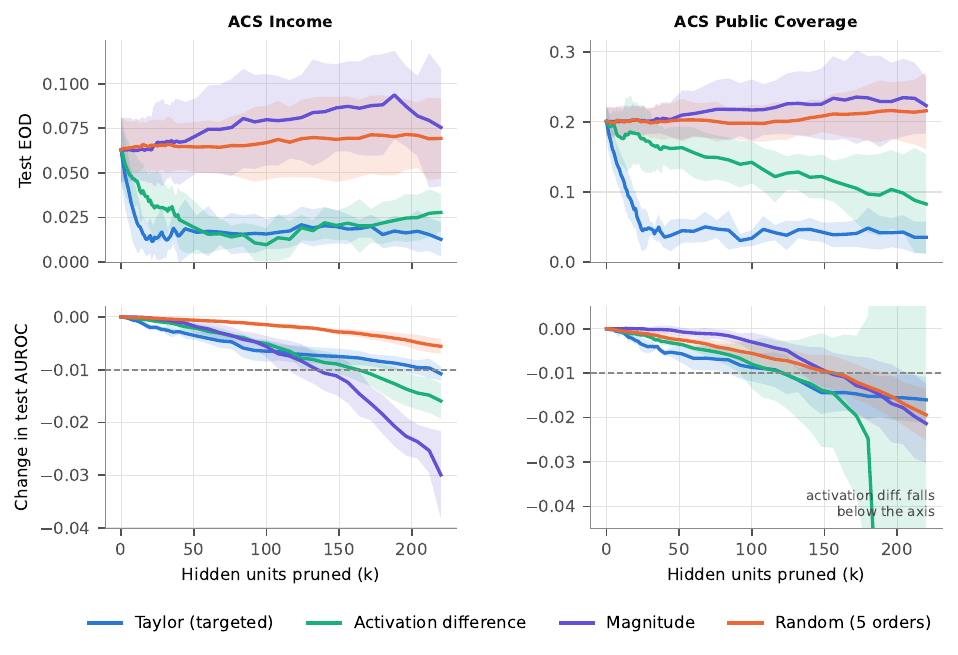}
\caption{Full pruning paths on ACS Income and ACS Public Coverage (5 seeds).
On ACS Income, targeted pruning removed 54\% of the gap with 8 units and 73\%
with 20.}
\label{fig:paths_acs}
\end{figure}

\FloatBarrier
\section{All methods and secondary configurations}

Tables~\ref{tab:main_full} and \ref{tab:main_full_2} list all 17 methods on
the six health tasks, and Tables~\ref{tab:secondary} to
\ref{tab:secondary_6} all secondary configurations.

\begin{table*}[p]\centering\footnotesize
\caption{All methods on the six health tasks (test sets, 10 seeds). Mean, and for EOD and the paired changes ($\Delta$, against the unedited model) the half-width of the 95\% CI over seeds. $^*$Hard classifier at its own operating point; group thresholds also use the attribute at prediction time.}
\label{tab:main_full}
\setlength{\tabcolsep}{3.5pt}
\begin{tabular}{lcccccc}
\toprule
Method & AUROC & $\Delta$AUROC & EOD & $\Delta$EOD & Worst-group AUROC & ECE \\
\midrule
\multicolumn{7}{l}{\textit{NHANES 10-year mortality, race}} \\
Unedited (ERM) & 0.877 &  & 0.163 $\pm$ 0.025 &  & 0.840 & 0.021 \\
Prune, Taylor (primary) & 0.874 & -0.003 $\pm$ 0.002 & 0.088 $\pm$ 0.023 & -0.075 $\pm$ 0.036 & 0.836 & 0.048 \\
Prune, exact & 0.874 & -0.003 $\pm$ 0.002 & 0.086 $\pm$ 0.022 & -0.076 $\pm$ 0.030 & 0.836 & 0.037 \\
Prune, activation diff. & 0.873 & -0.004 $\pm$ 0.003 & 0.102 $\pm$ 0.019 & -0.060 $\pm$ 0.017 & 0.834 & 0.103 \\
Soft scaling & 0.873 & -0.004 $\pm$ 0.003 & 0.092 $\pm$ 0.020 & -0.071 $\pm$ 0.028 & 0.836 & 0.022 \\
Layer scaling & 0.877 & -0.000 $\pm$ 0.000 & 0.154 $\pm$ 0.029 & -0.009 $\pm$ 0.011 & 0.839 & 0.191 \\
Random prune, same rule & 0.874 & -0.003 $\pm$ 0.001 & 0.158 $\pm$ 0.026 & -0.005 $\pm$ 0.012 & 0.835 & 0.141 \\
Random prune, matched k & 0.875 & -0.002 $\pm$ 0.001 & 0.156 $\pm$ 0.020 & -0.007 $\pm$ 0.009 & 0.837 & 0.095 \\
Magnitude prune & 0.874 & -0.003 $\pm$ 0.002 & 0.168 $\pm$ 0.025 & +0.006 $\pm$ 0.012 & 0.835 & 0.078 \\
Input ablation & 0.876 & -0.001 $\pm$ 0.000 & 0.091 $\pm$ 0.021 & -0.071 $\pm$ 0.020 & 0.840 & 0.025 \\
Last-layer retrain & 0.874 & -0.003 $\pm$ 0.003 & 0.144 $\pm$ 0.030 & -0.019 $\pm$ 0.023 & 0.836 & 0.138 \\
Full fine-tune & 0.873 & -0.005 $\pm$ 0.003 & 0.084 $\pm$ 0.019 & -0.079 $\pm$ 0.027 & 0.834 & 0.028 \\
Reweighing & 0.877 & -0.001 $\pm$ 0.000 & 0.096 $\pm$ 0.025 & -0.067 $\pm$ 0.015 & 0.840 & 0.019 \\
Adversarial & 0.875 & -0.002 $\pm$ 0.002 & 0.072 $\pm$ 0.026 & -0.091 $\pm$ 0.024 & 0.839 & 0.024 \\
Exp. gradient (LR)$^*$ & NA & NA & 0.047 $\pm$ 0.017 & -0.116 $\pm$ 0.020 & NA & NA \\
Group thresholds$^*$ & NA & NA & 0.059 $\pm$ 0.015 & -0.103 $\pm$ 0.022 & NA & NA \\
\midrule
\multicolumn{7}{l}{\textit{MEPS high utilization, race}} \\
Unedited (ERM) & 0.839 &  & 0.108 $\pm$ 0.024 &  & 0.823 & 0.023 \\
Prune, Taylor (primary) & 0.837 & -0.002 $\pm$ 0.001 & 0.059 $\pm$ 0.015 & -0.048 $\pm$ 0.016 & 0.821 & 0.035 \\
Prune, exact & 0.837 & -0.002 $\pm$ 0.001 & 0.059 $\pm$ 0.014 & -0.049 $\pm$ 0.015 & 0.822 & 0.029 \\
Prune, activation diff. & 0.836 & -0.003 $\pm$ 0.002 & 0.062 $\pm$ 0.020 & -0.046 $\pm$ 0.015 & 0.820 & 0.284 \\
Soft scaling & 0.837 & -0.002 $\pm$ 0.001 & 0.044 $\pm$ 0.018 & -0.064 $\pm$ 0.024 & 0.824 & 0.016 \\
Layer scaling & 0.839 & +0.000 $\pm$ 0.000 & 0.108 $\pm$ 0.026 & -0.000 $\pm$ 0.007 & 0.823 & 0.129 \\
Random prune, same rule & 0.838 & -0.001 $\pm$ 0.000 & 0.106 $\pm$ 0.023 & -0.002 $\pm$ 0.004 & 0.823 & 0.135 \\
Random prune, matched k & 0.839 & -0.000 $\pm$ 0.000 & 0.108 $\pm$ 0.024 & +0.000 $\pm$ 0.004 & 0.823 & 0.064 \\
Magnitude prune & 0.839 & -0.000 $\pm$ 0.001 & 0.101 $\pm$ 0.024 & -0.007 $\pm$ 0.007 & 0.823 & 0.046 \\
Input ablation & 0.835 & -0.004 $\pm$ 0.001 & 0.035 $\pm$ 0.016 & -0.072 $\pm$ 0.032 & 0.823 & 0.026 \\
Last-layer retrain & 0.835 & -0.004 $\pm$ 0.002 & 0.062 $\pm$ 0.031 & -0.045 $\pm$ 0.026 & 0.820 & 0.152 \\
Full fine-tune & 0.834 & -0.005 $\pm$ 0.003 & 0.036 $\pm$ 0.012 & -0.072 $\pm$ 0.028 & 0.821 & 0.023 \\
Reweighing & 0.834 & -0.005 $\pm$ 0.002 & 0.057 $\pm$ 0.021 & -0.051 $\pm$ 0.042 & 0.823 & 0.025 \\
Adversarial & 0.836 & -0.003 $\pm$ 0.002 & 0.050 $\pm$ 0.025 & -0.057 $\pm$ 0.032 & 0.823 & 0.023 \\
Exp. gradient (LR)$^*$ & NA & NA & 0.032 $\pm$ 0.014 & -0.075 $\pm$ 0.023 & NA & NA \\
Group thresholds$^*$ & NA & NA & 0.051 $\pm$ 0.017 & -0.056 $\pm$ 0.026 & NA & NA \\
\midrule
\multicolumn{7}{l}{\textit{BRFSS diabetes, race}} \\
Unedited (ERM) & 0.830 &  & 0.230 $\pm$ 0.023 &  & 0.815 & 0.010 \\
Prune, Taylor (primary) & 0.827 & -0.004 $\pm$ 0.001 & 0.096 $\pm$ 0.025 & -0.133 $\pm$ 0.019 & 0.812 & 0.027 \\
Prune, exact & 0.827 & -0.003 $\pm$ 0.001 & 0.101 $\pm$ 0.027 & -0.129 $\pm$ 0.018 & 0.812 & 0.025 \\
Prune, activation diff. & 0.826 & -0.004 $\pm$ 0.001 & 0.087 $\pm$ 0.020 & -0.143 $\pm$ 0.026 & 0.813 & 0.191 \\
Soft scaling & 0.827 & -0.003 $\pm$ 0.001 & 0.035 $\pm$ 0.013 & -0.195 $\pm$ 0.023 & 0.814 & 0.006 \\
Layer scaling & 0.830 & +0.000 $\pm$ 0.000 & 0.234 $\pm$ 0.023 & +0.005 $\pm$ 0.007 & 0.814 & 0.110 \\
Random prune, same rule & 0.829 & -0.001 $\pm$ 0.000 & 0.227 $\pm$ 0.023 & -0.003 $\pm$ 0.006 & 0.813 & 0.146 \\
Random prune, matched k & 0.829 & -0.001 $\pm$ 0.000 & 0.227 $\pm$ 0.022 & -0.003 $\pm$ 0.008 & 0.814 & 0.097 \\
Magnitude prune & 0.830 & -0.000 $\pm$ 0.000 & 0.225 $\pm$ 0.022 & -0.005 $\pm$ 0.008 & 0.814 & 0.013 \\
Input ablation & 0.829 & -0.001 $\pm$ 0.000 & 0.055 $\pm$ 0.011 & -0.175 $\pm$ 0.018 & 0.814 & 0.014 \\
Last-layer retrain & 0.826 & -0.005 $\pm$ 0.001 & 0.134 $\pm$ 0.033 & -0.096 $\pm$ 0.040 & 0.811 & 0.208 \\
Full fine-tune & 0.826 & -0.004 $\pm$ 0.001 & 0.029 $\pm$ 0.008 & -0.200 $\pm$ 0.023 & 0.814 & 0.007 \\
Reweighing & 0.828 & -0.002 $\pm$ 0.000 & 0.032 $\pm$ 0.014 & -0.198 $\pm$ 0.029 & 0.815 & 0.011 \\
Adversarial & 0.828 & -0.002 $\pm$ 0.001 & 0.030 $\pm$ 0.010 & -0.200 $\pm$ 0.024 & 0.814 & 0.011 \\
Exp. gradient (LR)$^*$ & NA & NA & 0.032 $\pm$ 0.008 & -0.198 $\pm$ 0.020 & NA & NA \\
Group thresholds$^*$ & NA & NA & 0.026 $\pm$ 0.004 & -0.204 $\pm$ 0.024 & NA & NA \\
\bottomrule
\end{tabular}
\end{table*}

\begin{table*}[p]\centering\footnotesize
\caption{All methods on the six health tasks (test sets, 10 seeds) (continued).}
\label{tab:main_full_2}
\setlength{\tabcolsep}{3.5pt}
\begin{tabular}{lcccccc}
\toprule
Method & AUROC & $\Delta$AUROC & EOD & $\Delta$EOD & Worst-group AUROC & ECE \\
\midrule
\multicolumn{7}{l}{\textit{Diabetes readmission, race}} \\
Unedited (ERM) & 0.647 &  & 0.049 $\pm$ 0.024 &  & 0.633 & 0.012 \\
Prune, Taylor (primary) & 0.645 & -0.002 $\pm$ 0.002 & 0.037 $\pm$ 0.017 & -0.011 $\pm$ 0.021 & 0.632 & 0.028 \\
Prune, exact & 0.645 & -0.002 $\pm$ 0.002 & 0.041 $\pm$ 0.018 & -0.008 $\pm$ 0.020 & 0.632 & 0.036 \\
Prune, activation diff. & 0.646 & -0.001 $\pm$ 0.001 & 0.043 $\pm$ 0.020 & -0.005 $\pm$ 0.016 & 0.632 & 0.040 \\
Soft scaling & 0.646 & -0.001 $\pm$ 0.002 & 0.033 $\pm$ 0.012 & -0.016 $\pm$ 0.018 & 0.630 & 0.010 \\
Layer scaling & 0.647 & -0.000 $\pm$ 0.000 & 0.049 $\pm$ 0.024 & +0.000 $\pm$ 0.001 & 0.633 & 0.060 \\
Random prune, same rule & 0.646 & -0.001 $\pm$ 0.001 & 0.044 $\pm$ 0.020 & -0.004 $\pm$ 0.007 & 0.632 & 0.143 \\
Random prune, matched k & 0.647 & -0.000 $\pm$ 0.001 & 0.048 $\pm$ 0.023 & -0.000 $\pm$ 0.003 & 0.633 & 0.054 \\
Magnitude prune & 0.647 & -0.000 $\pm$ 0.001 & 0.048 $\pm$ 0.025 & -0.001 $\pm$ 0.006 & 0.634 & 0.013 \\
Input ablation & 0.646 & -0.001 $\pm$ 0.000 & 0.045 $\pm$ 0.019 & -0.004 $\pm$ 0.013 & 0.633 & 0.012 \\
Last-layer retrain & 0.647 & +0.000 $\pm$ 0.000 & 0.049 $\pm$ 0.024 & -0.000 $\pm$ 0.000 & 0.634 & 0.050 \\
Full fine-tune & 0.647 & +0.000 $\pm$ 0.002 & 0.033 $\pm$ 0.016 & -0.015 $\pm$ 0.026 & 0.631 & 0.010 \\
Reweighing & 0.647 & +0.000 $\pm$ 0.001 & 0.034 $\pm$ 0.017 & -0.015 $\pm$ 0.013 & 0.633 & 0.015 \\
Adversarial & 0.647 & +0.000 $\pm$ 0.001 & 0.054 $\pm$ 0.024 & +0.005 $\pm$ 0.031 & 0.635 & 0.013 \\
Exp. gradient (LR)$^*$ & NA & NA & 0.033 $\pm$ 0.014 & -0.016 $\pm$ 0.018 & NA & NA \\
Group thresholds$^*$ & NA & NA & 0.041 $\pm$ 0.019 & -0.007 $\pm$ 0.031 & NA & NA \\
\midrule
\multicolumn{7}{l}{\textit{Chest X-ray findings, sex}} \\
Unedited (ERM) & 0.727 &  & 0.057 $\pm$ 0.022 &  & 0.713 & 0.044 \\
Prune, Taylor (primary) & 0.724 & -0.004 $\pm$ 0.003 & 0.063 $\pm$ 0.027 & +0.007 $\pm$ 0.015 & 0.710 & 0.094 \\
Prune, exact & 0.724 & -0.003 $\pm$ 0.004 & 0.064 $\pm$ 0.024 & +0.007 $\pm$ 0.014 & 0.710 & 0.084 \\
Prune, activation diff. & 0.725 & -0.002 $\pm$ 0.003 & 0.061 $\pm$ 0.020 & +0.004 $\pm$ 0.010 & 0.712 & 0.041 \\
Soft scaling & 0.725 & -0.002 $\pm$ 0.003 & 0.061 $\pm$ 0.025 & +0.005 $\pm$ 0.015 & 0.711 & 0.035 \\
Layer scaling & 0.727 & -0.000 $\pm$ 0.000 & 0.057 $\pm$ 0.023 & +0.001 $\pm$ 0.004 & 0.713 & 0.142 \\
Random prune, same rule & 0.726 & -0.002 $\pm$ 0.001 & 0.057 $\pm$ 0.019 & +0.000 $\pm$ 0.007 & 0.712 & 0.084 \\
Random prune, matched k & 0.727 & -0.001 $\pm$ 0.001 & 0.055 $\pm$ 0.019 & -0.002 $\pm$ 0.006 & 0.712 & 0.060 \\
Magnitude prune & 0.725 & -0.003 $\pm$ 0.002 & 0.054 $\pm$ 0.030 & -0.002 $\pm$ 0.015 & 0.711 & 0.120 \\
Last-layer retrain & 0.727 & -0.000 $\pm$ 0.003 & 0.054 $\pm$ 0.023 & -0.003 $\pm$ 0.009 & 0.713 & 0.056 \\
Full fine-tune & 0.724 & -0.003 $\pm$ 0.003 & 0.071 $\pm$ 0.024 & +0.015 $\pm$ 0.014 & 0.710 & 0.033 \\
Reweighing & 0.727 & -0.000 $\pm$ 0.001 & 0.056 $\pm$ 0.022 & -0.001 $\pm$ 0.005 & 0.714 & 0.045 \\
Adversarial & 0.727 & -0.000 $\pm$ 0.003 & 0.061 $\pm$ 0.027 & +0.004 $\pm$ 0.024 & 0.711 & 0.036 \\
Exp. gradient (LR)$^*$ & NA & NA & 0.043 $\pm$ 0.019 & -0.014 $\pm$ 0.028 & NA & NA \\
Group thresholds$^*$ & NA & NA & 0.081 $\pm$ 0.029 & +0.024 $\pm$ 0.032 & NA & NA \\
\midrule
\multicolumn{7}{l}{\textit{ACS Public Coverage, race}} \\
Unedited (ERM) & 0.773 &  & 0.197 $\pm$ 0.014 &  & 0.767 & 0.016 \\
Prune, Taylor (primary) & 0.766 & -0.007 $\pm$ 0.001 & 0.033 $\pm$ 0.012 & -0.164 $\pm$ 0.022 & 0.764 & 0.030 \\
Prune, exact & 0.766 & -0.007 $\pm$ 0.001 & 0.032 $\pm$ 0.011 & -0.165 $\pm$ 0.020 & 0.764 & 0.027 \\
Prune, activation diff. & 0.766 & -0.007 $\pm$ 0.002 & 0.115 $\pm$ 0.025 & -0.082 $\pm$ 0.024 & 0.762 & 0.080 \\
Soft scaling & 0.769 & -0.004 $\pm$ 0.001 & 0.051 $\pm$ 0.015 & -0.146 $\pm$ 0.025 & 0.767 & 0.012 \\
Layer scaling & 0.773 & -0.000 $\pm$ 0.000 & 0.194 $\pm$ 0.015 & -0.003 $\pm$ 0.003 & 0.767 & 0.131 \\
Random prune, same rule & 0.767 & -0.006 $\pm$ 0.001 & 0.187 $\pm$ 0.017 & -0.010 $\pm$ 0.010 & 0.761 & 0.100 \\
Random prune, matched k & 0.768 & -0.005 $\pm$ 0.001 & 0.199 $\pm$ 0.023 & +0.002 $\pm$ 0.012 & 0.762 & 0.083 \\
Magnitude prune & 0.769 & -0.004 $\pm$ 0.001 & 0.202 $\pm$ 0.023 & +0.005 $\pm$ 0.012 & 0.764 & 0.055 \\
Input ablation & 0.769 & -0.004 $\pm$ 0.001 & 0.134 $\pm$ 0.010 & -0.063 $\pm$ 0.013 & 0.764 & 0.029 \\
Last-layer retrain & 0.767 & -0.006 $\pm$ 0.002 & 0.094 $\pm$ 0.032 & -0.103 $\pm$ 0.026 & 0.762 & 0.077 \\
Full fine-tune & 0.768 & -0.005 $\pm$ 0.002 & 0.069 $\pm$ 0.018 & -0.128 $\pm$ 0.029 & 0.767 & 0.015 \\
Reweighing & 0.770 & -0.003 $\pm$ 0.001 & 0.057 $\pm$ 0.015 & -0.140 $\pm$ 0.020 & 0.767 & 0.016 \\
Adversarial & 0.771 & -0.002 $\pm$ 0.001 & 0.064 $\pm$ 0.023 & -0.133 $\pm$ 0.031 & 0.767 & 0.015 \\
Exp. gradient (LR)$^*$ & NA & NA & 0.021 $\pm$ 0.008 & -0.176 $\pm$ 0.016 & NA & NA \\
Group thresholds$^*$ & NA & NA & 0.063 $\pm$ 0.015 & -0.134 $\pm$ 0.021 & NA & NA \\
\bottomrule
\end{tabular}
\end{table*}

\clearpage
\begin{table*}[p]\centering\footnotesize
\caption{Secondary configurations: other attributes, models trained without the attribute as an input, and ACS Income. Five seeds, except ACS Income by sex (10).}
\label{tab:secondary}
\setlength{\tabcolsep}{3.5pt}
\begin{tabular}{lcccccc}
\toprule
Method & AUROC & $\Delta$AUROC & EOD & $\Delta$EOD & Worst-group AUROC & ECE \\
\midrule
\multicolumn{7}{l}{\textit{Chest X-ray findings, age}} \\
Unedited (ERM) & 0.725 &  & 0.083 $\pm$ 0.034 &  & 0.710 & 0.050 \\
Prune, Taylor (primary) & 0.724 & -0.001 $\pm$ 0.006 & 0.066 $\pm$ 0.043 & -0.016 $\pm$ 0.014 & 0.707 & 0.080 \\
Prune, exact & 0.723 & -0.002 $\pm$ 0.007 & 0.069 $\pm$ 0.045 & -0.014 $\pm$ 0.021 & 0.705 & 0.073 \\
Prune, activation diff. & 0.715 & -0.010 $\pm$ 0.008 & 0.068 $\pm$ 0.030 & -0.014 $\pm$ 0.025 & 0.698 & 0.111 \\
Soft scaling & 0.725 & +0.000 $\pm$ 0.003 & 0.081 $\pm$ 0.034 & -0.002 $\pm$ 0.013 & 0.705 & 0.048 \\
Layer scaling & 0.724 & -0.001 $\pm$ 0.003 & 0.082 $\pm$ 0.041 & -0.001 $\pm$ 0.021 & 0.708 & 0.154 \\
Random prune, same rule & 0.724 & -0.002 $\pm$ 0.001 & 0.081 $\pm$ 0.037 & -0.002 $\pm$ 0.012 & 0.707 & 0.093 \\
Random prune, matched k & 0.725 & +0.000 $\pm$ 0.000 & 0.080 $\pm$ 0.035 & -0.003 $\pm$ 0.005 & 0.709 & 0.069 \\
Magnitude prune & 0.722 & -0.003 $\pm$ 0.004 & 0.069 $\pm$ 0.034 & -0.014 $\pm$ 0.005 & 0.707 & 0.139 \\
Last-layer retrain & 0.726 & +0.001 $\pm$ 0.002 & 0.084 $\pm$ 0.038 & +0.002 $\pm$ 0.015 & 0.710 & 0.043 \\
Full fine-tune & 0.724 & -0.001 $\pm$ 0.005 & 0.075 $\pm$ 0.043 & -0.007 $\pm$ 0.012 & 0.704 & 0.039 \\
Reweighing & 0.726 & +0.001 $\pm$ 0.005 & 0.071 $\pm$ 0.029 & -0.012 $\pm$ 0.022 & 0.710 & 0.040 \\
Adversarial & 0.725 & +0.000 $\pm$ 0.000 & 0.083 $\pm$ 0.034 & +0.000 $\pm$ 0.000 & 0.710 & 0.050 \\
Exp. gradient (LR)$^*$ & NA & NA & 0.056 $\pm$ 0.027 & -0.027 $\pm$ 0.021 & NA & NA \\
Group thresholds$^*$ & NA & NA & 0.107 $\pm$ 0.053 & +0.024 $\pm$ 0.082 & NA & NA \\
\midrule
\multicolumn{7}{l}{\textit{NHANES mortality, race (no attribute input)}} \\
Unedited (ERM) & 0.875 &  & 0.095 $\pm$ 0.050 &  & 0.842 & 0.020 \\
Prune, Taylor (primary) & 0.873 & -0.003 $\pm$ 0.003 & 0.058 $\pm$ 0.046 & -0.037 $\pm$ 0.045 & 0.840 & 0.050 \\
Prune, exact & 0.873 & -0.002 $\pm$ 0.003 & 0.067 $\pm$ 0.034 & -0.028 $\pm$ 0.023 & 0.841 & 0.045 \\
Prune, activation diff. & 0.873 & -0.003 $\pm$ 0.003 & 0.081 $\pm$ 0.039 & -0.014 $\pm$ 0.022 & 0.839 & 0.101 \\
Soft scaling & 0.874 & -0.002 $\pm$ 0.002 & 0.075 $\pm$ 0.031 & -0.020 $\pm$ 0.040 & 0.841 & 0.023 \\
Layer scaling & 0.875 & -0.000 $\pm$ 0.000 & 0.088 $\pm$ 0.038 & -0.007 $\pm$ 0.015 & 0.842 & 0.104 \\
Random prune, same rule & 0.873 & -0.003 $\pm$ 0.002 & 0.087 $\pm$ 0.043 & -0.007 $\pm$ 0.021 & 0.839 & 0.147 \\
Random prune, matched k & 0.874 & -0.002 $\pm$ 0.001 & 0.092 $\pm$ 0.039 & -0.003 $\pm$ 0.020 & 0.839 & 0.101 \\
Magnitude prune & 0.873 & -0.003 $\pm$ 0.004 & 0.095 $\pm$ 0.054 & +0.001 $\pm$ 0.022 & 0.839 & 0.069 \\
Last-layer retrain & 0.875 & -0.000 $\pm$ 0.001 & 0.090 $\pm$ 0.049 & -0.005 $\pm$ 0.016 & 0.841 & 0.063 \\
Full fine-tune & 0.873 & -0.002 $\pm$ 0.005 & 0.070 $\pm$ 0.047 & -0.024 $\pm$ 0.042 & 0.840 & 0.023 \\
Reweighing & 0.876 & +0.000 $\pm$ 0.001 & 0.075 $\pm$ 0.040 & -0.019 $\pm$ 0.013 & 0.843 & 0.019 \\
Adversarial & 0.875 & -0.001 $\pm$ 0.002 & 0.057 $\pm$ 0.031 & -0.038 $\pm$ 0.040 & 0.843 & 0.020 \\
Exp. gradient (LR)$^*$ & NA & NA & 0.042 $\pm$ 0.031 & -0.053 $\pm$ 0.050 & NA & NA \\
Group thresholds$^*$ & NA & NA & 0.061 $\pm$ 0.014 & -0.034 $\pm$ 0.043 & NA & NA \\
\midrule
\multicolumn{7}{l}{\textit{MEPS utilization, race (no attribute input)}} \\
Unedited (ERM) & 0.837 &  & 0.044 $\pm$ 0.028 &  & 0.824 & 0.026 \\
Prune, Taylor (primary) & 0.836 & -0.001 $\pm$ 0.002 & 0.045 $\pm$ 0.017 & +0.000 $\pm$ 0.037 & 0.824 & 0.050 \\
Prune, exact & 0.836 & -0.001 $\pm$ 0.003 & 0.060 $\pm$ 0.021 & +0.016 $\pm$ 0.035 & 0.824 & 0.042 \\
Prune, activation diff. & 0.833 & -0.004 $\pm$ 0.004 & 0.049 $\pm$ 0.030 & +0.004 $\pm$ 0.037 & 0.822 & 0.125 \\
Soft scaling & 0.832 & -0.006 $\pm$ 0.007 & 0.033 $\pm$ 0.039 & -0.012 $\pm$ 0.049 & 0.823 & 0.018 \\
Layer scaling & 0.838 & +0.000 $\pm$ 0.000 & 0.046 $\pm$ 0.033 & +0.001 $\pm$ 0.004 & 0.825 & 0.075 \\
Random prune, same rule & 0.837 & -0.000 $\pm$ 0.000 & 0.040 $\pm$ 0.020 & -0.004 $\pm$ 0.009 & 0.824 & 0.134 \\
Random prune, matched k & 0.837 & -0.000 $\pm$ 0.000 & 0.041 $\pm$ 0.024 & -0.003 $\pm$ 0.005 & 0.824 & 0.087 \\
Magnitude prune & 0.837 & -0.000 $\pm$ 0.001 & 0.036 $\pm$ 0.026 & -0.008 $\pm$ 0.016 & 0.825 & 0.043 \\
Last-layer retrain & 0.837 & -0.001 $\pm$ 0.002 & 0.048 $\pm$ 0.030 & +0.003 $\pm$ 0.010 & 0.823 & 0.059 \\
Full fine-tune & 0.832 & -0.006 $\pm$ 0.006 & 0.033 $\pm$ 0.031 & -0.011 $\pm$ 0.042 & 0.822 & 0.021 \\
Reweighing & 0.836 & -0.002 $\pm$ 0.003 & 0.044 $\pm$ 0.030 & -0.000 $\pm$ 0.051 & 0.824 & 0.028 \\
Adversarial & 0.836 & -0.002 $\pm$ 0.002 & 0.030 $\pm$ 0.029 & -0.014 $\pm$ 0.043 & 0.824 & 0.028 \\
Exp. gradient (LR)$^*$ & NA & NA & 0.038 $\pm$ 0.031 & -0.007 $\pm$ 0.044 & NA & NA \\
Group thresholds$^*$ & NA & NA & 0.034 $\pm$ 0.023 & -0.010 $\pm$ 0.040 & NA & NA \\
\bottomrule
\end{tabular}
\end{table*}

\begin{table*}[p]\centering\footnotesize
\caption{Secondary configurations: other attributes, models trained without the attribute as an input, and ACS Income (continued).}
\label{tab:secondary_2}
\setlength{\tabcolsep}{3.5pt}
\begin{tabular}{lcccccc}
\toprule
Method & AUROC & $\Delta$AUROC & EOD & $\Delta$EOD & Worst-group AUROC & ECE \\
\midrule
\multicolumn{7}{l}{\textit{BRFSS diabetes, race (no attribute input)}} \\
Unedited (ERM) & 0.829 &  & 0.065 $\pm$ 0.028 &  & 0.812 & 0.011 \\
Prune, Taylor (primary) & 0.826 & -0.003 $\pm$ 0.002 & 0.039 $\pm$ 0.026 & -0.025 $\pm$ 0.021 & 0.811 & 0.022 \\
Prune, exact & 0.825 & -0.003 $\pm$ 0.002 & 0.042 $\pm$ 0.025 & -0.023 $\pm$ 0.023 & 0.811 & 0.024 \\
Prune, activation diff. & 0.824 & -0.005 $\pm$ 0.003 & 0.038 $\pm$ 0.011 & -0.027 $\pm$ 0.019 & 0.811 & 0.259 \\
Soft scaling & 0.824 & -0.005 $\pm$ 0.003 & 0.033 $\pm$ 0.015 & -0.032 $\pm$ 0.021 & 0.810 & 0.007 \\
Layer scaling & 0.829 & +0.000 $\pm$ 0.000 & 0.065 $\pm$ 0.030 & +0.000 $\pm$ 0.005 & 0.812 & 0.083 \\
Random prune, same rule & 0.828 & -0.001 $\pm$ 0.000 & 0.064 $\pm$ 0.023 & -0.001 $\pm$ 0.007 & 0.812 & 0.118 \\
Random prune, matched k & 0.828 & -0.001 $\pm$ 0.000 & 0.067 $\pm$ 0.022 & +0.002 $\pm$ 0.010 & 0.812 & 0.087 \\
Magnitude prune & 0.828 & -0.000 $\pm$ 0.000 & 0.066 $\pm$ 0.021 & +0.001 $\pm$ 0.013 & 0.812 & 0.012 \\
Last-layer retrain & 0.829 & +0.000 $\pm$ 0.000 & 0.065 $\pm$ 0.028 & +0.000 $\pm$ 0.000 & 0.812 & 0.011 \\
Full fine-tune & 0.824 & -0.005 $\pm$ 0.002 & 0.033 $\pm$ 0.022 & -0.032 $\pm$ 0.021 & 0.812 & 0.008 \\
Reweighing & 0.829 & +0.000 $\pm$ 0.001 & 0.059 $\pm$ 0.019 & -0.005 $\pm$ 0.012 & 0.813 & 0.012 \\
Adversarial & 0.829 & +0.000 $\pm$ 0.001 & 0.054 $\pm$ 0.020 & -0.011 $\pm$ 0.031 & 0.812 & 0.011 \\
Exp. gradient (LR)$^*$ & NA & NA & 0.026 $\pm$ 0.011 & -0.039 $\pm$ 0.029 & NA & NA \\
Group thresholds$^*$ & NA & NA & 0.031 $\pm$ 0.014 & -0.034 $\pm$ 0.022 & NA & NA \\
\midrule
\multicolumn{7}{l}{\textit{NHANES mortality, sex}} \\
Unedited (ERM) & 0.873 &  & 0.064 $\pm$ 0.016 &  & 0.865 & 0.023 \\
Prune, Taylor (primary) & 0.868 & -0.005 $\pm$ 0.004 & 0.049 $\pm$ 0.031 & -0.014 $\pm$ 0.021 & 0.860 & 0.054 \\
Prune, exact & 0.869 & -0.005 $\pm$ 0.003 & 0.052 $\pm$ 0.029 & -0.011 $\pm$ 0.020 & 0.861 & 0.047 \\
Prune, activation diff. & 0.870 & -0.003 $\pm$ 0.004 & 0.041 $\pm$ 0.019 & -0.023 $\pm$ 0.019 & 0.862 & 0.078 \\
Soft scaling & 0.869 & -0.004 $\pm$ 0.004 & 0.054 $\pm$ 0.025 & -0.009 $\pm$ 0.014 & 0.860 & 0.024 \\
Layer scaling & 0.873 & -0.000 $\pm$ 0.001 & 0.064 $\pm$ 0.022 & -0.000 $\pm$ 0.019 & 0.864 & 0.198 \\
Random prune, same rule & 0.871 & -0.002 $\pm$ 0.001 & 0.057 $\pm$ 0.024 & -0.007 $\pm$ 0.011 & 0.863 & 0.085 \\
Random prune, matched k & 0.872 & -0.001 $\pm$ 0.002 & 0.065 $\pm$ 0.007 & +0.001 $\pm$ 0.020 & 0.863 & 0.065 \\
Magnitude prune & 0.870 & -0.003 $\pm$ 0.003 & 0.083 $\pm$ 0.018 & +0.019 $\pm$ 0.027 & 0.861 & 0.082 \\
Input ablation & 0.871 & -0.002 $\pm$ 0.001 & 0.055 $\pm$ 0.031 & -0.009 $\pm$ 0.029 & 0.865 & 0.021 \\
Last-layer retrain & 0.873 & -0.000 $\pm$ 0.001 & 0.055 $\pm$ 0.018 & -0.009 $\pm$ 0.019 & 0.865 & 0.065 \\
Full fine-tune & 0.870 & -0.003 $\pm$ 0.002 & 0.049 $\pm$ 0.017 & -0.014 $\pm$ 0.023 & 0.862 & 0.027 \\
Reweighing & 0.872 & -0.001 $\pm$ 0.001 & 0.033 $\pm$ 0.027 & -0.030 $\pm$ 0.018 & 0.865 & 0.023 \\
Adversarial & 0.873 & +0.000 $\pm$ 0.002 & 0.046 $\pm$ 0.018 & -0.017 $\pm$ 0.007 & 0.865 & 0.021 \\
Exp. gradient (LR)$^*$ & NA & NA & 0.045 $\pm$ 0.024 & -0.019 $\pm$ 0.027 & NA & NA \\
Group thresholds$^*$ & NA & NA & 0.053 $\pm$ 0.027 & -0.010 $\pm$ 0.014 & NA & NA \\
\midrule
\multicolumn{7}{l}{\textit{NHANES mortality, age 65+}} \\
Unedited (ERM) & 0.876 &  & 0.523 $\pm$ 0.040 &  & 0.804 & 0.023 \\
Prune, Taylor (primary) & 0.875 & -0.002 $\pm$ 0.002 & 0.480 $\pm$ 0.041 & -0.043 $\pm$ 0.038 & 0.801 & 0.049 \\
Prune, exact & 0.875 & -0.001 $\pm$ 0.001 & 0.484 $\pm$ 0.046 & -0.039 $\pm$ 0.048 & 0.803 & 0.038 \\
Prune, activation diff. & 0.866 & -0.011 $\pm$ 0.006 & 0.468 $\pm$ 0.034 & -0.055 $\pm$ 0.007 & 0.788 & 0.349 \\
Soft scaling & 0.873 & -0.003 $\pm$ 0.001 & 0.461 $\pm$ 0.027 & -0.062 $\pm$ 0.035 & 0.798 & 0.020 \\
Layer scaling & 0.876 & -0.000 $\pm$ 0.001 & 0.516 $\pm$ 0.030 & -0.007 $\pm$ 0.017 & 0.803 & 0.244 \\
Random prune, same rule & 0.873 & -0.003 $\pm$ 0.001 & 0.506 $\pm$ 0.034 & -0.017 $\pm$ 0.026 & 0.798 & 0.140 \\
Random prune, matched k & 0.874 & -0.002 $\pm$ 0.001 & 0.515 $\pm$ 0.030 & -0.008 $\pm$ 0.013 & 0.800 & 0.070 \\
Magnitude prune & 0.872 & -0.004 $\pm$ 0.002 & 0.537 $\pm$ 0.033 & +0.013 $\pm$ 0.032 & 0.797 & 0.079 \\
Input ablation & 0.798 & -0.079 $\pm$ 0.013 & 0.078 $\pm$ 0.029 & -0.445 $\pm$ 0.062 & 0.752 & 0.066 \\
Last-layer retrain & 0.873 & -0.003 $\pm$ 0.004 & 0.453 $\pm$ 0.040 & -0.070 $\pm$ 0.064 & 0.801 & 0.168 \\
Full fine-tune & 0.874 & -0.002 $\pm$ 0.003 & 0.459 $\pm$ 0.047 & -0.064 $\pm$ 0.034 & 0.800 & 0.022 \\
Reweighing & 0.844 & -0.032 $\pm$ 0.008 & 0.188 $\pm$ 0.024 & -0.335 $\pm$ 0.049 & 0.779 & 0.027 \\
Adversarial & 0.872 & -0.005 $\pm$ 0.005 & 0.414 $\pm$ 0.043 & -0.109 $\pm$ 0.049 & 0.796 & 0.034 \\
Exp. gradient (LR)$^*$ & NA & NA & 0.047 $\pm$ 0.041 & -0.476 $\pm$ 0.074 & NA & NA \\
Group thresholds$^*$ & NA & NA & 0.053 $\pm$ 0.027 & -0.470 $\pm$ 0.051 & NA & NA \\
\bottomrule
\end{tabular}
\end{table*}

\begin{table*}[p]\centering\footnotesize
\caption{Secondary configurations: other attributes, models trained without the attribute as an input, and ACS Income (continued).}
\label{tab:secondary_3}
\setlength{\tabcolsep}{3.5pt}
\begin{tabular}{lcccccc}
\toprule
Method & AUROC & $\Delta$AUROC & EOD & $\Delta$EOD & Worst-group AUROC & ECE \\
\midrule
\multicolumn{7}{l}{\textit{MEPS utilization, sex}} \\
Unedited (ERM) & 0.849 &  & 0.079 $\pm$ 0.017 &  & 0.830 & 0.021 \\
Prune, Taylor (primary) & 0.845 & -0.004 $\pm$ 0.003 & 0.044 $\pm$ 0.007 & -0.035 $\pm$ 0.017 & 0.829 & 0.045 \\
Prune, exact & 0.846 & -0.002 $\pm$ 0.001 & 0.049 $\pm$ 0.004 & -0.030 $\pm$ 0.015 & 0.829 & 0.039 \\
Prune, activation diff. & 0.843 & -0.006 $\pm$ 0.003 & 0.033 $\pm$ 0.012 & -0.046 $\pm$ 0.013 & 0.825 & 0.236 \\
Soft scaling & 0.841 & -0.008 $\pm$ 0.006 & 0.038 $\pm$ 0.016 & -0.041 $\pm$ 0.006 & 0.827 & 0.023 \\
Layer scaling & 0.848 & -0.000 $\pm$ 0.001 & 0.078 $\pm$ 0.016 & -0.001 $\pm$ 0.003 & 0.829 & 0.073 \\
Random prune, same rule & 0.847 & -0.001 $\pm$ 0.001 & 0.077 $\pm$ 0.019 & -0.002 $\pm$ 0.013 & 0.828 & 0.140 \\
Random prune, matched k & 0.848 & -0.001 $\pm$ 0.001 & 0.081 $\pm$ 0.017 & +0.002 $\pm$ 0.007 & 0.829 & 0.086 \\
Magnitude prune & 0.848 & -0.001 $\pm$ 0.001 & 0.080 $\pm$ 0.016 & +0.001 $\pm$ 0.018 & 0.829 & 0.035 \\
Input ablation & 0.845 & -0.003 $\pm$ 0.001 & 0.029 $\pm$ 0.012 & -0.050 $\pm$ 0.020 & 0.829 & 0.025 \\
Last-layer retrain & 0.846 & -0.002 $\pm$ 0.004 & 0.072 $\pm$ 0.016 & -0.007 $\pm$ 0.018 & 0.827 & 0.087 \\
Full fine-tune & 0.840 & -0.008 $\pm$ 0.008 & 0.035 $\pm$ 0.014 & -0.044 $\pm$ 0.025 & 0.827 & 0.021 \\
Reweighing & 0.846 & -0.002 $\pm$ 0.003 & 0.041 $\pm$ 0.012 & -0.038 $\pm$ 0.029 & 0.831 & 0.026 \\
Adversarial & 0.845 & -0.004 $\pm$ 0.004 & 0.035 $\pm$ 0.009 & -0.044 $\pm$ 0.010 & 0.830 & 0.019 \\
Exp. gradient (LR)$^*$ & NA & NA & 0.027 $\pm$ 0.028 & -0.052 $\pm$ 0.034 & NA & NA \\
Group thresholds$^*$ & NA & NA & 0.041 $\pm$ 0.008 & -0.038 $\pm$ 0.016 & NA & NA \\
\midrule
\multicolumn{7}{l}{\textit{MEPS utilization, age 65+}} \\
Unedited (ERM) & 0.841 &  & 0.424 $\pm$ 0.043 &  & 0.747 & 0.018 \\
Prune, Taylor (primary) & 0.840 & -0.001 $\pm$ 0.001 & 0.396 $\pm$ 0.030 & -0.027 $\pm$ 0.022 & 0.743 & 0.046 \\
Prune, exact & 0.841 & -0.000 $\pm$ 0.001 & 0.394 $\pm$ 0.027 & -0.030 $\pm$ 0.028 & 0.744 & 0.037 \\
Prune, activation diff. & 0.832 & -0.009 $\pm$ 0.002 & 0.338 $\pm$ 0.058 & -0.085 $\pm$ 0.051 & 0.746 & 0.284 \\
Soft scaling & 0.836 & -0.005 $\pm$ 0.004 & 0.305 $\pm$ 0.040 & -0.118 $\pm$ 0.055 & 0.744 & 0.019 \\
Layer scaling & 0.841 & -0.000 $\pm$ 0.001 & 0.424 $\pm$ 0.044 & +0.000 $\pm$ 0.004 & 0.747 & 0.243 \\
Random prune, same rule & 0.840 & -0.001 $\pm$ 0.000 & 0.424 $\pm$ 0.045 & +0.000 $\pm$ 0.007 & 0.746 & 0.165 \\
Random prune, matched k & 0.841 & -0.000 $\pm$ 0.000 & 0.428 $\pm$ 0.039 & +0.004 $\pm$ 0.009 & 0.746 & 0.050 \\
Magnitude prune & 0.840 & -0.001 $\pm$ 0.001 & 0.426 $\pm$ 0.043 & +0.003 $\pm$ 0.011 & 0.743 & 0.041 \\
Input ablation & 0.840 & -0.001 $\pm$ 0.001 & 0.386 $\pm$ 0.021 & -0.037 $\pm$ 0.031 & 0.747 & 0.017 \\
Last-layer retrain & 0.835 & -0.006 $\pm$ 0.002 & 0.331 $\pm$ 0.063 & -0.093 $\pm$ 0.054 & 0.745 & 0.150 \\
Full fine-tune & 0.831 & -0.010 $\pm$ 0.007 & 0.249 $\pm$ 0.054 & -0.174 $\pm$ 0.085 & 0.742 & 0.019 \\
Reweighing & 0.826 & -0.015 $\pm$ 0.005 & 0.214 $\pm$ 0.075 & -0.210 $\pm$ 0.055 & 0.734 & 0.032 \\
Adversarial & 0.840 & -0.001 $\pm$ 0.002 & 0.384 $\pm$ 0.048 & -0.040 $\pm$ 0.024 & 0.745 & 0.016 \\
Exp. gradient (LR)$^*$ & NA & NA & 0.052 $\pm$ 0.017 & -0.371 $\pm$ 0.060 & NA & NA \\
Group thresholds$^*$ & NA & NA & 0.107 $\pm$ 0.033 & -0.317 $\pm$ 0.066 & NA & NA \\
\midrule
\multicolumn{7}{l}{\textit{BRFSS diabetes, sex}} \\
Unedited (ERM) & 0.828 &  & 0.032 $\pm$ 0.011 &  & 0.824 & 0.007 \\
Prune, Taylor (primary) & 0.825 & -0.003 $\pm$ 0.003 & 0.015 $\pm$ 0.014 & -0.017 $\pm$ 0.011 & 0.822 & 0.034 \\
Prune, exact & 0.827 & -0.001 $\pm$ 0.001 & 0.020 $\pm$ 0.016 & -0.012 $\pm$ 0.017 & 0.824 & 0.014 \\
Prune, activation diff. & 0.827 & -0.001 $\pm$ 0.001 & 0.018 $\pm$ 0.010 & -0.014 $\pm$ 0.006 & 0.823 & 0.058 \\
Soft scaling & 0.828 & -0.000 $\pm$ 0.001 & 0.023 $\pm$ 0.017 & -0.009 $\pm$ 0.015 & 0.824 & 0.006 \\
Layer scaling & 0.828 & +0.000 $\pm$ 0.000 & 0.027 $\pm$ 0.014 & -0.005 $\pm$ 0.008 & 0.824 & 0.134 \\
Random prune, same rule & 0.827 & -0.001 $\pm$ 0.000 & 0.029 $\pm$ 0.021 & -0.003 $\pm$ 0.010 & 0.823 & 0.110 \\
Random prune, matched k & 0.828 & -0.000 $\pm$ 0.000 & 0.031 $\pm$ 0.013 & -0.001 $\pm$ 0.004 & 0.824 & 0.024 \\
Magnitude prune & 0.828 & -0.000 $\pm$ 0.001 & 0.028 $\pm$ 0.010 & -0.004 $\pm$ 0.004 & 0.824 & 0.010 \\
Input ablation & 0.827 & -0.001 $\pm$ 0.000 & 0.065 $\pm$ 0.019 & +0.033 $\pm$ 0.013 & 0.824 & 0.008 \\
Last-layer retrain & 0.827 & -0.001 $\pm$ 0.000 & 0.013 $\pm$ 0.020 & -0.019 $\pm$ 0.021 & 0.823 & 0.242 \\
Full fine-tune & 0.828 & +0.000 $\pm$ 0.000 & 0.019 $\pm$ 0.015 & -0.013 $\pm$ 0.012 & 0.825 & 0.005 \\
Reweighing & 0.828 & -0.000 $\pm$ 0.001 & 0.031 $\pm$ 0.042 & -0.000 $\pm$ 0.039 & 0.824 & 0.007 \\
Adversarial & 0.828 & -0.000 $\pm$ 0.001 & 0.017 $\pm$ 0.015 & -0.015 $\pm$ 0.018 & 0.824 & 0.008 \\
Exp. gradient (LR)$^*$ & NA & NA & 0.018 $\pm$ 0.010 & -0.014 $\pm$ 0.020 & NA & NA \\
Group thresholds$^*$ & NA & NA & 0.016 $\pm$ 0.014 & -0.016 $\pm$ 0.018 & NA & NA \\
\bottomrule
\end{tabular}
\end{table*}

\begin{table*}[p]\centering\footnotesize
\caption{Secondary configurations: other attributes, models trained without the attribute as an input, and ACS Income (continued).}
\label{tab:secondary_4}
\setlength{\tabcolsep}{3.5pt}
\begin{tabular}{lcccccc}
\toprule
Method & AUROC & $\Delta$AUROC & EOD & $\Delta$EOD & Worst-group AUROC & ECE \\
\midrule
\multicolumn{7}{l}{\textit{BRFSS diabetes, age 65+}} \\
Unedited (ERM) & 0.833 &  & 0.109 $\pm$ 0.013 &  & 0.765 & 0.013 \\
Prune, Taylor (primary) & 0.830 & -0.003 $\pm$ 0.003 & 0.080 $\pm$ 0.008 & -0.029 $\pm$ 0.013 & 0.763 & 0.018 \\
Prune, exact & 0.831 & -0.003 $\pm$ 0.002 & 0.082 $\pm$ 0.005 & -0.027 $\pm$ 0.014 & 0.763 & 0.016 \\
Prune, activation diff. & 0.824 & -0.009 $\pm$ 0.004 & 0.079 $\pm$ 0.017 & -0.031 $\pm$ 0.008 & 0.758 & 0.365 \\
Soft scaling & 0.830 & -0.004 $\pm$ 0.001 & 0.066 $\pm$ 0.007 & -0.043 $\pm$ 0.014 & 0.763 & 0.009 \\
Layer scaling & 0.833 & +0.000 $\pm$ 0.000 & 0.109 $\pm$ 0.012 & -0.001 $\pm$ 0.001 & 0.765 & 0.036 \\
Random prune, same rule & 0.832 & -0.001 $\pm$ 0.000 & 0.108 $\pm$ 0.014 & -0.002 $\pm$ 0.003 & 0.764 & 0.147 \\
Random prune, matched k & 0.833 & -0.001 $\pm$ 0.000 & 0.109 $\pm$ 0.011 & -0.000 $\pm$ 0.002 & 0.764 & 0.082 \\
Magnitude prune & 0.833 & -0.000 $\pm$ 0.000 & 0.114 $\pm$ 0.022 & +0.004 $\pm$ 0.010 & 0.764 & 0.015 \\
Input ablation & 0.823 & -0.011 $\pm$ 0.002 & 0.074 $\pm$ 0.005 & -0.035 $\pm$ 0.013 & 0.763 & 0.012 \\
Last-layer retrain & 0.833 & +0.000 $\pm$ 0.000 & 0.109 $\pm$ 0.013 & +0.000 $\pm$ 0.000 & 0.765 & 0.013 \\
Full fine-tune & 0.829 & -0.005 $\pm$ 0.003 & 0.063 $\pm$ 0.008 & -0.047 $\pm$ 0.019 & 0.762 & 0.013 \\
Reweighing & 0.820 & -0.013 $\pm$ 0.002 & 0.238 $\pm$ 0.017 & +0.128 $\pm$ 0.020 & 0.764 & 0.010 \\
Adversarial & 0.825 & -0.008 $\pm$ 0.003 & 0.097 $\pm$ 0.048 & -0.012 $\pm$ 0.054 & 0.764 & 0.009 \\
Exp. gradient (LR)$^*$ & NA & NA & 0.020 $\pm$ 0.005 & -0.089 $\pm$ 0.011 & NA & NA \\
Group thresholds$^*$ & NA & NA & 0.073 $\pm$ 0.004 & -0.036 $\pm$ 0.011 & NA & NA \\
\midrule
\multicolumn{7}{l}{\textit{ACS Income, sex}} \\
Unedited (ERM) & 0.902 &  & 0.067 $\pm$ 0.009 &  & 0.898 & 0.017 \\
Prune, Taylor (primary) & 0.898 & -0.004 $\pm$ 0.001 & 0.018 $\pm$ 0.003 & -0.049 $\pm$ 0.009 & 0.896 & 0.033 \\
Prune, exact & 0.899 & -0.003 $\pm$ 0.001 & 0.018 $\pm$ 0.004 & -0.050 $\pm$ 0.011 & 0.897 & 0.028 \\
Prune, activation diff. & 0.897 & -0.005 $\pm$ 0.001 & 0.010 $\pm$ 0.005 & -0.057 $\pm$ 0.013 & 0.896 & 0.072 \\
Soft scaling & 0.900 & -0.002 $\pm$ 0.000 & 0.022 $\pm$ 0.003 & -0.045 $\pm$ 0.011 & 0.898 & 0.006 \\
Layer scaling & 0.902 & -0.000 $\pm$ 0.000 & 0.066 $\pm$ 0.008 & -0.001 $\pm$ 0.002 & 0.898 & 0.103 \\
Random prune, same rule & 0.900 & -0.002 $\pm$ 0.000 & 0.064 $\pm$ 0.011 & -0.004 $\pm$ 0.005 & 0.897 & 0.118 \\
Random prune, matched k & 0.901 & -0.001 $\pm$ 0.000 & 0.068 $\pm$ 0.009 & +0.000 $\pm$ 0.003 & 0.898 & 0.060 \\
Magnitude prune & 0.899 & -0.003 $\pm$ 0.002 & 0.074 $\pm$ 0.014 & +0.007 $\pm$ 0.009 & 0.895 & 0.038 \\
Input ablation & 0.898 & -0.004 $\pm$ 0.000 & 0.019 $\pm$ 0.003 & -0.048 $\pm$ 0.010 & 0.897 & 0.019 \\
Last-layer retrain & 0.901 & -0.001 $\pm$ 0.000 & 0.011 $\pm$ 0.004 & -0.056 $\pm$ 0.010 & 0.898 & 0.047 \\
Full fine-tune & 0.900 & -0.002 $\pm$ 0.000 & 0.025 $\pm$ 0.005 & -0.043 $\pm$ 0.011 & 0.898 & 0.009 \\
Reweighing & 0.901 & -0.001 $\pm$ 0.000 & 0.009 $\pm$ 0.005 & -0.058 $\pm$ 0.011 & 0.898 & 0.014 \\
Adversarial & 0.901 & -0.001 $\pm$ 0.000 & 0.027 $\pm$ 0.008 & -0.040 $\pm$ 0.010 & 0.898 & 0.015 \\
Exp. gradient (LR)$^*$ & NA & NA & 0.022 $\pm$ 0.003 & -0.045 $\pm$ 0.009 & NA & NA \\
Group thresholds$^*$ & NA & NA & 0.011 $\pm$ 0.003 & -0.057 $\pm$ 0.010 & NA & NA \\
\midrule
\multicolumn{7}{l}{\textit{Diabetes readmission, age}} \\
Unedited (ERM) & 0.644 &  & 0.060 $\pm$ 0.024 &  & 0.626 & 0.011 \\
Prune, Taylor (primary) & 0.638 & -0.006 $\pm$ 0.006 & 0.027 $\pm$ 0.009 & -0.033 $\pm$ 0.031 & 0.622 & 0.023 \\
Prune, exact & 0.638 & -0.006 $\pm$ 0.006 & 0.028 $\pm$ 0.013 & -0.032 $\pm$ 0.035 & 0.623 & 0.025 \\
Prune, activation diff. & 0.638 & -0.007 $\pm$ 0.004 & 0.033 $\pm$ 0.020 & -0.027 $\pm$ 0.040 & 0.623 & 0.182 \\
Soft scaling & 0.639 & -0.005 $\pm$ 0.004 & 0.032 $\pm$ 0.028 & -0.028 $\pm$ 0.037 & 0.623 & 0.010 \\
Layer scaling & 0.644 & -0.000 $\pm$ 0.000 & 0.061 $\pm$ 0.026 & +0.001 $\pm$ 0.002 & 0.626 & 0.066 \\
Random prune, same rule & 0.643 & -0.001 $\pm$ 0.001 & 0.052 $\pm$ 0.020 & -0.008 $\pm$ 0.009 & 0.624 & 0.133 \\
Random prune, matched k & 0.644 & -0.001 $\pm$ 0.001 & 0.063 $\pm$ 0.025 & +0.003 $\pm$ 0.004 & 0.625 & 0.031 \\
Magnitude prune & 0.645 & +0.000 $\pm$ 0.000 & 0.061 $\pm$ 0.026 & +0.001 $\pm$ 0.003 & 0.626 & 0.011 \\
Input ablation & 0.644 & -0.000 $\pm$ 0.002 & 0.054 $\pm$ 0.011 & -0.006 $\pm$ 0.020 & 0.627 & 0.011 \\
Last-layer retrain & 0.644 & +0.000 $\pm$ 0.000 & 0.060 $\pm$ 0.024 & +0.000 $\pm$ 0.000 & 0.626 & 0.011 \\
Full fine-tune & 0.639 & -0.006 $\pm$ 0.005 & 0.023 $\pm$ 0.016 & -0.037 $\pm$ 0.037 & 0.622 & 0.011 \\
Reweighing & 0.643 & -0.001 $\pm$ 0.011 & 0.026 $\pm$ 0.014 & -0.034 $\pm$ 0.036 & 0.628 & 0.010 \\
Adversarial & 0.645 & +0.000 $\pm$ 0.008 & 0.019 $\pm$ 0.011 & -0.041 $\pm$ 0.028 & 0.630 & 0.011 \\
Exp. gradient (LR)$^*$ & NA & NA & 0.024 $\pm$ 0.009 & -0.035 $\pm$ 0.019 & NA & NA \\
Group thresholds$^*$ & NA & NA & 0.036 $\pm$ 0.020 & -0.024 $\pm$ 0.031 & NA & NA \\
\bottomrule
\end{tabular}
\end{table*}

\begin{table*}[p]\centering\footnotesize
\caption{Secondary configurations: other attributes, models trained without the attribute as an input, and ACS Income (continued).}
\label{tab:secondary_5}
\setlength{\tabcolsep}{3.5pt}
\begin{tabular}{lcccccc}
\toprule
Method & AUROC & $\Delta$AUROC & EOD & $\Delta$EOD & Worst-group AUROC & ECE \\
\midrule
\multicolumn{7}{l}{\textit{ACS Income, race}} \\
Unedited (ERM) & 0.900 &  & 0.130 $\pm$ 0.039 &  & 0.871 & 0.019 \\
Prune, Taylor (primary) & 0.897 & -0.003 $\pm$ 0.001 & 0.044 $\pm$ 0.012 & -0.087 $\pm$ 0.030 & 0.867 & 0.045 \\
Prune, exact & 0.898 & -0.002 $\pm$ 0.001 & 0.047 $\pm$ 0.020 & -0.084 $\pm$ 0.033 & 0.870 & 0.032 \\
Prune, activation diff. & 0.897 & -0.004 $\pm$ 0.001 & 0.054 $\pm$ 0.031 & -0.077 $\pm$ 0.050 & 0.869 & 0.095 \\
Soft scaling & 0.899 & -0.002 $\pm$ 0.001 & 0.047 $\pm$ 0.019 & -0.083 $\pm$ 0.034 & 0.871 & 0.007 \\
Layer scaling & 0.899 & -0.001 $\pm$ 0.002 & 0.127 $\pm$ 0.040 & -0.004 $\pm$ 0.008 & 0.870 & 0.173 \\
Random prune, same rule & 0.898 & -0.002 $\pm$ 0.001 & 0.126 $\pm$ 0.029 & -0.004 $\pm$ 0.014 & 0.869 & 0.118 \\
Random prune, matched k & 0.899 & -0.001 $\pm$ 0.001 & 0.124 $\pm$ 0.049 & -0.006 $\pm$ 0.013 & 0.870 & 0.081 \\
Magnitude prune & 0.893 & -0.007 $\pm$ 0.005 & 0.083 $\pm$ 0.039 & -0.048 $\pm$ 0.035 & 0.861 & 0.043 \\
Input ablation & 0.899 & -0.001 $\pm$ 0.001 & 0.063 $\pm$ 0.028 & -0.068 $\pm$ 0.028 & 0.871 & 0.015 \\
Last-layer retrain & 0.899 & -0.001 $\pm$ 0.002 & 0.090 $\pm$ 0.051 & -0.041 $\pm$ 0.046 & 0.870 & 0.046 \\
Full fine-tune & 0.899 & -0.001 $\pm$ 0.001 & 0.043 $\pm$ 0.021 & -0.088 $\pm$ 0.027 & 0.871 & 0.009 \\
Reweighing & 0.900 & -0.000 $\pm$ 0.000 & 0.048 $\pm$ 0.038 & -0.082 $\pm$ 0.031 & 0.872 & 0.017 \\
Adversarial & 0.900 & -0.000 $\pm$ 0.001 & 0.075 $\pm$ 0.067 & -0.056 $\pm$ 0.047 & 0.871 & 0.022 \\
Exp. gradient (LR)$^*$ & NA & NA & 0.042 $\pm$ 0.012 & -0.089 $\pm$ 0.028 & NA & NA \\
Group thresholds$^*$ & NA & NA & 0.069 $\pm$ 0.030 & -0.061 $\pm$ 0.047 & NA & NA \\
\midrule
\multicolumn{7}{l}{\textit{Diabetes, race (no attribute input)}} \\
Unedited (ERM) & 0.644 &  & 0.029 $\pm$ 0.025 &  & 0.625 & 0.014 \\
Prune, Taylor (primary) & 0.640 & -0.004 $\pm$ 0.005 & 0.024 $\pm$ 0.033 & -0.006 $\pm$ 0.021 & 0.619 & 0.042 \\
Prune, exact & 0.640 & -0.004 $\pm$ 0.004 & 0.027 $\pm$ 0.032 & -0.002 $\pm$ 0.017 & 0.619 & 0.045 \\
Prune, activation diff. & 0.640 & -0.004 $\pm$ 0.005 & 0.022 $\pm$ 0.023 & -0.007 $\pm$ 0.010 & 0.619 & 0.083 \\
Soft scaling & 0.643 & -0.001 $\pm$ 0.001 & 0.019 $\pm$ 0.011 & -0.011 $\pm$ 0.026 & 0.623 & 0.011 \\
Layer scaling & 0.644 & +0.000 $\pm$ 0.000 & 0.027 $\pm$ 0.024 & -0.002 $\pm$ 0.004 & 0.625 & 0.075 \\
Random prune, same rule & 0.643 & -0.002 $\pm$ 0.001 & 0.029 $\pm$ 0.028 & -0.001 $\pm$ 0.009 & 0.624 & 0.157 \\
Random prune, matched k & 0.643 & -0.001 $\pm$ 0.001 & 0.027 $\pm$ 0.025 & -0.002 $\pm$ 0.004 & 0.624 & 0.081 \\
Magnitude prune & 0.644 & -0.000 $\pm$ 0.002 & 0.030 $\pm$ 0.025 & +0.001 $\pm$ 0.007 & 0.625 & 0.019 \\
Last-layer retrain & 0.644 & +0.000 $\pm$ 0.000 & 0.029 $\pm$ 0.025 & +0.000 $\pm$ 0.000 & 0.625 & 0.014 \\
Full fine-tune & 0.644 & -0.000 $\pm$ 0.003 & 0.019 $\pm$ 0.017 & -0.010 $\pm$ 0.018 & 0.624 & 0.011 \\
Reweighing & 0.643 & -0.001 $\pm$ 0.003 & 0.031 $\pm$ 0.026 & +0.001 $\pm$ 0.005 & 0.626 & 0.013 \\
Adversarial & 0.642 & -0.002 $\pm$ 0.004 & 0.035 $\pm$ 0.033 & +0.006 $\pm$ 0.027 & 0.623 & 0.013 \\
Exp. gradient (LR)$^*$ & NA & NA & 0.035 $\pm$ 0.040 & +0.005 $\pm$ 0.027 & NA & NA \\
Group thresholds$^*$ & NA & NA & 0.043 $\pm$ 0.023 & +0.013 $\pm$ 0.025 & NA & NA \\
\midrule
\multicolumn{7}{l}{\textit{ACS Income, sex (no attribute input)}} \\
Unedited (ERM) & 0.900 &  & 0.017 $\pm$ 0.005 &  & 0.897 & 0.015 \\
Prune, Taylor (primary) & 0.898 & -0.002 $\pm$ 0.002 & 0.011 $\pm$ 0.007 & -0.006 $\pm$ 0.006 & 0.896 & 0.020 \\
Prune, exact & 0.898 & -0.002 $\pm$ 0.002 & 0.014 $\pm$ 0.004 & -0.003 $\pm$ 0.005 & 0.895 & 0.017 \\
Prune, activation diff. & 0.896 & -0.004 $\pm$ 0.002 & 0.013 $\pm$ 0.011 & -0.004 $\pm$ 0.013 & 0.894 & 0.026 \\
Soft scaling & 0.899 & -0.001 $\pm$ 0.001 & 0.014 $\pm$ 0.009 & -0.003 $\pm$ 0.011 & 0.897 & 0.007 \\
Layer scaling & 0.900 & +0.000 $\pm$ 0.000 & 0.017 $\pm$ 0.004 & -0.000 $\pm$ 0.001 & 0.897 & 0.019 \\
Random prune, same rule & 0.899 & -0.001 $\pm$ 0.001 & 0.013 $\pm$ 0.005 & -0.003 $\pm$ 0.003 & 0.896 & 0.086 \\
Random prune, matched k & 0.899 & -0.001 $\pm$ 0.001 & 0.016 $\pm$ 0.006 & -0.001 $\pm$ 0.004 & 0.896 & 0.046 \\
Magnitude prune & 0.899 & -0.001 $\pm$ 0.001 & 0.017 $\pm$ 0.006 & -0.000 $\pm$ 0.003 & 0.897 & 0.018 \\
Last-layer retrain & 0.900 & -0.000 $\pm$ 0.000 & 0.012 $\pm$ 0.004 & -0.004 $\pm$ 0.002 & 0.897 & 0.047 \\
Full fine-tune & 0.899 & -0.001 $\pm$ 0.000 & 0.014 $\pm$ 0.010 & -0.003 $\pm$ 0.011 & 0.898 & 0.012 \\
Reweighing & 0.900 & -0.000 $\pm$ 0.000 & 0.011 $\pm$ 0.007 & -0.006 $\pm$ 0.007 & 0.898 & 0.016 \\
Adversarial & 0.900 & -0.000 $\pm$ 0.000 & 0.006 $\pm$ 0.007 & -0.010 $\pm$ 0.005 & 0.897 & 0.013 \\
Exp. gradient (LR)$^*$ & NA & NA & 0.010 $\pm$ 0.006 & -0.007 $\pm$ 0.003 & NA & NA \\
Group thresholds$^*$ & NA & NA & 0.013 $\pm$ 0.006 & -0.004 $\pm$ 0.007 & NA & NA \\
\bottomrule
\end{tabular}
\end{table*}

\begin{table*}[p]\centering\footnotesize
\caption{Secondary configurations: other attributes, models trained without the attribute as an input, and ACS Income (continued).}
\label{tab:secondary_6}
\setlength{\tabcolsep}{3.5pt}
\begin{tabular}{lcccccc}
\toprule
Method & AUROC & $\Delta$AUROC & EOD & $\Delta$EOD & Worst-group AUROC & ECE \\
\midrule
\multicolumn{7}{l}{\textit{ACS Public Coverage, race (no attribute input)}} \\
Unedited (ERM) & 0.770 &  & 0.147 $\pm$ 0.017 &  & 0.764 & 0.018 \\
Prune, Taylor (primary) & 0.761 & -0.008 $\pm$ 0.001 & 0.078 $\pm$ 0.016 & -0.070 $\pm$ 0.028 & 0.757 & 0.026 \\
Prune, exact & 0.761 & -0.008 $\pm$ 0.001 & 0.070 $\pm$ 0.011 & -0.077 $\pm$ 0.025 & 0.757 & 0.025 \\
Prune, activation diff. & 0.759 & -0.010 $\pm$ 0.002 & 0.116 $\pm$ 0.025 & -0.032 $\pm$ 0.028 & 0.755 & 0.152 \\
Soft scaling & 0.766 & -0.003 $\pm$ 0.003 & 0.089 $\pm$ 0.029 & -0.058 $\pm$ 0.044 & 0.762 & 0.011 \\
Layer scaling & 0.769 & -0.000 $\pm$ 0.000 & 0.148 $\pm$ 0.020 & +0.000 $\pm$ 0.007 & 0.764 & 0.127 \\
Random prune, same rule & 0.764 & -0.005 $\pm$ 0.002 & 0.146 $\pm$ 0.019 & -0.002 $\pm$ 0.006 & 0.759 & 0.097 \\
Random prune, matched k & 0.766 & -0.003 $\pm$ 0.001 & 0.147 $\pm$ 0.017 & -0.000 $\pm$ 0.005 & 0.761 & 0.062 \\
Magnitude prune & 0.765 & -0.004 $\pm$ 0.002 & 0.147 $\pm$ 0.031 & -0.000 $\pm$ 0.018 & 0.760 & 0.055 \\
Last-layer retrain & 0.768 & -0.002 $\pm$ 0.002 & 0.138 $\pm$ 0.016 & -0.010 $\pm$ 0.018 & 0.763 & 0.074 \\
Full fine-tune & 0.761 & -0.009 $\pm$ 0.002 & 0.050 $\pm$ 0.021 & -0.098 $\pm$ 0.029 & 0.758 & 0.015 \\
Reweighing & 0.769 & -0.000 $\pm$ 0.001 & 0.120 $\pm$ 0.030 & -0.027 $\pm$ 0.018 & 0.764 & 0.015 \\
Adversarial & 0.766 & -0.003 $\pm$ 0.002 & 0.086 $\pm$ 0.031 & -0.062 $\pm$ 0.029 & 0.762 & 0.017 \\
Exp. gradient (LR)$^*$ & NA & NA & 0.029 $\pm$ 0.022 & -0.118 $\pm$ 0.033 & NA & NA \\
Group thresholds$^*$ & NA & NA & 0.046 $\pm$ 0.012 & -0.102 $\pm$ 0.019 & NA & NA \\
\bottomrule
\end{tabular}
\end{table*}

\FloatBarrier
\section{Reproducibility}
All code is in Python 3.12 with scikit-learn and Fairlearn, run on a CPU, with
PyTorch for the networks and TorchXRayVision for chest X-ray features. No data
source needs credentials: Diabetes 130-US from the UCI repository, ACS 2018
person files through folktables, NHANES component files and the 2019
public-use linked mortality files from the National Center for Health
Statistics, the MEPS 2015 full-year file (HC-181) from AHRQ, the BRFSS 2021
file from CDC, and NIH ChestX-ray14 archives from the NIH Clinical Center.
Every per-seed result is stored as JSON lines, and the analysis scripts
rebuild every table and figure from them.

\FloatBarrier
\end{document}